\documentclass[letterpaper]{article} %
\usepackage{aaai2027} %
\usepackage[hyphens]{url} %
\usepackage{graphicx} %
\usepackage{natbib} %
\usepackage{caption} %
\usepackage{booktabs}
\usepackage{amsmath}
\usepackage{amssymb}
\usepackage{multirow}
\usepackage{xcolor}
\newcounter{algorithm}
\renewcommand{\thealgorithm}{\arabic{algorithm}}

\newcommand{\avgacc}[2]{$#1{\pm}#2$}
\newcommand{\rltavgstd}[3]{$#1{\pm}#2\,(\boldsymbol{#3})$}
\newcommand{\rltavgstddown}[3]{$#1{\pm}#2\,(\mathord{\downarrow}\,#3)$}
\providecommand{\weblink}[1]{\leavevmode\pdfstartlink attr{/Border[0 0 0]} user{/Subtype/Link/A<</Type/Action/S/URI/URI(#1)>>}\textcolor{blue}{\url{#1}}\pdfendlink}
\newcommand{\suppref}[2]{\ifcsname r@#1\endcsname\ref{#1}\else #2\fi}

\title{Robust Class-Incremental Learning from Noisy Data}
\author{
    Danishjeet Singh\textsuperscript{\rm 1}\thanks{Contact: singhdan@iu.edu},
    Maorong Wang\textsuperscript{\rm 2},
    Nicolas Michel\textsuperscript{\rm 3,4},
    Jiangpeng He\textsuperscript{\rm 1}
}
\affiliations{
    \textsuperscript{\rm 1}Luddy School of Informatics, Computing, and Engineering, Indiana University\\
    \textsuperscript{\rm 2}National Institute of Informatics,
    \textsuperscript{\rm 3}The University of Tokyo,
    \textsuperscript{\rm 4}Mercari Inc., R4D\\[4pt]
    \weblink{https://rlt.singhdan.me}
}

\begin{document}

\maketitle

\begin{abstract}
Pre-trained model-based class-incremental learning (PTM-CIL) adapts a frozen pre-trained backbone to learn new classes through prompts or low-rank adaptation (LoRA), and it does not keep data from earlier tasks.
Existing PTM-CIL methods assume that the training labels are clean and correct.
We study exemplar-free PTM-CIL with noisy labels, where some training labels in each task are wrong, and we find two coupled failures.
First, wrong labels corrupt the classifier, the adapted representation, and the class statistics that are estimated from the current task.
Second, later updates move the feature space, so the statistics that were stored for old classes no longer match it.
Pairs of features of the same images before and after an update can correct this drift, but samples with wrong labels can make the correction worse.
We propose Reliable Learning and Transport (RLT), a lightweight module that can be attached to prompt- and LoRA-based methods.
RLT scores the reliability of each sample from its neighbors in feature space.
It uses this score to weight the training loss, the stored class statistics, and the feature pairs that estimate the drift, and it chooses the strength of each transport step on held-out pairs.
RLT then refits the classifier on equal numbers of features sampled from the updated statistics, so it stores no old images.
Across eight PTM-CIL methods on three datasets, and two methods on CIFAR-100 Superclass, RLT improves every noisy-label setting that we evaluate, with gains in average accuracy of up to 61.9 points (InfLoRA on CIFAR-100 Superclass with 60\% noise), and it generally preserves accuracy under clean labels.
We release the code on the project page.
\end{abstract}

\section{Introduction}
\label{sec:intro}
Class-incremental learning (CIL)~\cite{van2022three} aims to continuously acquire new classes while preserving the ability to recognize all previously learned classes.
In realistic applications, however, the labels available at each incremental stage are not always reliable.
Annotation errors may arise from human mistakes, ambiguous category boundaries, web-collected data, or automated labeling pipelines, making noisy supervision a common rather than exceptional condition.
Noisy-label CIL has received growing attention, but existing methods mainly target conventional architectures and often rely on exemplar replay, sample filtering, or memory-based correction \cite{sarfrazErrorSensitivityModulation2023, kumarGeNGuideGeneralizedNeighbour2025, yangRaceRobustAdaptive2025a}.
In contrast, recent research has increasingly shifted toward pre-trained model-based class-incremental learning (PTM-CIL), where the backbone is frozen and only task-specific parameters, such as prompts or low-rank adaptation (LoRA)~\cite{huLoRALowRank2022}, are updated without using old data~\cite{wangLearningPromptContinual2022a,wangDualPromptComplementaryPrompting2022a, smithCODAPromptCOntinualDecomposed2023a,liangInfLoRAInterferenceFreeLowRank2024,he2025cllora,stein2026lsapast,yu2026pmlora}.
These methods make exemplar-free CIL more practical by avoiding the storage of previous images as exemplars~\cite{rebuffi2017icarl,lopezpaz2017gem,he2020incremental,he2024gradient}, but their robustness to noisy labels has received limited attention.
\begin{figure}[t]
  \centering
  \includegraphics[width=\columnwidth]{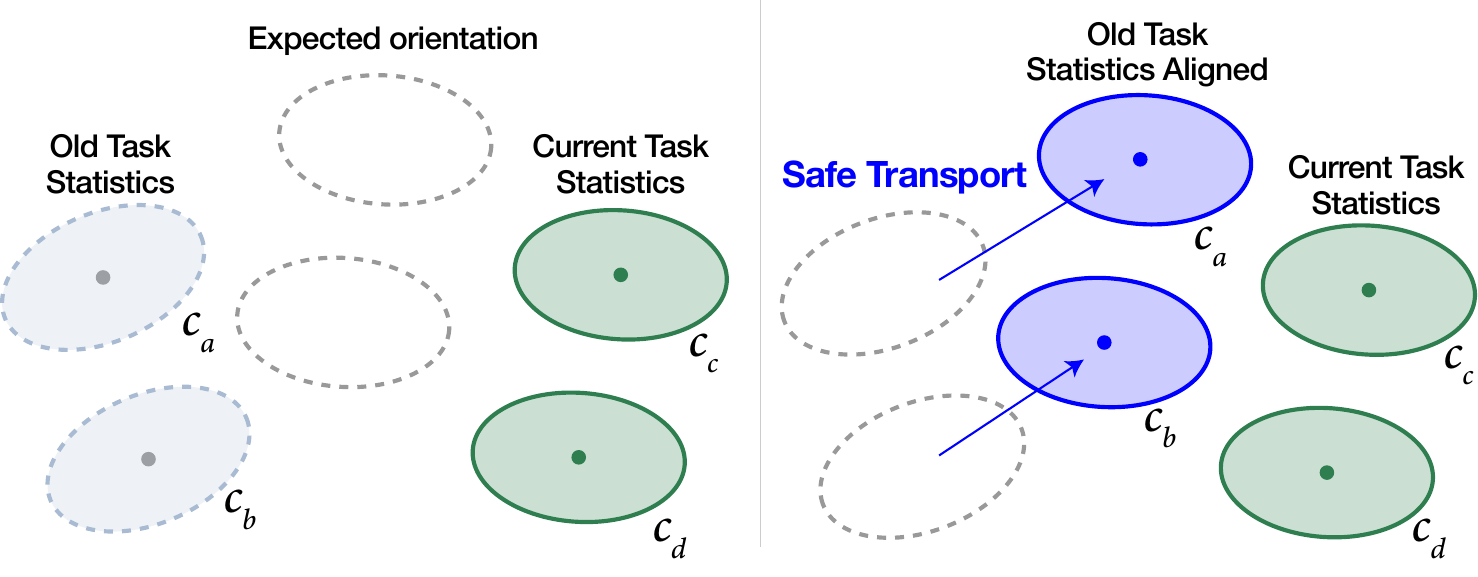}
  \caption{RLT safely transports retained old-task class statistics into the evolving feature space, aligning them with current-task class statistics and preserving old-class performance.
  Here, $c_a,c_b\in\mathcal{C}_{1:t-1}$ denote old classes and $c_c,c_d\in\mathcal{C}_t$ denote current classes.
  Figure~\ref{fig:staleness-recovery} shows the resulting task-wise stability gains.}
  \label{fig:overview}
\end{figure}
Label noise causes severe and lasting problems in exemplar-free PTM-CIL.
Wrong labels corrupt the classifier, distort the adaptation of the prompts or adapters, and contaminate the class statistics that are kept as compact summaries of old classes.
Because old images are discarded after each task, these errors cannot be corrected later.
Updating prompts or adapters also moves the feature space from task to task, so the stored statistics drift away from it.
Drift-correction methods update old prototypes or distributions \cite{liFCSFeatureCalibration2024,wuNavigatingSemanticDrift2025, raoCompensatingDistributionDrifts2026}, but they assume that the current-task images give reliable evidence of the drift.
Under noisy labels, some of this evidence is misleading.
Keeping the old statistics fixed leaves them stale, while transporting them with every image pair can amplify the error.

We therefore pursue two coupled goals: learning reliably from the current noisy task, and transporting the stored knowledge safely across the changing feature spaces.
We propose \textbf{Reliable Learning and Transport (RLT)}, a lightweight module that attaches to exemplar-free PTM-CIL methods.
RLT estimates the reliability of each sample from its local feature geometry and uses this one score throughout learning.
During training, the score reduces the influence of unreliable samples on the loss and on the class statistics.
After training, RLT extracts features of the same current-task images before and after the update, weights these pairs by reliability, and fits a map that moves the stored statistics.
Because a wrong map can be worse than no map, RLT shrinks the map toward the identity on held-out pairs.
The moved statistics then refit the classifier with equal weight for every class, without storing previous images (Figure~\ref{fig:overview}).

\textbf{Our main contributions are as follows.}
First, we show that label noise in exemplar-free PTM-CIL causes two coupled failures: it corrupts learning on the current task, and later updates make the stored old-class statistics stale.
Second, we introduce RLT, to our knowledge the first module for noisy labels that attaches to prompt- and LoRA-based PTM-CIL methods.
Its new part is moving stored class statistics under noisy labels.
Noisy-label methods such as GeNGuide keep these statistics fixed, and drift-correction methods such as LDC and SLDC assume that the labels are correct~\cite{gomezvillaExemplarFreeContinualRepresentation2024,raoCompensatingDistributionDrifts2026}.
RLT weights both the statistics and the drift evidence by reliability, and it checks the strength of each move on held-out pairs.
Third, one configuration of RLT improves all eight methods on CIFAR-100, Stanford Cars and ImageNet-R in every noisy setting, and in a matched comparison it has the best mean accuracy against SLDC-style transport and SLCA-style classifier alignment.

\section{Related Work}

\paragraph{Pre-trained model-based class-incremental learning (PTM-CIL).}
PTM-CIL methods adapt a frozen pre-trained backbone in two main ways: by learning prompts or by adding parameter-efficient adapters such as LoRA~\cite{huLoRALowRank2022}.
Prompt-based methods learn a small set of input- or layer-level prompt tokens.
\textbf{L2P}~\cite{wangLearningPromptContinual2022a} retrieves instance-specific prompts from a learnable prompt pool, \textbf{DualPrompt}~\cite{wangDualPromptComplementaryPrompting2022a} separates complementary general and task-specific prompts, and \textbf{CODA-Prompt}~\cite{smithCODAPromptCOntinualDecomposed2023a} decomposes prompts into attention-weighted components for input-conditioned composition.
More recent variants improve how prompt knowledge is preserved and integrated across tasks: \textbf{CPrompt}~\cite{gaoConsistentPromptingRehearsalFree2024} regularizes the consistency of representations induced by successive prompts, while \textbf{RainbowPrompt}~\cite{hongRainbowPromptDiversityEnhanced2025} progressively evolves and combines task-specific prompts while encouraging their representational diversity.
LoRA-based methods instead add trainable low-rank updates to selected pre-trained weight matrices~\cite{huLoRALowRank2022}.
\textbf{InfLoRA}~\cite{liangInfLoRAInterferenceFreeLowRank2024} constrains its low-rank updates to subspaces that limit interference with earlier tasks, \textbf{SD-LoRA}~\cite{wuSDLoRAScalableDecoupled2025} decouples the updates of different tasks, and \textbf{LoDA}~\cite{heTaskDrivenSubspaceDecomposition2026} decomposes the adaptation into task-driven subspaces.
In both families, each task changes one shared feature space, so stored class statistics stop matching it; RLT targets this setting (Supplement~\suppref{sec:supp-scope}{B.10}).
All of these methods assume that the labels of each task are correct.

\paragraph{Class-incremental learning with noisy labels.}
Most work on noisy-label continual learning relies on replay, so it focuses on finding and filtering corrupted exemplars in memory.
\textbf{SPR} purifies replay samples with self-supervised features, \textbf{PuriDivER} balances purity and diversity of the memory, \textbf{CNLL} separates likely clean and noisy samples for semi-supervised replay, and \textbf{NLOCL} combines loss-based separation with momentum prototypes \cite{kimContinualLearningNoisy2021a,bangOnlineContinualLearning2022, karimCNLLSemisupervisedApproach2022,chengNLOCLNoiseLabeledOnline2024}.
\textbf{ESMER} limits abrupt representation changes through error-sensitive replay, and \textbf{EARL} temporarily disables replay to detect contaminated memory \cite{sarfrazErrorSensitivityModulation2023, millunziEARLEmbracingAmnesic2026}.
These methods need stored exemplars, so they do not apply to rehearsal-free PTM-CIL.
Static noisy-label learning uses robust losses, sample selection, label correction and robust classifiers \cite{songLearningNoisyLabels2022,liDivideMixLearningNoisy2020, leeRobustInferenceGenerative2019a}.
\textbf{NLPrompt} uses CLIP feature geometry and optimal transport to route noisy-label prompt learning between losses \cite{panNLPromptNoiseLabel2025}, and \textbf{N2L} refines CLIP pseudo-labels for exemplar-free CIL from unlabeled data \cite{liNamingLearnClass2026}.
Closest to our setting, \textbf{GeNGuide} uses neighborhood agreement to weight training and class statistics without replay \cite{kumarGeNGuideGeneralizedNeighbour2025}, and \textbf{RACE} reconstructs the classifier of a pre-trained ViT from robust statistics \cite{yangRaceRobustAdaptive2025a}.
However, GeNGuide never updates the stored statistics after later representation changes, and RACE largely keeps the representation fixed.
None of these methods uses reliability to guide the transport of stored statistics across changing prompt or LoRA feature spaces.

\paragraph{Feature drift and statistic transport.}
As the representation evolves during continual learning, stored prototypes and class distributions may become misaligned with the current feature space, a phenomenon sometimes referred to as feature drift~\cite{caccianew}.
Existing clean-label CIL methods address this problem by estimating and compensating for semantic or distributional drift.
\textbf{SDC} estimates the displacement of old prototypes, \textbf{FCS} calibrates prototypes through optimal transport, and \textbf{SSIAT} models semantic shift during adapter tuning \cite{yuSemanticDriftCompensation2020,liFCSFeatureCalibration2024, tanSemanticallyShiftedIncremental2024}.
\textbf{LDC} learns a projector from the features of current-task images before and after training, and \textbf{ADC} estimates the drift of each old class from adversarially perturbed current images~\cite{gomezvillaExemplarFreeContinualRepresentation2024,goswamiResurrectingOldClasses2024}.
Wu et al.\ compensate changes in both class means and covariances, \textbf{DPCR} reconstructs the classifier from calibrated prototypes and covariances, and \textbf{SLDC} learns regularized linear transitions between successive pre-trained feature spaces \cite{wuNavigatingSemanticDrift2025, heSemanticShiftDualProjection2025, raoCompensatingDistributionDrifts2026}.
\textbf{SLCA} refits the classifier on features sampled from stored class Gaussians, \textbf{FeCAM} keeps one covariance per class, and \textbf{ACMap} maps class centroids when it merges adapters~\cite{zhangSLCASlowLearner2023,goswamiFeCAMExploitingHeterogeneity2023,fukudaAdapterMergingCentroid2025}.
These methods assume that the labels of the current task are correct, so they treat every current sample as valid evidence of the drift.
Under noisy labels, samples with wrong labels can corrupt these estimates and pass the errors on to old classes.
RLT uses sample reliability both when it learns the current task and when it transports the stored statistics.

\section{Preliminaries}
\label{sec:problem}
\subsection{Problem Setting}
We consider a sequence of $T$ class-incremental tasks.
Task $t$ provides a training set $\mathcal{D}_t=\{(x_i,\tilde{y}_i)\}_{i=1}^{N_t}$ over the new class set $\mathcal{C}_t$, where $\mathcal{C}_m\cap\mathcal{C}_n=\varnothing$ for $m\neq n$.
The clean label is denoted by $y_i$, whereas $\tilde{y}_i$ is the label available to the learner.
At test time, the task identity is unknown and the model must predict among all classes $\mathcal{C}_{1:t}=\bigcup_{\tau=1}^{t}\mathcal{C}_\tau$ encountered so far.

For task-local symmetric noise with rate $\eta$, each training label is retained with probability $1-\eta$; otherwise, it is replaced uniformly by one of the other classes in $\mathcal{C}_t$.
Thus, corruption neither introduces future classes nor transfers examples between tasks.
The corruption mask and clean labels are used only to construct and analyze the benchmark; neither is exposed during training.

Let $h_{\theta,\phi_t}$ denote a pre-trained vision transformer with frozen backbone parameters $\theta$ and the prompt or low-rank parameters $\phi_t$ available after task $t$.
Its classifier-space representation is $z_t(x)=h_{\theta,\phi_t}(x)\in\mathbb{R}^d$, and its native classifier is $\psi_t$.
Together, $(h_{\theta,\phi_t},\psi_t)$ form the host learner, which updates $\phi_t$ and $\psi_t$ using only $\mathcal{D}_t$.
Our module may retain class-level statistics but no image from an earlier task.
After each task, we evaluate Top-1 accuracy over all classes seen so far.
Avg denotes accuracy averaged across task endpoints, whereas Final denotes accuracy after the last task.
The main comparison emphasizes Avg~\cite{zhou2024continual}.

\subsection{Preliminary Analysis}
We diagnose the two failures on native hosts.

\begin{table}[t]
\centering
\small
\begin{tabular*}{\columnwidth}{@{}l@{\hspace{6pt}}l@{\extracolsep{\fill}}c@{\hspace{6pt}}c@{\hspace{6pt}}c@{\hspace{6pt}}c@{}}
\toprule
& Features & clean & noisy & noisy & clean \\
Host & Classifier & clean & noisy & clean & noisy \\
\midrule
\multirow{2}{*}{L2P}
  & Native & 41.05 & 30.17 & 40.17 & 29.95 \\
  & +RLT   & 55.71 & 51.96 & 55.08 & 53.29 \\
\addlinespace[1pt]
\multirow{2}{*}{InfLoRA}
  & Native & 40.22 & 22.93 & 31.29 & 28.79 \\
  & +RLT   & 62.33 & 58.69 & 61.24 & 59.07 \\
\bottomrule
\end{tabular*}
\normalsize
\caption{Component swap on Stanford Cars with 20\% label noise (seed 1993).
Each column takes the features from a clean or a noisy training run of the same host and the classifier from a clean or a noisy run, and reports Top-1 accuracy after the last task.
Swapped components come from separate runs, so a swap also tests whether the two runs are compatible.}
\label{tab:component-swap}
\end{table}

\paragraph{Label noise corrupts multiple trainable components.}
Wrong labels supervise the native classifier directly, so we first ask how much of the loss in accuracy comes from the classifier and how much comes from the features.
We train each host twice on the same task sequence, once with clean labels and once with noisy labels, and we swap the two components between the runs (Table~\ref{tab:component-swap}).
When the noisy features are given the classifier of the clean run, L2P rises from 30.17 to 40.17, close to its fully clean result of 41.05.
InfLoRA rises only from 22.93 to 31.29, which is still 8.93 points below its fully clean result.
So the classifier explains most of the loss for L2P but only about half of it for InfLoRA: noisy labels also damage the features.
A classifier trained on clean labels does not exist in practice, so a solution must reduce the damage during training and build a new classifier without old images.
The +RLT rows repeat the swap after applying RLT (Section~\ref{sec:method}).

\begin{figure}[t]
  \centering
  \includegraphics[width=\columnwidth]{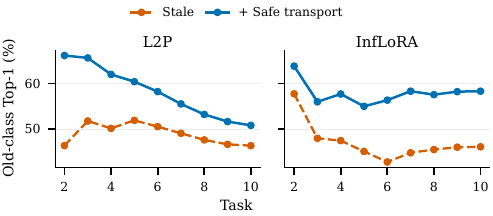}
  \caption{Stability, measured by old-class accuracy after each task, on Stanford Cars with 20\% label noise (seed 1993).
  At each task transition, safe transport may move retained statistics fully, partially, or not at all based on held-out alignment; stale leaves them in their original feature spaces.}
  \label{fig:staleness-recovery}
\end{figure}

\paragraph{Stored class information becomes stale.}
Rebuilding the classifier from stored class statistics avoids the noise-sensitive native head, but the statistics of a class stay in the feature space of the task in which it first appeared.
Figure~\ref{fig:staleness-recovery} compares aligned classifiers built from these unchanged statistics with classifiers built after RLT's safe transport at each task transition.
On Stanford Cars with 20\% noise, transport improves the accuracy on old classes for both L2P and InfLoRA throughout the sequence.
This metric covers only previously learned classes, so the gain measures stability rather than plasticity on the current task.

\section{Method: Reliable Learning and Transport}
\label{sec:method}
\begin{figure*}[t]
  \centering
  \includegraphics[width=\textwidth]{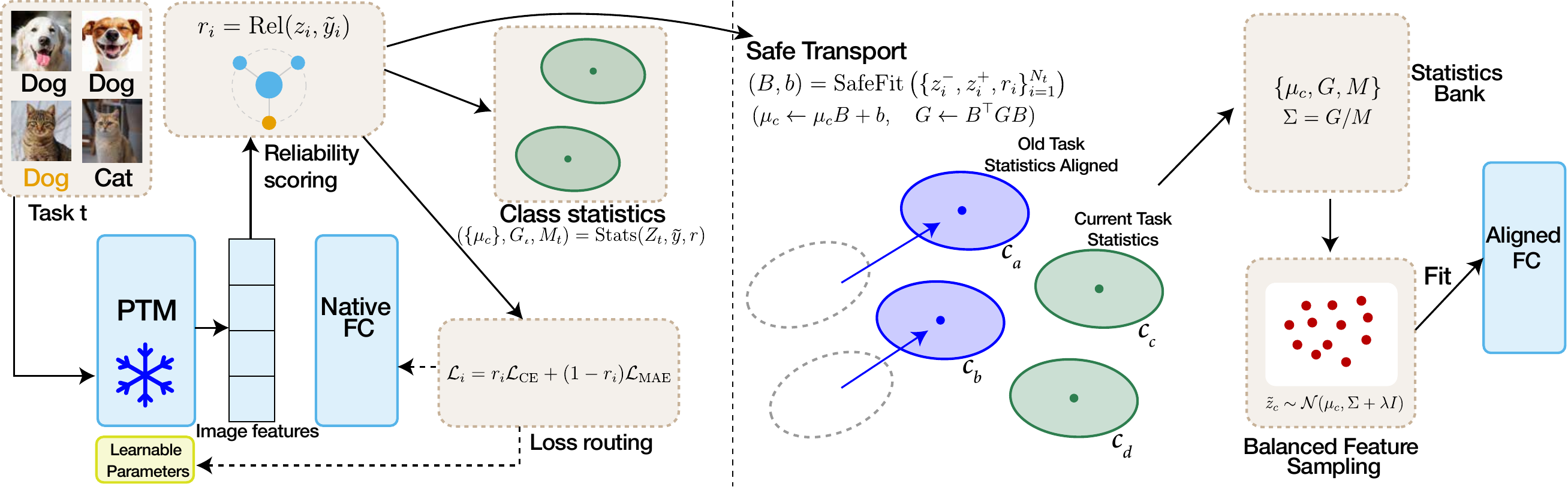}
  \caption{Overview of Reliable Learning and Transport (RLT).
  Reliability $r_i$ routes each current-task sample between CE and MAE and weights its class statistics.
  For each current-task image, $z_i^-$ and $z_i^+$ are features extracted before and after training task $t$; each pair measures how the host update moved the feature space.
  Reliability-weighted pairs fit a scaled-orthogonal candidate and validate how far it should move from identity, yielding a safe affine map $z\mapsto zB+b$ that transports old statistics.
  The bank stores one mean $\mu_c$ per class, a reliability-weighted scatter matrix $G$, and total reliability mass $M$, giving covariance $\Sigma=G/M$.
  Equal numbers of generated features from every observed class then fit the aligned classifier without retaining previous images.}
  \label{fig:method}
\end{figure*}

RLT attaches to a host learner through its classifier-space features and native classifier.
A single sample reliability score serves three roles: it routes the supervised loss, weights the retained class statistics, and weights the feature correspondences used to transport old statistics.
The procedure is independent of whether the host features are produced by prompts or low-rank adapters.
We write feature vectors as row vectors throughout.
Figure~\ref{fig:method} summarizes the resulting pipeline.

\paragraph{Reliability-guided learning.}
At the start of each epoch, let $z_i=z_t(x_i)$ and $Z_t=\{z_i\}_{i=1}^{N_t}$.
Following GeNGuide's neighborhood-agreement reliability~\cite{kumarGeNGuideGeneralizedNeighbour2025}, we use the $K$ nearest neighbors $\mathcal{N}_K(i)$ of $z_i$, excluding itself, and define distance-weighted observed-label agreement
\begin{equation}
\begin{aligned}
\omega_{ij}&=
\frac{(\lVert z_i-z_j\rVert_2+\epsilon)^{-1}}
{\sum_{k\in\mathcal{N}_K(i)}
(\lVert z_i-z_k\rVert_2+\epsilon)^{-1}},\\[-1pt]
r_i&=\sum_{j\in\mathcal{N}_K(i)}
\omega_{ij}\,\mathbb{I}[\tilde{y}_j=\tilde{y}_i].
\end{aligned}
\label{eq:reliability}
\end{equation}
We use $K=3$ and the numerical stabilizer $\epsilon=10^{-8}$, and collect all current-task scores in the vector
$\mathbf{r}_t=(r_1,\ldots,r_{N_t})=\operatorname{Rel}(Z_t,\tilde{\mathbf{y}}_t)$.
The soft score $r_i\in[0,1]$ requires neither a noise-rate estimate nor a clean/noisy threshold.

Let $p_i=\operatorname{softmax}(\psi_t(z_i))$.
Following the CE/MAE routing principle of NLPrompt~\cite{panNLPromptNoiseLabel2025}, we replace its hard split with
\begin{equation}
\mathcal{L}_i =
r_i\bigl(-\log p_{i,\tilde{y}_i}\bigr)
+(1-r_i)\bigl(1-p_{i,\tilde{y}_i}\bigr).
\label{eq:mixed-loss}
\end{equation}
The bounded MAE term is robust to symmetric noise~\cite{ghoshRobustLossFunctions2017}, while reliable samples retain CE's stronger clean-data optimization.
All host-specific auxiliary objectives remain unchanged.

\paragraph{Reliability-weighted class statistics.}
After training task $t$, we recompute $\mathbf{r}_t$ from the final features $Z_t^+=\{z_i^+\}_{i=1}^{N_t}$, where $z_i^+=z_t(x_i)$.
For each $c\in\mathcal{C}_t$, we estimate
\begin{align}
\mu_c &=
\frac{\sum_i r_i\,\mathbb{I}[\tilde{y}_i=c]\,z_i^+}
{\sum_i r_i\,\mathbb{I}[\tilde{y}_i=c]},
\label{eq:class-mean}\\
G_t &=
\sum_{c\in\mathcal{C}_t}\sum_{i:\tilde{y}_i=c}
r_i(z_i^+-\mu_c)^\top(z_i^+-\mu_c),
\label{eq:scatter}\\
M_t&=\sum_i r_i .
\end{align}
Here $G_t$ is a reliability-weighted scatter matrix: it accumulates each feature's deviation from its own class mean and pools these deviations across the current classes.
$M_t$ is the corresponding total reliability mass.
If every sample of a class has $r_i=0$, the denominator of Eq.~\eqref{eq:class-mean} is zero; that class then uses uniform weights, so $M_t>0$ always holds.
We abbreviate this operation as
\[
\mathcal{S}_t=
\operatorname{Stats}(Z_t^+,\tilde{\mathbf{y}}_t,\mathbf{r}_t)
=\bigl(\{\mu_c\}_{c\in\mathcal{C}_t},G_t,M_t\bigr).
\]
The retained bank is
$\mathcal{B}_t=(\{(\mu_c,\tau_c)\}_{c\in\mathcal{C}_{1:t}},G,M)$,
where $\tau_c$ records when class $c$ was introduced.
After transporting the old bank, we append $\mathcal{S}_t$ and update
$G\leftarrow G+G_t$ and $M\leftarrow M+M_t$.
The shared covariance is $\Sigma=G/M$ and is regularized as $\Sigma+\lambda I_d$, with $\lambda=10^{-4}$.
The bank stores no images.

\paragraph{Reliability-guided safe transport.}
For $t>1$, each current-task image is passed through the host immediately before and after training, giving
$z_i^-=z_{t-1}(x_i)$ and $z_i^+=z_t(x_i)$.
These pairs measure the feature-space change without accessing an old image.
Using final-space reliability $r_i$, we fit a scaled-orthogonal affine candidate
$z_i^-\hat{B}+\hat{b}\approx z_i^+$~\cite{umeyamaLeastSquaresEstimation1991}.
We fit the candidate on 80\% of the pairs and keep the other 20\% as a held-out set $\mathcal{V}_t$.
On $\mathcal{V}_t$, the candidate predicts the displacement $\hat{d}_i=z_i^-\hat{B}+\hat{b}-z_i^-$, and the observed displacement is $d_i=z_i^+-z_i^-$.
The safety coefficient is the reliability-weighted least-squares scale that matches the predicted displacements to the observed ones:
\begin{equation}
\alpha=\operatorname{clip}_{[0,1]}\Bigl(\frac{\sum_{i\in\mathcal{V}_t} r_i\langle d_i,\hat{d}_i\rangle}{\sum_{i\in\mathcal{V}_t} r_i\lVert\hat{d}_i\rVert^2}\Bigr).
\label{eq:alpha}
\end{equation}
We then refit the candidate on all pairs and shrink it toward the identity map with this $\alpha$:
\begin{equation}
B=I_d+\alpha(\hat{B}-I_d),\qquad b=\alpha\hat{b}.
\label{eq:safe-transport}
\end{equation}
Here $\alpha=0$ leaves the bank unchanged, whereas $\alpha=1$ applies the full candidate.
The refit map reuses $\alpha$ and is not validated again; using the 80\% map instead changes mean Avg accuracy by 0.02 points over 24 settings (Supplement~\suppref{sec:supp-refit}{C.8}).
We denote this reliability-weighted fit and held-out validation by
\[
(B,b)=\operatorname{SafeFit}
\bigl(\{z_i^-,z_i^+,r_i\}_{i=1}^{N_t}\bigr).
\]
The resulting affine map $z\mapsto zB+b$ transports every old mean and the shared scatter:
\begin{equation}
\mu_c\leftarrow\mu_cB+b,\qquad
G\leftarrow B^\top G B .
\label{eq:transport-statistics}
\end{equation}
The reliability mass $M$ and class-introduction indices $\tau_c$ are unchanged.
Only then are the current-task statistics $\mathcal{S}_t$ appended.

\paragraph{Aligned FC fitting.}
Rather than classify directly with a restrictive shared-covariance Gaussian boundary, we make a temporary copy of the native classifier and retrain it using the same number of generated features from every observed class.
For every old and current class $c\in\mathcal{C}_{1:t}$, we draw the same number of features:
\begin{equation}
\tilde{z}_{c,m}\sim
\mathcal{N}(\gamma_{c,t}\mu_c,\Sigma+\lambda I_d),
\qquad m=1,\ldots,S,
\label{eq:synthetic-features}
\end{equation}
where $S=64$ and
$\gamma_{c,t}=0.9+0.1\,\tau_c/t$ mildly scales each class mean according to its introduction task, ranging from approximately $0.9$ for early classes to $1$ for current classes.
This class-age scaling follows the public GeNGuide code; removing it changes Final accuracy by at most 0.16 points.
We call the copied head fitted on these samples
$\hat{\psi}_t=\operatorname{AlignFC}(\psi_t,\mathcal{B}_t)$.
Only $\hat{\psi}_t$ is optimized, for five epochs using CE, SGD, and cosine learning-rate decay.
Giving every observed class equal representation reduces bias toward recent classes and thereby supports old-class stability.
The aligned classifier $\hat{\psi}_t$ is the classifier that RLT deploys and evaluates; the host parameters and the native classifier remain unchanged, so $\hat{\psi}_t$ can always be rebuilt from $\psi_t$ and $\mathcal{B}_t$.

\paragraph{Task-level procedure.}
Algorithm~\ref{alg:rlt} makes the update order explicit.
Old statistics are transported before new statistics are appended, and all current-task images and temporary feature pairs are discarded after the task.

\par\medskip
\noindent\begin{minipage}{\columnwidth}
\refstepcounter{algorithm}\label{alg:rlt}
\footnotesize
\hrule
\vspace{2pt}
\noindent\textbf{Algorithm \thealgorithm}\quad
\textbf{Reliable Learning and Transport (RLT)}
\vspace{2pt}
\hrule
\vspace{3pt}
\noindent \textbf{Input:} Task stream $\{\mathcal{D}_t\}_{t=1}^{T}$; initial host learner $(h_{\theta,\phi_0},\psi_0)$.\\[1pt]
\textbf{Initialize:} Before task 1, set the class-statistic bank $\mathcal{B}_0$ to empty.\\[1pt]
\textbf{for} $t=1,\ldots,T$ \textbf{do}\\[1pt]
\hspace*{1em}\textbf{if} $t>1$ \textbf{then}
cache the current-task features before training,
$Z_t^-\leftarrow\{z_{t-1}(x_i)\}_{i=1}^{N_t}$; \textbf{end if}\\[1pt]
\hspace*{1em}Train the host learner on the current task $\mathcal{D}_t$ using
$\mathbf{r}_t=\operatorname{Rel}(Z_t,\tilde{\mathbf{y}}_t)$ and Eq.~\eqref{eq:mixed-loss}.\\[1pt]
\hspace*{1em}Extract the features after training, $Z_t^+$, and recompute
$\mathbf{r}_t\leftarrow\operatorname{Rel}(Z_t^+,\tilde{\mathbf{y}}_t)$.\\[1pt]
\hspace*{1em}\textbf{if} $t>1$ \textbf{then}
$(B,b)\leftarrow\operatorname{SafeFit}
(\{z_i^-,z_i^+,r_i\}_{i=1}^{N_t})$;
transport $\mathcal{B}_{t-1}$ with Eq.~\eqref{eq:transport-statistics};
\textbf{end if}\\[1pt]
\hspace*{1em}$\mathcal{S}_t\leftarrow
\operatorname{Stats}(Z_t^+,\tilde{\mathbf{y}}_t,\mathbf{r}_t)$;
append $\mathcal{S}_t$ to obtain $\mathcal{B}_t$.\\[1pt]
\hspace*{1em}$\hat{\psi}_t\leftarrow
\operatorname{AlignFC}(\psi_t,\mathcal{B}_t)$;
evaluate with $\hat{\psi}_t$, then discard $\mathcal{D}_t$ and the temporary features.\\[1pt]
\textbf{end for}\\[1pt]
\textbf{Output:} Trained host, class-statistic bank $\mathcal{B}_T$ and aligned classifier $\hat{\psi}_T$.
\vspace{2pt}
\hrule
\end{minipage}
\par\medskip

\section{Experiments}
\subsection{Experimental Setup}
\paragraph{Datasets.}
We evaluate CIFAR-100~\cite{krizhevskyLearningMultipleLayers2009} in 10-class increments and Stanford Cars~\cite{krause3DObjectRepresentations2013} and ImageNet-R~\cite{hendrycksManyFacesRobustness2021} in 20-class increments.
Following GeNGuide~\cite{kumarGeNGuideGeneralizedNeighbour2025}, CIFAR-100 Superclass forms each task from one five-class semantic superclass; for example, the aquatic-mammals task contains beaver, dolphin, otter, seal, and whale.
The principal noisy condition uses $\eta=20\%$; severity sweeps additionally use 40\% and 60\%.
For CIFAR-100 Superclass, replacement labels remain within the current semantic superclass.
All test labels are clean.
Section~\ref{sec:more-noise} and Supplement~\suppref{sec:supp-structured}{B.3}--\suppref{sec:supp-imagenet-a}{B.6} add pair-flip and instance-dependent noise, noise rates that differ between tasks, noise that is drawn over the whole dataset before the task split, ImageNet-A~\cite{hendrycksNaturalAdversarialExamples2021}, and ImageNet-R with 20 and 50 tasks.

\paragraph{Baselines and implementation.}
We study \textbf{L2P}~\cite{wangLearningPromptContinual2022a}, \textbf{DualPrompt}~\cite{wangDualPromptComplementaryPrompting2022a}, \textbf{CODA-Prompt}~\cite{smithCODAPromptCOntinualDecomposed2023a}, \textbf{InfLoRA}~\cite{liangInfLoRAInterferenceFreeLowRank2024}, \textbf{SD-LoRA}~\cite{wuSDLoRAScalableDecoupled2025}, \textbf{RainbowPrompt}~\cite{hongRainbowPromptDiversityEnhanced2025}, \textbf{CPrompt}~\cite{gaoConsistentPromptingRehearsalFree2024}, and \textbf{LoDA}~\cite{heTaskDrivenSubspaceDecomposition2026}, spanning prompt- and low-rank adaptation.
\textbf{GeNGuide}~\cite{kumarGeNGuideGeneralizedNeighbour2025} is reproduced as a specialized exemplar-free noisy-label CIL comparison.
Our common L2P, DualPrompt, CODA-Prompt, and InfLoRA pipeline builds on PILOT~\cite{sunPILOTPreTrainedModelBased2025}; external implementations are adapted to the same task splits and noise generators.
Each host retains its published optimization and auxiliary objectives.
A paired RLT run changes the supervised loss according to Eq.~\eqref{eq:mixed-loss} and adds the shared post-task statistic, transport, and aligned FC fitting procedure.

\paragraph{Evaluation.}
All methods use a ViT-B/16~\cite{dosovitskiyImageWorth16x162021} pre-trained on ImageNet-21K~\cite{dengImageNetLargeScale2009}.
Main comparisons report mean $\pm$ standard deviation over seeds 1993, 1994, and 1995 for Avg Top-1 (Section~\ref{sec:problem}).
Each RLT comparison is paired with its host under identical class orders and corruption realizations.
We use $K=3$, $\lambda=10^{-4}$, a 0.2 transport holdout, and five classifier-refitting epochs throughout.

\begin{figure}[t]
  \centering
  \includegraphics[width=\columnwidth]{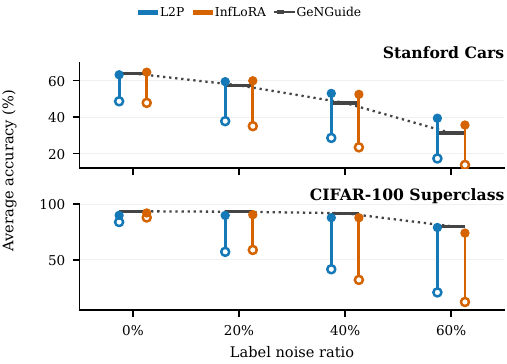}
  \caption{Robustness to increasing label noise on Stanford Cars and CIFAR-100 Superclass.
  Open circles show each native host and filled circles show the corresponding $+\mathrm{RLT}$ result; vertical segments connect each paired comparison.
  The dotted gray trajectory reports GeNGuide.
  Values are three-seed mean task-endpoint (Avg) Top-1 accuracy.}
  \label{fig:noise-sweeps}
\end{figure}

\subsection{Main Results}
Table~\ref{tab:baselines} first establishes that task-local corruption is a general failure mode rather than a weakness of one architecture.
On CIFAR-100, 20\% noise reduces baseline Avg accuracy by 7.60--32.23 points across the eight learners.
Substantial degradation also appears on fine-grained Stanford Cars and ImageNet-R, affecting both prompt and LoRA hosts.

Adding RLT consistently improves the completed paired comparisons.
Across all eight CIFAR-100 hosts, RLT improves noisy Avg accuracy by 7.41--33.24 points and clean Avg accuracy by 0.14--3.08 points.
On Cars, the corresponding gains are 6.19--28.14 points under noise, while clean changes range from $-0.96$ to $+16.82$ points.
Across all eight three-seed ImageNet-R comparisons, noisy Avg accuracy improves by 3.32--36.82 points; clean changes range from $-1.17$ to $+4.51$ points.
The gains therefore persist across the task sequence rather than appearing only at its endpoint.

GeNGuide provides a strong specialized reference, whereas RLT remains attached to each host representation.
RLT is competitive with GeNGuide on CIFAR-100 despite differing host ceilings, and several host+RLT combinations exceed it on Cars and ImageNet-R.
These results support broad host compatibility rather than uniform superiority over a standalone learner.

\begin{table*}[t]
\centering
\fontsize{7.0}{9.8}\selectfont
\renewcommand{\arraystretch}{1.24}
\begin{tabular*}{\textwidth}{@{}l@{\extracolsep{\fill}}l@{\hspace{1.2pt}}l@{\hspace{1.2pt}}l@{\hspace{1.2pt}}l@{\hspace{1.2pt}}l@{\hspace{1.2pt}}l@{}}
\toprule
& \multicolumn{2}{@{\hspace{0.6pt}}c@{\hspace{0.6pt}}}{CIFAR-100}
& \multicolumn{2}{@{\hspace{0.6pt}}c@{\hspace{0.6pt}}}{Stanford Cars}
& \multicolumn{2}{@{\hspace{0.6pt}}c@{\hspace{0.6pt}}}{ImageNet-R} \\
\cmidrule(r){2-3}\cmidrule(r){4-5}\cmidrule(r){6-7}
Method & Clean & 20\% Noise & Clean & 20\% Noise & Clean & 20\% Noise \\
\midrule
\midrule
GeNGuide
& \avgacc{94.64}{0.29} & \avgacc{94.30}{0.21}
& \avgacc{63.87}{0.92} & \avgacc{57.33}{0.56}
& \avgacc{81.03}{0.96} & \avgacc{78.93}{0.80} \\
\midrule
L2P
& \avgacc{88.63}{0.83} & \avgacc{67.13}{1.89}
& \avgacc{48.60}{2.57} & \avgacc{37.72}{0.51}
& \avgacc{75.71}{0.69} & \avgacc{49.75}{0.81} \\
\quad $+\text{RLT}$
& \rltavgstd{91.71}{0.15}{\mathord{\uparrow}\mkern-5mu3.08} & \rltavgstd{91.16}{0.25}{\mathord{\uparrow}\mkern-5mu24.03}
& \rltavgstd{63.13}{1.17}{\mathord{\uparrow}\mkern-5mu14.53} & \rltavgstd{59.36}{1.81}{\mathord{\uparrow}\mkern-5mu21.64}
& \rltavgstd{79.05}{0.50}{\mathord{\uparrow}\mkern-5mu3.34} & \rltavgstd{77.40}{0.74}{\mathord{\uparrow}\mkern-5mu27.65} \\
\addlinespace[0.6pt]
DualPrompt
& \avgacc{89.05}{0.80} & \avgacc{72.42}{0.71}
& \avgacc{46.57}{0.83} & \avgacc{36.23}{0.67}
& \avgacc{71.21}{0.41} & \avgacc{47.28}{0.61} \\
\quad $+\text{RLT}$
& \rltavgstd{91.15}{0.46}{\mathord{\uparrow}\mkern-5mu2.10} & \rltavgstd{90.98}{0.59}{\mathord{\uparrow}\mkern-5mu18.56}
& \rltavgstd{54.84}{2.00}{\mathord{\uparrow}\mkern-5mu8.27} & \rltavgstd{51.00}{1.73}{\mathord{\uparrow}\mkern-5mu14.77}
& \rltavgstd{75.07}{0.44}{\mathord{\uparrow}\mkern-5mu3.86} & \rltavgstd{72.75}{0.53}{\mathord{\uparrow}\mkern-5mu25.47} \\
\addlinespace[0.6pt]
CODA-Prompt
& \avgacc{91.64}{0.33} & \avgacc{67.09}{1.59}
& \avgacc{41.30}{1.17} & \avgacc{30.65}{1.31}
& \avgacc{75.80}{0.16} & \avgacc{44.47}{0.64} \\
\quad $+\text{RLT}$
& \rltavgstd{93.41}{0.07}{\mathord{\uparrow}\mkern-5mu1.77} & \rltavgstd{93.32}{0.10}{\mathord{\uparrow}\mkern-5mu26.23}
& \rltavgstd{51.36}{0.67}{\mathord{\uparrow}\mkern-5mu10.06} & \rltavgstd{47.35}{0.72}{\mathord{\uparrow}\mkern-5mu16.70}
& \rltavgstd{80.31}{0.08}{\mathord{\uparrow}\mkern-5mu4.51} & \rltavgstd{76.88}{0.33}{\mathord{\uparrow}\mkern-5mu32.41} \\
\addlinespace[0.6pt]
InfLoRA
& \avgacc{91.48}{0.15} & \avgacc{72.72}{1.65}
& \avgacc{47.73}{0.67} & \avgacc{34.97}{0.11}
& \avgacc{80.44}{0.32} & \avgacc{53.65}{0.48} \\
\quad $+\text{RLT}$
& \rltavgstd{93.39}{0.08}{\mathord{\uparrow}\mkern-5mu1.91} & \rltavgstd{92.91}{0.22}{\mathord{\uparrow}\mkern-5mu20.19}
& \rltavgstd{64.55}{0.51}{\mathord{\uparrow}\mkern-5mu16.82} & \rltavgstd{59.84}{0.82}{\mathord{\uparrow}\mkern-5mu24.87}
& \rltavgstd{83.81}{0.41}{\mathord{\uparrow}\mkern-5mu3.37} & \rltavgstd{82.20}{0.35}{\mathord{\uparrow}\mkern-5mu28.55} \\
\addlinespace[0.6pt]
SD-LoRA
& \avgacc{92.78}{0.26} & \avgacc{60.55}{1.47}
& \avgacc{65.08}{1.71} & \avgacc{39.41}{0.67}
& \avgacc{81.13}{0.90} & \avgacc{45.63}{0.25} \\
\quad $+\text{RLT}$
& \rltavgstd{93.85}{0.31}{\mathord{\uparrow}\mkern-5mu1.07} & \rltavgstd{93.79}{0.21}{\mathord{\uparrow}\mkern-5mu33.24}
& \rltavgstd{70.86}{1.10}{\mathord{\uparrow}\mkern-5mu5.78} & \rltavgstd{64.75}{1.62}{\mathord{\uparrow}\mkern-5mu25.34}
& \rltavgstd{83.93}{0.62}{\mathord{\uparrow}\mkern-5mu2.80} & \rltavgstd{82.45}{0.77}{\mathord{\uparrow}\mkern-5mu36.82} \\
\addlinespace[0.6pt]
RainbowPrompt
& \avgacc{92.85}{1.01} & \avgacc{73.70}{1.42}
& \avgacc{61.66}{0.21} & \avgacc{43.74}{0.54}
& \avgacc{81.49}{0.94} & \avgacc{73.68}{0.90} \\
\quad $+\text{RLT}$
& \rltavgstd{94.05}{0.59}{\mathord{\uparrow}\mkern-5mu1.20} & \rltavgstd{93.55}{0.74}{\mathord{\uparrow}\mkern-5mu19.85}
& \rltavgstd{65.25}{0.87}{\mathord{\uparrow}\mkern-5mu3.59} & \rltavgstd{60.76}{1.01}{\mathord{\uparrow}\mkern-5mu17.02}
& \rltavgstddown{81.42}{1.17}{0.07} & \rltavgstd{80.32}{1.31}{\mathord{\uparrow}\mkern-5mu6.64} \\
\addlinespace[0.6pt]
CPrompt
& \avgacc{91.98}{0.41} & \avgacc{66.76}{0.46}
& \avgacc{71.30}{1.05} & \avgacc{41.82}{10.73}
& \avgacc{82.48}{1.28} & \avgacc{62.11}{1.20} \\
\quad $+\text{RLT}$
& \rltavgstd{92.47}{0.40}{\mathord{\uparrow}\mkern-5mu0.49} & \rltavgstd{91.91}{0.40}{\mathord{\uparrow}\mkern-5mu25.15}
& \rltavgstd{75.24}{0.85}{\mathord{\uparrow}\mkern-5mu3.94} & \rltavgstd{69.96}{1.00}{\mathord{\uparrow}\mkern-5mu28.14}
& \rltavgstddown{82.44}{1.01}{0.04} & \rltavgstd{81.51}{1.03}{\mathord{\uparrow}\mkern-5mu19.40} \\
\addlinespace[0.6pt]
LoDA
& \avgacc{94.17}{0.15} & \avgacc{86.57}{0.73}
& \avgacc{79.61}{0.94} & \avgacc{67.90}{1.36}
& \avgacc{87.66}{0.75} & \avgacc{82.40}{0.82} \\
\quad $+\text{RLT}$
& \rltavgstd{94.31}{0.16}{\mathord{\uparrow}\mkern-5mu0.14} & \rltavgstd{93.98}{0.17}{\mathord{\uparrow}\mkern-5mu7.41}
& \rltavgstddown{78.65}{1.20}{0.96} & \rltavgstd{74.09}{1.53}{\mathord{\uparrow}\mkern-5mu6.19}
& \rltavgstddown{86.49}{0.56}{1.17} & \rltavgstd{85.72}{0.72}{\mathord{\uparrow}\mkern-5mu3.32} \\
\bottomrule
\end{tabular*}
\normalsize
\caption{Mean task-endpoint (Avg) Top-1 accuracy under clean labels and 20\% task-local symmetric label noise across three datasets.
Results are three-seed mean $\pm$ standard deviation.
Bold upward arrows mark paired Avg-accuracy gains; unbolded downward arrows mark declines.}
\label{tab:baselines}
\end{table*}

\begin{table}[t]
\centering
\scriptsize
\renewcommand{\arraystretch}{1.04}
\begin{tabular*}{\columnwidth}{@{}l@{\hspace{3.2pt}}l@{\extracolsep{\fill}}c@{\hspace{3.2pt}}c@{}}
\toprule
Host & Configuration & CIFAR-100 & Stanford Cars \\
\midrule
\textbf{L2P}
       & CE + Native FC                & $52.29/65.38$ & $30.17/37.97$ \\
       & + Loss routing                & $79.24/85.25$ & $30.80/39.93$ \\
       & + Aligned FC                  & $83.12/87.93$ & $47.93/55.71$ \\
       & + Safe transport (RLT)        & $87.90/91.25$ & $51.96/60.89$ \\
\midrule
\textbf{InfLoRA}
       & CE + Native FC                & $62.30/72.73$ & $22.93/34.87$ \\
       & + Loss routing                & $85.87/91.07$ & $38.42/45.76$ \\
       & + Aligned FC                  & $89.20/92.80$ & $48.73/53.94$ \\
       & + Safe transport (RLT)        & $88.95/93.10$ & $58.69/60.78$ \\
\bottomrule
\end{tabular*}
\normalsize
\caption{Cumulative components ablation under 20\% task-local symmetric noise using seed 1993.
Cells report final/mean task-endpoint Top-1 (Final/Avg).
Each row adds the named component to the preceding configuration; the last row is complete RLT.
Stanford Cars Final values in the first and last rows use the same diagnostic evaluations as Table~\ref{tab:component-swap}.}
\label{tab:component-ablation}
\end{table}

\subsection{Robustness to Noise Severity and Noise Type}
\label{sec:more-noise}
Figure~\ref{fig:noise-sweeps} evaluates whether performance persists beyond the principal 20\% condition.
At 60\% task-local noise, RLT improves Avg accuracy by 22.07 and 21.87 points for L2P and InfLoRA on Cars.
Under superclass corruption, where unmodified hosts deteriorate particularly rapidly, RLT retains 78.98 and 73.99 Avg accuracy for the same two hosts.

RLT also improves every setting with structured noise that we tested (seed 1993).
Under instance-dependent noise a wrong label goes to the class that the image resembles most; under pair-flip noise all wrong labels of a class go to one class.
Over 16 settings with L2P and InfLoRA on CIFAR-100 and Cars, both noise types and rates of 20\% and 40\%, RLT raises Final accuracy by 12.8 to 36.1 points.
When the noise rate varies from 0\% to 40\% between tasks, with more errors on harder tasks, the Final accuracy of RLT stays within 0.8 points of its accuracy under uniform 20\% noise, while native InfLoRA drops from 62.3 to 50.0.
When 20\% of all labels are corrupted over the whole dataset before the task split, about 91\% of the wrong labels belong to images of another task.
This noise harms the hosts much less (native L2P and InfLoRA reach 84.2 and 83.6 Final accuracy on CIFAR-100), and RLT still adds 4.0 and 6.1 points, which brings it to its accuracy with clean labels (three seeds).

\subsection{Ablation Studies}
We ablate RLT with L2P and InfLoRA on CIFAR-100 and Stanford Cars (seed 1993, 20\% noise, the same class order and noise as the main comparison).
The variants of the bank, transport and aligned classifier are evaluated on the same reliability-routed checkpoint.

Table~\ref{tab:component-ablation} presents a cumulative ablation.
Starting from the host's native CE-trained classifier, we add reliability-based loss routing, reliability-weighted class statistics with aligned FC fitting, and reliability-guided safe transport in Eq.~\eqref{eq:safe-transport}.
The final row is complete RLT.
Each component helps most where its failure is strongest.
Routing helps most where noise damages the classifier (CIFAR-100 and ImageNet-R), the aligned classifier helps most where the native head is weak (Cars), and transport helps where the stored statistics drift (L2P, and InfLoRA on Cars).
Elsewhere transport changes little, because the held-out pairs shrink it when there is little drift to correct; on RainbowPrompt, whose features drift little, it lowers Final accuracy by up to 1.3 points.
Supplement~\suppref{sec:supp-ablation3}{C.5} repeats the ablation over three seeds and adds ImageNet-R and RainbowPrompt; over these eight settings, each step raises the mean Avg accuracy.

\paragraph{Comparison with drift correction.}
We compare RLT with the closest drift-correction methods under the same statistics bank, noise and classifier refit (seed 1993).
SLDC-style transport fits a ridge map shrunk toward identity, and SLCA-style alignment refits the classifier without transport; neither uses reliability.
On the CE-trained hosts at 20\% noise (L2P and InfLoRA on CIFAR-100 and Cars), RLT's transport and refit reach a mean Final accuracy of 67.8, against 63.1 for SLDC-style transport and 57.6 for SLCA-style alignment; with routed training, full RLT reaches 71.9.
On the routed checkpoints (eight settings, clean and 20\% noise), the means are 72.8, 67.9 and 67.3.
SLDC-style transport is better on L2P, by up to 4.7 points, but it fails on InfLoRA with Cars (37.4 against 58.7); Supplement~\suppref{sec:supp-drift}{B.7} lists every setting.

\paragraph{Reliability of the score.}
\label{sec:reliability}
At 20\% symmetric noise, $r$ finds the corrupted labels with an AUROC of 0.98 on CIFAR-100 and 0.91 on Cars (L2P), and fewer than 1\% of corrupted samples receive $r\geq0.5$.
The main error is a false alarm: 13\% of the correctly labeled samples on CIFAR-100 and 46\% on Cars receive $r<0.5$.
Cars is fine-grained, with about 40 training images per class, and other classes lie almost as close as the own class (cosine distance 0.42 against 0.38; 0.50 against 0.32 on CIFAR-100).
A Cars class has more false alarms when another class lies close to it (Spearman $\rho=-0.64$ for both hosts), and about half of the neighbors of a false alarm are correctly labeled images of another class (Supplement~\suppref{sec:supp-false-alarms}{D.2}).
With the true corruption mask in place of $r$, RLT gains 3.0 and 3.9 Final points on Cars (L2P and InfLoRA, three seeds), and removing only the false alarms recovers 2.7 and 3.7 of them; this cost is small next to the gains of RLT on Cars (22.1 and 32.4 Final points).
Clustered errors fool $r$ more often: under 20\% instance-dependent noise on CIFAR-100, 16\% of the corrupted samples receive $r\geq0.5$ and the AUROC falls to 0.94, but RLT still improves every structured-noise setting.

\subsection{Runtime and Memory}

RLT adds 24.1 and 51.2 minutes to L2P and InfLoRA on CIFAR-100, and 4.1 and 11.3 minutes on Cars.
For L2P on CIFAR-100, 10.3 of the added 24.1 minutes are spent on the statistics, transport, classifier refit and evaluation; the rest is spent during training.
Its retained classifier state is 2.84\,MiB on CIFAR-100 and 3.40\,MiB on Cars, 79 and 130 times smaller than GeNGuide (one L40S GPU; Supplement~\suppref{sec:supp-runtime}{B.12}).

\section{Conclusion}
We studied exemplar-free PTM-CIL under label noise, where wrong labels corrupt learning on the current task and later updates make the stored old-class statistics stale.
RLT addresses both with one neighborhood-reliability score that routes the loss, weights the class statistics and guards their transport, followed by an aligned classifier.
Across prompt- and LoRA-based methods, three datasets and several noise types, RLT improves noisy-label performance while largely preserving clean-label accuracy.
These results show that methods which keep class-level information across tasks must account for the changing feature space.

\paragraph{Limitations.}
RLT assumes that neighbor agreement indicates a correct label and that a guarded scaled orthogonal map approximates feature drift.
On fine-grained data the score raises many false alarms, and clustered errors can receive a high score.
All noise in our evaluation is synthetic; naturally noisy datasets and images from outside the label set remain untested.

\bibliography{aaai2027}

\begin{thebibliography}{60}
\providecommand{\natexlab}[1]{#1}

\bibitem[{Bang et~al.(2022)Bang, Koh, Park, Song, Ha, and Choi}]{bangOnlineContinualLearning2022}
Bang, J.; Koh, H.; Park, S.; Song, H.; Ha, J.-W.; and Choi, J. 2022.
\newblock Online Continual Learning on a Contaminated Data Stream with Blurry Task Boundaries.
\newblock In \emph{Proceedings of the IEEE/CVF Conference on Computer Vision and Pattern Recognition}.

\bibitem[{Caccia et~al.(2022)Caccia, Aljundi, Asadi, Tuytelaars, Pineau, and Belilovsky}]{caccianew}
Caccia, L.; Aljundi, R.; Asadi, N.; Tuytelaars, T.; Pineau, J.; and Belilovsky, E. 2022.
\newblock New Insights on Reducing Abrupt Representation Change in Online Continual Learning.
\newblock In \emph{International Conference on Learning Representations}.

\bibitem[{Caron et~al.(2021)Caron, Touvron, Misra, J{\'e}gou, Mairal, Bojanowski, and Joulin}]{caronEmergingPropertiesSelfSupervised2021}
Caron, M.; Touvron, H.; Misra, I.; J{\'e}gou, H.; Mairal, J.; Bojanowski, P.; and Joulin, A. 2021.
\newblock Emerging Properties in Self-Supervised Vision Transformers.
\newblock In \emph{Proceedings of the IEEE/CVF International Conference on Computer Vision}, 9650--9660.

\bibitem[{Cheng et~al.(2024)Cheng, Ma, Wang, Zong, and Liu}]{chengNLOCLNoiseLabeledOnline2024}
Cheng, K.; Ma, Y.; Wang, G.; Zong, L.; and Liu, X. 2024.
\newblock {NLOCL}: Noise-Labeled Online Continual Learning.
\newblock \emph{Electronics}, 13(13): 2560.

\bibitem[{Deng et~al.(2009)Deng, Dong, Socher, Li, Li, and Fei-Fei}]{dengImageNetLargeScale2009}
Deng, J.; Dong, W.; Socher, R.; Li, L.-J.; Li, K.; and Fei-Fei, L. 2009.
\newblock {ImageNet}: A Large-Scale Hierarchical Image Database.
\newblock In \emph{Proceedings of the IEEE Conference on Computer Vision and Pattern Recognition}, 248--255.

\bibitem[{Dosovitskiy et~al.(2021)Dosovitskiy, Beyer, Kolesnikov, Weissenborn, Zhai, Unterthiner, Dehghani, Minderer, Heigold, Gelly, Uszkoreit, and Houlsby}]{dosovitskiyImageWorth16x162021}
Dosovitskiy, A.; Beyer, L.; Kolesnikov, A.; Weissenborn, D.; Zhai, X.; Unterthiner, T.; Dehghani, M.; Minderer, M.; Heigold, G.; Gelly, S.; Uszkoreit, J.; and Houlsby, N. 2021.
\newblock An Image Is Worth 16x16 Words: Transformers for Image Recognition at Scale.
\newblock In \emph{International Conference on Learning Representations}.

\bibitem[{Fukuda, Kera, and Kawamoto(2025)}]{fukudaAdapterMergingCentroid2025}
Fukuda, T.; Kera, H.; and Kawamoto, K. 2025.
\newblock Adapter Merging with Centroid Prototype Mapping for Scalable Class-Incremental Learning.
\newblock In \emph{Proceedings of the IEEE/CVF Conference on Computer Vision and Pattern Recognition}, 4884--4893.

\bibitem[{Gao et~al.(2023)Gao, Zhao, Sun, Xi, Zhang, Ghanem, and Zhang}]{gaoUnifiedContinualLearning2023}
Gao, Q.; Zhao, C.; Sun, Y.; Xi, T.; Zhang, G.; Ghanem, B.; and Zhang, J. 2023.
\newblock A Unified Continual Learning Framework with General Parameter-Efficient Tuning.
\newblock In \emph{Proceedings of the IEEE/CVF International Conference on Computer Vision}, 11483--11493.

\bibitem[{Gao, Cen, and Chang(2024)}]{gaoConsistentPromptingRehearsalFree2024}
Gao, Z.; Cen, J.; and Chang, X. 2024.
\newblock Consistent Prompting for Rehearsal-Free Continual Learning.
\newblock In \emph{Proceedings of the IEEE/CVF Conference on Computer Vision and Pattern Recognition}, 28463--28473.

\bibitem[{Ghosh, Kumar, and Sastry(2017)}]{ghoshRobustLossFunctions2017}
Ghosh, A.; Kumar, H.; and Sastry, P.~S. 2017.
\newblock Robust Loss Functions under Label Noise for Deep Neural Networks.
\newblock In \emph{Proceedings of the AAAI Conference on Artificial Intelligence}, volume~31.

\bibitem[{Gomez-Villa et~al.(2024)Gomez-Villa, Goswami, Wang, Bagdanov, Twardowski, and van~de Weijer}]{gomezvillaExemplarFreeContinualRepresentation2024}
Gomez-Villa, A.; Goswami, D.; Wang, K.; Bagdanov, A.~D.; Twardowski, B.; and van~de Weijer, J. 2024.
\newblock Exemplar-Free Continual Representation Learning via Learnable Drift Compensation.
\newblock In \emph{Proceedings of the European Conference on Computer Vision (ECCV)}.

\bibitem[{Goswami et~al.(2023)Goswami, Liu, Twardowski, and van~de Weijer}]{goswamiFeCAMExploitingHeterogeneity2023}
Goswami, D.; Liu, Y.; Twardowski, B.; and van~de Weijer, J. 2023.
\newblock {FeCAM}: Exploiting the Heterogeneity of Class Distributions in Exemplar-Free Continual Learning.
\newblock In \emph{Advances in Neural Information Processing Systems}, volume~36.

\bibitem[{Goswami et~al.(2024)Goswami, Soutif-Cormerais, Liu, Kamath, Twardowski, and van~de Weijer}]{goswamiResurrectingOldClasses2024}
Goswami, D.; Soutif-Cormerais, A.; Liu, Y.; Kamath, S.; Twardowski, B.; and van~de Weijer, J. 2024.
\newblock Resurrecting Old Classes with New Data for Exemplar-Free Continual Learning.
\newblock In \emph{Proceedings of the IEEE/CVF Conference on Computer Vision and Pattern Recognition}.

\bibitem[{He(2024)}]{he2024gradient}
He, J. 2024.
\newblock Gradient Reweighting: Towards Imbalanced Class-Incremental Learning.
\newblock In \emph{Proceedings of the {IEEE/CVF} Conference on Computer Vision and Pattern Recognition}, 16668--16677.

\bibitem[{He, Duan, and Zhu(2025)}]{he2025cllora}
He, J.; Duan, Z.; and Zhu, F. 2025.
\newblock {CL-LoRA}: Continual Low-Rank Adaptation for Rehearsal-Free Class-Incremental Learning.
\newblock In \emph{Proceedings of the {IEEE/CVF} Conference on Computer Vision and Pattern Recognition}, 30534--30544.

\bibitem[{He et~al.(2020)He, Mao, Shao, and Zhu}]{he2020incremental}
He, J.; Mao, R.; Shao, Z.; and Zhu, F. 2020.
\newblock Incremental Learning in Online Scenario.
\newblock In \emph{Proceedings of the {IEEE/CVF} Conference on Computer Vision and Pattern Recognition}, 13926--13935.

\bibitem[{He et~al.(2026)He, Cheng, Wang, Yang, Wang, and Gao}]{heTaskDrivenSubspaceDecomposition2026}
He, L.; Cheng, D.; Wang, H.; Yang, X.; Wang, N.; and Gao, X. 2026.
\newblock Task-Driven Subspace Decomposition for Knowledge Sharing and Isolation in LoRA-Based Continual Learning.
\newblock In \emph{Proceedings of the 43rd International Conference on Machine Learning}, volume 306 of \emph{Proceedings of Machine Learning Research}.

\bibitem[{He et~al.(2025)He, Fang, Xu, Cui, Li, Chen, Zeng, and Zhuang}]{heSemanticShiftDualProjection2025}
He, R.; Fang, D.; Xu, Y.; Cui, Y.; Li, M.; Chen, C.; Zeng, Z.; and Zhuang, H. 2025.
\newblock Semantic Shift Estimation via Dual-Projection and Classifier Reconstruction for Exemplar-Free Class-Incremental Learning.
\newblock In \emph{Proceedings of the 42nd International Conference on Machine Learning}, 22392--22406.

\bibitem[{Hendrycks et~al.(2021{\natexlab{a}})Hendrycks, Basart, Mu, Kadavath, Wang, Dorundo, Desai, Zhu, Parajuli, Guo, Song, Steinhardt, and Gilmer}]{hendrycksManyFacesRobustness2021}
Hendrycks, D.; Basart, S.; Mu, N.; Kadavath, S.; Wang, F.; Dorundo, E.; Desai, R.; Zhu, T.; Parajuli, S.; Guo, M.; Song, D.; Steinhardt, J.; and Gilmer, J. 2021{\natexlab{a}}.
\newblock The Many Faces of Robustness: A Critical Analysis of Out-of-Distribution Generalization.
\newblock In \emph{Proceedings of the IEEE/CVF International Conference on Computer Vision}, 8340--8349.

\bibitem[{Hendrycks et~al.(2021{\natexlab{b}})Hendrycks, Zhao, Basart, Steinhardt, and Song}]{hendrycksNaturalAdversarialExamples2021}
Hendrycks, D.; Zhao, K.; Basart, S.; Steinhardt, J.; and Song, D. 2021{\natexlab{b}}.
\newblock Natural Adversarial Examples.
\newblock In \emph{Proceedings of the IEEE/CVF Conference on Computer Vision and Pattern Recognition}, 15262--15271.

\bibitem[{Hong, Kim, and Kim(2025)}]{hongRainbowPromptDiversityEnhanced2025}
Hong, K.; Kim, G.-h.; and Kim, E. 2025.
\newblock {RainbowPrompt}: Diversity-Enhanced Prompt-Evolving for Continual Learning.
\newblock In \emph{Proceedings of the IEEE/CVF International Conference on Computer Vision}, 1130--1140.

\bibitem[{Hu et~al.(2022)Hu, Shen, Wallis, Allen-Zhu, Li, Wang, Wang, and Chen}]{huLoRALowRank2022}
Hu, E.~J.; Shen, Y.; Wallis, P.; Allen-Zhu, Z.; Li, Y.; Wang, S.; Wang, L.; and Chen, W. 2022.
\newblock {LoRA}: Low-Rank Adaptation of Large Language Models.
\newblock In \emph{International Conference on Learning Representations}.

\bibitem[{Karim et~al.(2022)Karim, Khalid, Esmaeili, and Rahnavard}]{karimCNLLSemisupervisedApproach2022}
Karim, N.; Khalid, U.; Esmaeili, A.; and Rahnavard, N. 2022.
\newblock {CNLL}: A Semi-Supervised Approach for Continual Noisy Label Learning.
\newblock In \emph{Proceedings of the IEEE/CVF Conference on Computer Vision and Pattern Recognition Workshops}.

\bibitem[{Kim et~al.(2021)Kim, Jeong, Moon, and Kim}]{kimContinualLearningNoisy2021a}
Kim, C.~D.; Jeong, J.; Moon, S.; and Kim, G. 2021.
\newblock Continual Learning on Noisy Data Streams via Self-Purified Replay.
\newblock In \emph{Proceedings of the IEEE/CVF International Conference on Computer Vision}.

\bibitem[{Krause et~al.(2013)Krause, Stark, Deng, and Fei-Fei}]{krause3DObjectRepresentations2013}
Krause, J.; Stark, M.; Deng, J.; and Fei-Fei, L. 2013.
\newblock 3D Object Representations for Fine-Grained Categorization.
\newblock In \emph{Proceedings of the IEEE International Conference on Computer Vision Workshops}, 554--561.

\bibitem[{Krizhevsky(2009)}]{krizhevskyLearningMultipleLayers2009}
Krizhevsky, A. 2009.
\newblock Learning Multiple Layers of Features from Tiny Images.
\newblock Technical report, University of Toronto.

\bibitem[{Kumar, Kalla, and Biswas(2025)}]{kumarGeNGuideGeneralizedNeighbour2025}
Kumar, A.; Kalla, J.; and Biswas, S. 2025.
\newblock {GeNGuide}: Generalized Neighbour Guidance Framework for Noisy Class Incremental Learning.
\newblock In \emph{International Joint Conference on Neural Networks}, 1--8.

\bibitem[{Lee et~al.(2019)Lee, Yun, Lee, Lee, Li, and Shin}]{leeRobustInferenceGenerative2019a}
Lee, K.; Yun, S.; Lee, K.; Lee, H.; Li, B.; and Shin, J. 2019.
\newblock Robust Inference via Generative Classifiers for Handling Noisy Labels.
\newblock In \emph{Proceedings of the 36th International Conference on Machine Learning}, 3763--3772.

\bibitem[{Li, Socher, and Hoi(2020)}]{liDivideMixLearningNoisy2020}
Li, J.; Socher, R.; and Hoi, S. C.~H. 2020.
\newblock {DivideMix}: Learning with Noisy Labels as Semi-Supervised Learning.
\newblock In \emph{International Conference on Learning Representations}.

\bibitem[{Li, Peng, and Zhou(2024)}]{liFCSFeatureCalibration2024}
Li, Q.; Peng, Y.; and Zhou, J. 2024.
\newblock {FCS}: Feature Calibration and Separation for Non-Exemplar Class Incremental Learning.
\newblock In \emph{Proceedings of the IEEE/CVF Conference on Computer Vision and Pattern Recognition}, 28495--28504.

\bibitem[{Li, Yang, and Zhou(2026)}]{liNamingLearnClass2026}
Li, Q.; Yang, X.; and Zhou, J. 2026.
\newblock Naming to Learn: Class Incremental Learning for Vision-Language Model with Unlabeled Data.
\newblock In \emph{International Conference on Learning Representations}.

\bibitem[{Liang and Li(2024)}]{liangInfLoRAInterferenceFreeLowRank2024}
Liang, Y.-S.; and Li, W.-J. 2024.
\newblock {InfLoRA}: Interference-Free Low-Rank Adaptation for Continual Learning.
\newblock In \emph{Proceedings of the IEEE/CVF Conference on Computer Vision and Pattern Recognition}, 23638--23647.

\bibitem[{Lopez-Paz and Ranzato(2017)}]{lopezpaz2017gem}
Lopez-Paz, D.; and Ranzato, M. 2017.
\newblock Gradient Episodic Memory for Continual Learning.
\newblock In \emph{Advances in Neural Information Processing Systems}, volume~30, 6467--6476.

\bibitem[{Ma et~al.(2022)Ma, Wu, Yu, and Yang}]{maLearningNoisyLabels2022}
Ma, F.; Wu, Y.; Yu, X.; and Yang, Y. 2022.
\newblock Learning With Noisy Labels via Self-Reweighting From Class Centroids.
\newblock \emph{IEEE Transactions on Neural Networks and Learning Systems}.

\bibitem[{McDonnell et~al.(2023)McDonnell, Gong, Parvaneh, Abbasnejad, and van~den Hengel}]{mcdonnellRanPACRandomProjections2023}
McDonnell, M.~D.; Gong, D.; Parvaneh, A.; Abbasnejad, E.; and van~den Hengel, A. 2023.
\newblock {RanPAC}: Random Projections and Pre-Trained Models for Continual Learning.
\newblock In \emph{Advances in Neural Information Processing Systems}, volume~36.

\bibitem[{Millunzi et~al.(2026)Millunzi, Bonicelli, Porrello, Credi, Kolm, and Calderara}]{millunziEARLEmbracingAmnesic2026}
Millunzi, M.; Bonicelli, L.; Porrello, A.; Credi, J.; Kolm, P.~N.; and Calderara, S. 2026.
\newblock {EARL}: Embracing Amnesic Replay for Learning with Noisy Labels.
\newblock \emph{Pattern Recognition}, 179: 113514.

\bibitem[{Pan et~al.(2025)Pan, Li, Tang, Huang, Fang, Liu, Wang, Yu, and Shi}]{panNLPromptNoiseLabel2025}
Pan, B.; Li, Q.; Tang, X.; Huang, W.; Fang, Z.; Liu, F.; Wang, J.; Yu, J.; and Shi, Y. 2025.
\newblock {NLPrompt}: Noise-Label Prompt Learning for Vision-Language Models.
\newblock In \emph{Proceedings of the IEEE/CVF Conference on Computer Vision and Pattern Recognition}, 19963--19973.

\bibitem[{Rao et~al.(2026)Rao, Xu, Li, Zhao, Liu, Ha, and Alippi}]{raoCompensatingDistributionDrifts2026}
Rao, X.; Xu, S.; Li, Z.; Zhao, B.; Liu, D.; Ha, M.; and Alippi, C. 2026.
\newblock Compensating Distribution Drifts in Continual Learning with Pre-Trained Vision Transformers.
\newblock In \emph{Proceedings of the AAAI Conference on Artificial Intelligence}, volume~40, 25090--25098.

\bibitem[{Rebuffi et~al.(2017)Rebuffi, Kolesnikov, Sperl, and Lampert}]{rebuffi2017icarl}
Rebuffi, S.-A.; Kolesnikov, A.; Sperl, G.; and Lampert, C.~H. 2017.
\newblock {iCaRL}: Incremental Classifier and Representation Learning.
\newblock In \emph{Proceedings of the {IEEE} Conference on Computer Vision and Pattern Recognition}, 2001--2010.

\bibitem[{Sarfraz, Arani, and Zonooz(2023)}]{sarfrazErrorSensitivityModulation2023}
Sarfraz, F.; Arani, E.; and Zonooz, B. 2023.
\newblock Error Sensitivity Modulation Based Experience Replay: Mitigating Abrupt Representation Drift in Continual Learning.
\newblock In \emph{International Conference on Learning Representations}.

\bibitem[{Smith et~al.(2023)Smith, Karlinsky, Gutta, Cascante-Bonilla, Kim, Arbelle, Panda, Feris, and Kira}]{smithCODAPromptCOntinualDecomposed2023a}
Smith, J.~S.; Karlinsky, L.; Gutta, V.; Cascante-Bonilla, P.; Kim, D.; Arbelle, A.; Panda, R.; Feris, R.; and Kira, Z. 2023.
\newblock {CODA-Prompt}: COntinual Decomposed Attention-Based Prompting for Rehearsal-Free Continual Learning.
\newblock In \emph{Proceedings of the IEEE/CVF Conference on Computer Vision and Pattern Recognition}, 11909--11919.

\bibitem[{Song et~al.(2022)Song, Kim, Park, Shin, and Lee}]{songLearningNoisyLabels2022}
Song, H.; Kim, M.; Park, D.; Shin, Y.; and Lee, J.-G. 2022.
\newblock Learning from Noisy Labels with Deep Neural Networks: A Survey.
\newblock \emph{IEEE Transactions on Neural Networks and Learning Systems}.

\bibitem[{Stein et~al.(2026)Stein, Mahyari, Francia, El-Sheikh, and He}]{stein2026lsapast}
Stein, K.; Mahyari, A.~A.; Francia, G., III; El-Sheikh, E.; and He, J. 2026.
\newblock {LSA-PAST}: Layer-Specific Adaptation and Prototype Transport for Compositional Incremental Learning.
\newblock arXiv:2610.27203.

\bibitem[{Sun et~al.(2025)Sun, Zhou, Zhan, and Ye}]{sunPILOTPreTrainedModelBased2025}
Sun, H.-L.; Zhou, D.-W.; Zhan, D.-C.; and Ye, H.-J. 2025.
\newblock {PILOT}: A Pre-Trained Model-Based Continual Learning Toolbox.
\newblock \emph{Science China Information Sciences}, 68(4): 147101.

\bibitem[{Tan et~al.(2024)Tan, Zhou, Xiang, Wang, Wu, and Li}]{tanSemanticallyShiftedIncremental2024}
Tan, Y.; Zhou, Q.; Xiang, X.; Wang, K.; Wu, Y.; and Li, Y. 2024.
\newblock Semantically-Shifted Incremental Adapter-Tuning Is a Continual {ViTransformer}.
\newblock In \emph{Proceedings of the IEEE/CVF Conference on Computer Vision and Pattern Recognition}, 23252--23262.

\bibitem[{Umeyama(1991)}]{umeyamaLeastSquaresEstimation1991}
Umeyama, S. 1991.
\newblock Least-Squares Estimation of Transformation Parameters Between Two Point Patterns.
\newblock \emph{IEEE Transactions on Pattern Analysis and Machine Intelligence}, 13(4): 376--380.

\bibitem[{Van~de Ven, Tuytelaars, and Tolias(2022)}]{van2022three}
Van~de Ven, G.~M.; Tuytelaars, T.; and Tolias, A.~S. 2022.
\newblock Three types of incremental learning.
\newblock \emph{Nature Machine Intelligence}, 4(12): 1185--1197.

\bibitem[{Wang et~al.(2023{\natexlab{a}})Wang, Xie, Zhang, Huang, Su, and Zhu}]{wangHierarchicalDecompositionPromptBased2023}
Wang, L.; Xie, J.; Zhang, X.; Huang, M.; Su, H.; and Zhu, J. 2023{\natexlab{a}}.
\newblock Hierarchical Decomposition of Prompt-Based Continual Learning: Rethinking Obscured Sub-optimality.
\newblock In \emph{Advances in Neural Information Processing Systems}, volume~36.

\bibitem[{Wang et~al.(2023{\natexlab{b}})Wang, Ma, Huang, Wang, Su, and Hong}]{wangIsolationImpartialAggregation2023}
Wang, Y.; Ma, Z.; Huang, Z.; Wang, Y.; Su, Z.; and Hong, X. 2023{\natexlab{b}}.
\newblock Isolation and Impartial Aggregation: A Paradigm of Incremental Learning without Interference.
\newblock In \emph{Proceedings of the AAAI Conference on Artificial Intelligence}, volume~37, 10209--10217.

\bibitem[{Wang et~al.(2022{\natexlab{a}})Wang, Zhang, Ebrahimi, Sun, Zhang, Lee, Ren, Su, Perot, Dy, and Pfister}]{wangDualPromptComplementaryPrompting2022a}
Wang, Z.; Zhang, Z.; Ebrahimi, S.; Sun, R.; Zhang, H.; Lee, C.-Y.; Ren, X.; Su, G.; Perot, V.; Dy, J.; and Pfister, T. 2022{\natexlab{a}}.
\newblock {DualPrompt}: Complementary Prompting for Rehearsal-Free Continual Learning.
\newblock In \emph{European Conference on Computer Vision}, 631--648.

\bibitem[{Wang et~al.(2022{\natexlab{b}})Wang, Zhang, Lee, Zhang, Sun, Ren, Su, Perot, Dy, and Pfister}]{wangLearningPromptContinual2022a}
Wang, Z.; Zhang, Z.; Lee, C.-Y.; Zhang, H.; Sun, R.; Ren, X.; Su, G.; Perot, V.; Dy, J.; and Pfister, T. 2022{\natexlab{b}}.
\newblock Learning to Prompt for Continual Learning.
\newblock In \emph{Proceedings of the IEEE/CVF Conference on Computer Vision and Pattern Recognition}, 139--149.

\bibitem[{Wu et~al.(2025{\natexlab{a}})Wu, Cheng, Tang, Zhu, Fang, Zhang, and Wang}]{wuNavigatingSemanticDrift2025}
Wu, F.; Cheng, L.; Tang, S.; Zhu, X.; Fang, C.; Zhang, D.; and Wang, M. 2025{\natexlab{a}}.
\newblock Navigating Semantic Drift in Task-Agnostic Class-Incremental Learning.
\newblock In \emph{Proceedings of the 42nd International Conference on Machine Learning}, 67172--67183.

\bibitem[{Wu et~al.(2025{\natexlab{b}})Wu, Piao, Huang, Wang, Li, Pfister, Meng, Ma, and Wei}]{wuSDLoRAScalableDecoupled2025}
Wu, Y.; Piao, H.; Huang, L.-K.; Wang, R.; Li, W.; Pfister, H.; Meng, D.; Ma, K.; and Wei, Y. 2025{\natexlab{b}}.
\newblock {SD-LoRA}: Scalable Decoupled Low-Rank Adaptation for Class Incremental Learning.
\newblock In \emph{International Conference on Learning Representations}.

\bibitem[{Yang et~al.(2025)Yang, Lai, Meng, Cao, and Yang}]{yangRaceRobustAdaptive2025a}
Yang, X.; Lai, G.; Meng, D.; Cao, X.-M.; and Yang, X. 2025.
\newblock {RACE}: Robust Adaptive and Clustering Elimination for Noisy Labels in Continual Learning.
\newblock \emph{Knowledge-Based Systems}, 324: 113783.

\bibitem[{Yu et~al.(2020)Yu, Twardowski, Liu, Herranz, Wang, Cheng, Jui, and van~de Weijer}]{yuSemanticDriftCompensation2020}
Yu, L.; Twardowski, B.; Liu, X.; Herranz, L.; Wang, K.; Cheng, Y.; Jui, S.; and van~de Weijer, J. 2020.
\newblock Semantic Drift Compensation for Class-Incremental Learning.
\newblock In \emph{Proceedings of the IEEE/CVF Conference on Computer Vision and Pattern Recognition}, 6982--6991.

\bibitem[{Yu et~al.(2026)Yu, Qiu, Yang, Zhao, Dong, Zhu, Chen, Ma, Liu, and He}]{yu2026pmlora}
Yu, X.; Qiu, P.; Yang, J.; Zhao, X.; Dong, X.; Zhu, W.; Chen, X.; Ma, W.; Liu, X.; and He, J. 2026.
\newblock {PM-LoRA}: Scalable Continual Learning via Progressive Merging of Low Rank Adapters.
\newblock In \emph{Advances in Neural Information Processing Systems}.

\bibitem[{Zhang et~al.(2023)Zhang, Wang, Kang, Chen, and Wei}]{zhangSLCASlowLearner2023}
Zhang, G.; Wang, L.; Kang, G.; Chen, L.; and Wei, Y. 2023.
\newblock {SLCA}: Slow Learner with Classifier Alignment for Continual Learning on a Pre-trained Model.
\newblock In \emph{Proceedings of the IEEE/CVF International Conference on Computer Vision}.

\bibitem[{Zhang et~al.(2024)Zhang, Li, Wang, Li, and Liu}]{zhangLearningNoisyLabels2024}
Zhang, S.; Li, Y.; Wang, Z.; Li, J.; and Liu, C. 2024.
\newblock Learning with Noisy Labels Using Hyperspherical Margin Weighting.
\newblock In \emph{Proceedings of the AAAI Conference on Artificial Intelligence}, volume~38.

\bibitem[{Zhou et~al.(2024{\natexlab{a}})Zhou, Sun, Ning, Ye, and Zhan}]{zhou2024continual}
Zhou, D.-W.; Sun, H.-L.; Ning, J.; Ye, H.-J.; and Zhan, D.-C. 2024{\natexlab{a}}.
\newblock Continual learning with pre-trained models: a survey.
\newblock In \emph{Proceedings of the Thirty-Third International Joint Conference on Artificial Intelligence}, 8363--8371.

\bibitem[{Zhou et~al.(2024{\natexlab{b}})Zhou, Sun, Ye, and Zhan}]{zhouExpandableSubspaceEnsemble2024}
Zhou, D.-W.; Sun, H.-L.; Ye, H.-J.; and Zhan, D.-C. 2024{\natexlab{b}}.
\newblock Expandable Subspace Ensemble for Pre-Trained Model-Based Class-Incremental Learning.
\newblock In \emph{Proceedings of the IEEE/CVF Conference on Computer Vision and Pattern Recognition}, 23554--23564.

\end{thebibliography}

\clearpage

\setcounter{figure}{0}
\setcounter{table}{0}
\setcounter{equation}{0}
\setcounter{footnote}{0}
\renewcommand{\thetable}{S\arabic{table}}
\renewcommand{\thefigure}{S\arabic{figure}}
\renewcommand{\theequation}{S\arabic{equation}}
\setcounter{section}{0}
\setcounter{secnumdepth}{4}
\renewcommand{\thesection}{\Alph{section}}
\makeatletter\@addtoreset{paragraph}{section}\makeatother
\renewcommand{\theparagraph}{\thesection.\arabic{paragraph}}
\captionsetup{justification=raggedright,singlelinecheck=false}

\makeatletter
\setlength{\@fptop}{0pt}
\setlength{\@fpsep}{12pt plus 2pt}
\setlength{\@fpbot}{0pt plus 1fil}
\setlength{\@dblfptop}{0pt}
\setlength{\@dblfpsep}{12pt plus 2pt}
\setlength{\@dblfpbot}{0pt plus 1fil}
\makeatother
\setcounter{topnumber}{5}
\setcounter{dbltopnumber}{5}
\renewcommand{\topfraction}{0.95}
\renewcommand{\dbltopfraction}{0.95}
\renewcommand{\textfraction}{0.05}
\renewcommand{\floatpagefraction}{0.82}
\renewcommand{\dblfloatpagefraction}{0.82}

\newcommand{\finalavg}[4]{$#1{\pm}#2/#3{\pm}#4$}
\newcommand{\rltfinalavg}[3]{$#1/#2\,(\boldsymbol{#3})$}
\newcommand{\rltfinalavgstd}[5]{$#1{\pm}#2/#3{\pm}#4\,(\boldsymbol{#5})$}
\newcommand{\rltfinalavgstddown}[5]{$#1{\pm}#2/#3{\pm}#4\,(\mathord{\downarrow}\mkern-5mu#5)$}
\newcommand{\suppcaptiontable}[2]{%
  \refstepcounter{table}%
  {\noindent\raggedright Table~\thetable: #1\label{#2}\par}}
\newcommand{\suppcaptionfigure}[2]{%
  \refstepcounter{figure}%
  {\noindent\raggedright Figure~\thefigure: #1\label{#2}\par}}
\newcounter{suppalgorithm}
\renewcommand{\thesuppalgorithm}{S\arabic{suppalgorithm}}

\twocolumn[
\begin{center}
{\LARGE\bfseries Robust Class-Incremental Learning from Noisy Data\par}
\vspace{0.05em}
{\large\bfseries Supplementary Material\par}
\vspace{0.35em}
{\normalsize Danishjeet Singh\textsuperscript{1}, Maorong Wang\textsuperscript{2}, Nicolas Michel\textsuperscript{3,4}, Jiangpeng He\textsuperscript{1}\par}
{\small \textsuperscript{1}Luddy School of Informatics, Computing, and Engineering, Indiana University\par
\textsuperscript{2}National Institute of Informatics, \textsuperscript{3}The University of Tokyo, \textsuperscript{4}Mercari Inc., R4D\par}
\end{center}
\vspace{0.8em}
]
\raggedbottom

\section{Implementation and Reproducibility}

\paragraph{Training configuration.}
Each host retains its published optimizer, schedule, and auxiliary objectives; Table~\ref{tab:supp-training-config} gives the configurations used in our matched native and RLT runs.
The entries separated by slashes correspond to CIFAR-100, Stanford Cars, and ImageNet-R, respectively.
RainbowPrompt applies its official batch-size learning-rate rescaling to the configured values shown in the table.

\begin{table*}[t]
\centering
\scriptsize
\setlength{\tabcolsep}{3.2pt}
\renewcommand{\arraystretch}{1.04}
\begin{tabular*}{\textwidth}{@{}l@{\extracolsep{\fill}}llllll@{}}
\toprule
Method & Optimizer & LR & WD & BS & Ep. & Schedule \\
\midrule
L2P & Adam & .001875/.001875/.001875 & 0/0/0
    & 16/16/32 & 5/5/10 & Constant \\
DualPrompt & Adam & .001/.001/.001 & 0/0/0
    & 24/24/24 & 5/5/10 & Constant \\
CODA-Prompt & Adam & .001/.001/.001 & 0/0/0
    & 128/128/128 & 20/20/50 & Cosine \\
InfLoRA & Adam & .0005/.0005/.0005 & 0/0/0
    & 128/128/128 & 20/20/50 & Cosine \\
SD-LoRA & SGD & .008/.008/.01 & 0/0/0
    & 128/128/128 & 20/20/20 & Multistep \\
RainbowPrompt & Adam & .03/.03/.005 & 0/0/0
    & 32/32/64 & 20/20/50 & Constant \\
CPrompt & SGD & .01/.01/.01 & $5{\times}10^{-4}$/$5{\times}10^{-4}$/$5{\times}10^{-4}$
    & 16/16/16 & 18/18/10 & Cosine \\
LoDA & SGD & .005/.005/.02 & $5{\times}10^{-4}$/$5{\times}10^{-4}$/0
    & 48/48/48 & 20/20/20 & Cosine \\
\bottomrule
\end{tabular*}
\normalsize
\caption{Host training configurations.
LR is the configured learning rate, WD is weight decay, BS is batch size, and Ep. is the number of epochs per task.
Triples are ordered as CIFAR-100/Cars/ImageNet-R.}
\label{tab:supp-training-config}
\end{table*}

\paragraph{Data processing and RLT configuration.}
All methods operate on $224{\times}224$ inputs and retain their official training and evaluation transforms.
The shared PILOT pipeline uses random resized cropping with scale $[0.05,1.0]$ and horizontal flipping for training, followed by resize to 256 pixels and a $224{\times}224$ center crop for evaluation.
RLT uses $K=3$, covariance ridge $\lambda=10^{-4}$, transport holdout $\rho=0.2$, $S=64$ generated features per class, class-age coefficient $\beta=0.9$, and five aligned-classifier epochs.
The aligned classifier is optimized with SGD using learning rate $10^{-2}$, momentum 0.9, weight decay $5{\times}10^{-4}$, batch size 64, and cosine learning-rate decay.
These shared settings are used for every host, dataset, seed, and noise level; their sensitivity is reported in Table~\ref{tab:hyperparameters}.

\paragraph{Execution environment.}
Each run uses one NVIDIA L40S GPU with 48\,GB memory.
Independent jobs run in parallel on Ubuntu 22.04 cluster nodes with dual-socket x86-64 CPUs, 128 logical cores, and 770\,GB system memory.
Methods implemented through PILOT~\cite{sunPILOTPreTrainedModelBased2025} and the shared RLT module use Python 3.10, PyTorch 2.0.1, and CUDA 11.7; externally released hosts use their accompanying compatible environments.

\paragraph{Randomness and model selection.}
Seeds 1993--1995 determine the class order and corruption realization and seed NumPy, PyTorch, and CUDA randomness.
Native and RLT runs use identical orders and corrupted labels for each seed.
CuDNN deterministic execution is enabled and benchmarking is disabled.
Synthetic features used to fit the aligned classifier are generated with seed $2024+t$ at task $t$.
For each task, we evaluate the checkpoint saved after its prescribed final training epoch rather than choosing among epochs using test accuracy.
The shared RLT configuration was selected with CIFAR-100 seed-1993 validation runs and then frozen for all reported experiments; test accuracy was not used for hyperparameter selection.

\begin{figure}[t]
\centering
\includegraphics[width=\columnwidth]{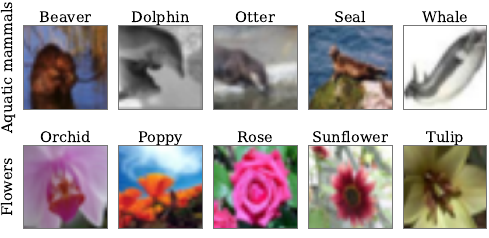}
\caption{Representative CIFAR-100 Superclass tasks.
Each row contains one image from each class in a five-class semantic task: aquatic mammals on top and flowers below.
Under superclass-restricted noise, a label may change only to another class in the same row.}
\label{fig:supp-superclass-examples}
\end{figure}

\paragraph{CIFAR-100 Superclass protocol.}
Following GeNGuide~\cite{kumarGeNGuideGeneralizedNeighbour2025}, the 100 fine-grained CIFAR-100 classes are partitioned into the 20 semantic superclasses supplied with the dataset.
Each five-class superclass forms one incremental task, yielding 20 tasks in total.
For a sample corrupted at rate $\eta$, the observed label is drawn uniformly from the other four classes in its current superclass; labels never cross task boundaries.
This differs from the ordinary CIFAR-100 protocol, which introduces ten classes per task and permits a corrupted label to target any other current-task class.
Table~\ref{tab:supp-superclass} reports the complete three-seed results.
Figure~\ref{fig:supp-superclass-examples} shows example images from the aquatic-mammals and flowers tasks.

\begin{table}[t]
\centering
\fontsize{7.0}{8.4}\selectfont
\setlength{\tabcolsep}{2.2pt}
\renewcommand{\arraystretch}{1.04}
\resizebox{\linewidth}{!}{%
\begin{tabular}{@{}lll@{}}
\toprule
Method & Clean & 20\% Noise \\
\midrule
GeNGuide & \finalavg{92.01}{0.12}{93.54}{0.05}
    & \finalavg{91.39}{0.57}{93.10}{0.08} \\
\midrule
L2P & \finalavg{79.98}{0.72}{83.87}{0.49}
    & \finalavg{52.42}{3.01}{57.11}{1.09} \\
\quad $+\mathrm{RLT}$ & \rltfinalavgstd{88.63}{0.11}{89.88}{0.19}{\mathord{\uparrow}\mkern-5mu8.65}
    & \rltfinalavgstd{88.51}{0.27}{89.81}{0.13}{\mathord{\uparrow}\mkern-5mu36.09} \\
DualPrompt & \finalavg{79.61}{0.35}{84.14}{0.36}
    & \finalavg{48.50}{1.01}{58.61}{2.29} \\
\quad $+\mathrm{RLT}$ & \rltfinalavgstd{88.55}{0.09}{90.06}{0.20}{\mathord{\uparrow}\mkern-5mu8.94}
    & \rltfinalavgstd{88.29}{0.16}{89.73}{0.27}{\mathord{\uparrow}\mkern-5mu39.79} \\
CODA-Prompt & \finalavg{80.41}{0.38}{85.89}{0.10}
    & \finalavg{43.07}{0.95}{55.86}{2.27} \\
\quad $+\mathrm{RLT}$ & \rltfinalavgstd{90.08}{0.07}{91.93}{0.22}{\mathord{\uparrow}\mkern-5mu9.67}
    & \rltfinalavgstd{90.06}{0.13}{91.80}{0.07}{\mathord{\uparrow}\mkern-5mu46.99} \\
InfLoRA & \finalavg{82.72}{0.64}{87.93}{0.48}
    & \finalavg{45.50}{1.84}{58.83}{0.50} \\
\quad $+\mathrm{RLT}$ & \rltfinalavgstd{89.02}{0.22}{92.04}{0.20}{\mathord{\uparrow}\mkern-5mu6.30}
    & \rltfinalavgstd{82.90}{0.95}{90.46}{0.44}{\mathord{\uparrow}\mkern-5mu37.40} \\
SD-LoRA & \finalavg{81.21}{0.10}{86.06}{0.16}
    & \finalavg{20.05}{0.65}{34.38}{2.07} \\
\quad $+\mathrm{RLT}$ & \rltfinalavgstd{90.49}{0.08}{92.15}{0.13}{\mathord{\uparrow}\mkern-5mu9.28}
    & \rltfinalavgstd{90.49}{0.32}{92.29}{0.13}{\mathord{\uparrow}\mkern-5mu70.44} \\
RainbowPrompt & \finalavg{88.35}{0.44}{90.92}{0.52}
    & \finalavg{58.58}{0.90}{67.99}{1.12} \\
\quad $+\mathrm{RLT}$ & \rltfinalavgstd{90.56}{0.06}{92.22}{0.10}{\mathord{\uparrow}\mkern-5mu2.21}
    & \rltfinalavgstd{88.08}{0.53}{90.53}{0.59}{\mathord{\uparrow}\mkern-5mu29.50} \\
CPrompt & \finalavg{83.24}{0.14}{87.23}{0.14}
    & \finalavg{35.57}{0.17}{49.73}{0.51} \\
\quad $+\mathrm{RLT}$ & \rltfinalavgstd{87.94}{0.29}{90.27}{0.14}{\mathord{\uparrow}\mkern-5mu4.70}
    & \rltfinalavgstd{86.29}{0.29}{89.69}{0.11}{\mathord{\uparrow}\mkern-5mu50.72} \\
LoDA & \finalavg{89.07}{0.25}{92.03}{0.17}
    & \finalavg{73.00}{0.21}{80.28}{0.21} \\
\quad $+\mathrm{RLT}$ & \rltfinalavgstd{90.27}{0.15}{92.46}{0.10}{\mathord{\uparrow}\mkern-5mu1.20}
    & \rltfinalavgstd{89.66}{0.17}{91.79}{0.22}{\mathord{\uparrow}\mkern-5mu16.66} \\
\bottomrule
\end{tabular}}
\normalsize
\caption{Complete CIFAR-100 Superclass results.
This extends the CIFAR-100 Superclass evaluation in Figure~4 of the main paper from two representative hosts to all eight hosts.
Cells report three-seed Final/Avg Top-1 as mean $\pm$ standard deviation.
Bold upward arrows give the paired Final-accuracy improvement from adding RLT.}
\label{tab:supp-superclass}
\end{table}

\paragraph{RLT details.}
Algorithm~\ref{alg:supp-rlt} is the detailed version of Algorithm~1 in the main paper and gives the complete task-level procedure using the same notation and operators.
Here, $\theta$ denotes the frozen PTM backbone, $\phi_t$ the trainable prompt or LoRA parameters after task $t$, and $\psi_t$ the host's native classifier.
We write $z_t(x)=h_{\theta,\phi_t}(x)\in\mathbb R^d$, $\tilde{\mathbf y}_t=(\tilde y_1,\ldots,\tilde y_{N_t})$, and $\mathcal D_t=\{(x_i,\tilde y_i)\}_{i=1}^{N_t}$.
The set of classes introduced by task $t$ is $\mathcal C_t$.
The scalar $\beta$ is the class-age floor used when generating features for classifier alignment, and $\rho$ is the held-out fraction used by safe transport.
The operators $\operatorname{Rel}$, $\operatorname{Stats}$, $\operatorname{SafeFit}$, and $\operatorname{AlignFC}$ are defined in the main paper; Algorithm~\ref{alg:supp-rlt} makes their ordering and retained state explicit.

\begin{table*}[t]
\centering
\refstepcounter{suppalgorithm}\label{alg:supp-rlt}
\footnotesize
\setlength{\fboxsep}{6pt}
\fbox{%
\begin{minipage}{0.965\textwidth}
\textbf{Algorithm \thesuppalgorithm}\quad \textbf{Detailed Reliable Learning and Transport (RLT)}
\par\smallskip\hrule\smallskip
\begin{minipage}[t]{0.49\linewidth}
\textbf{Input:} Tasks $\mathcal D_t=\{(x_i,\tilde y_i)\}_{i=1}^{N_t}$ for $t=1,\ldots,T$; initial host $(h_{\theta,\phi_0},\psi_0)$; $K=3$; holdout ratio $\rho=0.2$; $S=64$; $\lambda=10^{-4}$; $\beta=0.9$.

\textbf{Initialize:} Empty statistic bank $\mathcal B_0=(\varnothing,G=0_{d\times d},M=0)$.

\textbf{for} $t=1,\ldots,T$ \textbf{do}

\quad If $t>1$, extract current-task features with the pre-update host: $Z_t^-=\{z_{t-1}(x_i)\}_{i=1}^{N_t}$.

\quad Train the task-$t$ prompt or LoRA parameters and native classifier on $\mathcal D_t$.
At the start of each epoch, extract the current features $Z_t$, set $\mathbf r_t=\operatorname{Rel}(Z_t,\tilde{\mathbf y}_t)$, and optimize the mixed CE/MAE loss from the main paper.
Denote the resulting parameters by $(\phi_t,\psi_t)$.

\quad Extract post-training features $Z_t^+=\{z_t(x_i)\}_{i=1}^{N_t}$ and recompute $\mathbf r_t=\operatorname{Rel}(Z_t^+,\tilde{\mathbf y}_t)$.

\quad If $t>1$, compute $(B,b)=\operatorname{SafeFit} (\{z_i^-,z_i^+,r_i\}_{i=1}^{N_t})$ and update every old class:
\[
\mu_c\leftarrow\mu_cB+b,\qquad G\leftarrow B^\top G B.
\]

\quad Compute the current-task summary
\[
(\{\mu_c\}_{c\in\mathcal C_t},G_t,M_t)
=\operatorname{Stats}(Z_t^+,\tilde{\mathbf y}_t,\mathbf r_t).
\]
Append the new means to the bank and accumulate $G\leftarrow G+G_t$ and $M\leftarrow M+M_t$, yielding $\mathcal B_t=(\{(\mu_c,\tau_c)\}_{c\in\mathcal C_{1:t}},G,M)$, where $\tau_c$ is the task that introduced class $c$.

\quad For each observed class, draw $S$ generated features
\[
\tilde z_{c,j}\sim
\mathcal N(\gamma_{c,t}\mu_c,G/M+\lambda I_d),\quad
\gamma_{c,t}=\beta+(1-\beta)\tau_c/t.
\]
Here $I_d$ is the $d{\times}d$ identity matrix.
Fit the copied aligned classifier $\hat\psi_t=\operatorname{AlignFC}(\psi_t,\mathcal B_t)$ on equal numbers of generated features from every observed class.

\quad Evaluate with $\hat\psi_t$; then discard current-task images and temporary features. The host, the statistic bank and $\hat\psi_t$ are retained; $\hat\psi_t$ can be rebuilt from $\psi_t$ and $\mathcal B_t$.

\textbf{end for}

\textbf{Output:} Trained host, statistic bank $\mathcal B_T$ and aligned classifier $\hat\psi_T$.
\end{minipage}\hfill
\begin{minipage}[t]{0.48\linewidth}
\textbf{Subroutine:} $(B,b)=\operatorname{SafeFit}(\{z_i^-,z_i^+,r_i\}_{i=1}^{N_t})$

1. Permute the $N_t$ paired indices using the run seed plus the task index, then split them into fitting set $\mathcal F_t$ and validation set $\mathcal V_t$, with approximately a fraction $\rho$ assigned to $\mathcal V_t$.

2. On $\mathcal F_t$, compute reliability-weighted centroids and solve the scaled-orthogonal Procrustes problem in Eq.~\eqref{eq:supp-procrustes}, obtaining $(\hat B_{\mathrm{fit}},\hat b_{\mathrm{fit}})$ by SVD.

3. For each $i\in\mathcal V_t$, compute the predicted and observed feature displacements:
\[
d_i=z_i^-\hat B_{\mathrm{fit}}+\hat b_{\mathrm{fit}}-z_i^-,
\qquad
\delta_i=z_i^+-z_i^-.
\]

4. Select the held-out safety coefficient:
\[
\alpha=\operatorname{clip}_{[0,1]}
\frac{\sum_{i\in\mathcal V_t}r_i d_i^\top\delta_i}
{\max\!\left(\sum_{i\in\mathcal V_t}r_i\lVert d_i\rVert_2^2,
10^{-12}\right)}.
\]

5. Refit Procrustes on all pairs to obtain $(\hat B_{\mathrm{all}},\hat b_{\mathrm{all}})$.

6. Shrink the refit map toward identity with the same $\alpha$:
\[
B=I_d+\alpha(\hat B_{\mathrm{all}}-I_d),
\qquad
b=\alpha\hat b_{\mathrm{all}}.
\]

\textbf{Return} $(B,b)$.
Here $\alpha=0$ leaves old statistics unchanged, whereas $\alpha=1$ applies the full fitted map; $I_d$ is the $d{\times}d$ identity matrix.
\end{minipage}
\end{minipage}}
\end{table*}

\paragraph{Safe transport derivation.}
This subsection expands the safe-transport fit summarized in Eq.~(6) and Algorithm~1 of the main paper.
For task $t>1$, let $z_i^-$ and $z_i^+$ be the row-vector features of the same current-task image immediately before and after training, and let $r_i$ be its final-space reliability.
We first compute the reliability-weighted centroids
\[
\bar z^-=\frac{\sum_i r_i z_i^-}{\sum_i r_i},
\qquad
\bar z^+=\frac{\sum_i r_i z_i^+}{\sum_i r_i}.
\]
The scaled-orthogonal Procrustes candidate is~\cite{umeyamaLeastSquaresEstimation1991}
\begin{equation}
\begin{aligned}
(\hat s,\hat R)={}&
\arg\min_{s,\,R^\top R=I_d}\sum_i r_i\\[-2pt]
&\left\|(z_i^--\bar z^-)\,sR-(z_i^+-\bar z^+)\right\|_2^2 .
\end{aligned}
\label{eq:supp-procrustes}
\end{equation}
Its SVD solution gives $\hat B=\hat s\hat R$ and $\hat b=\bar z^+-\bar z^-\hat B$.
More explicitly, with
\[
C=\sum_i r_i(z_i^--\bar z^-)^\top(z_i^+-\bar z^+)
=U\operatorname{diag}(\boldsymbol\sigma)V^\top,
\]
the solution used by RLT is
\[
\hat R=UV^\top,
\qquad
\hat s=\frac{\sum_k\sigma_k}
{\max\!\left(\sum_i r_i\lVert z_i^--\bar z^-\rVert_2^2,
10^{-12}\right)}.
\]

We fit this candidate on the deterministic fitting set $\mathcal F_t$ and use the remaining 20\% of pairs as the validation set $\mathcal V_t$.
For each held-out pair, define the candidate displacement $d_i=z_i^-\hat B_{\mathrm{fit}}+\hat b_{\mathrm{fit}}-z_i^-$ and the observed displacement $\delta_i=z_i^+-z_i^-$.
The safety coefficient is
\begin{equation}
\alpha=
\operatorname{clip}_{[0,1]}
\frac{\sum_{i\in\mathcal V_t}r_i\,d_i^\top\delta_i}
{\max\!\left(\sum_{i\in\mathcal V_t}r_i\,\lVert d_i\rVert_2^2,
10^{-12}\right)}.
\label{eq:supp-alpha}
\end{equation}
We then refit Eq.~\eqref{eq:supp-procrustes} on all pairs to obtain $(\hat B_{\mathrm{all}},\hat b_{\mathrm{all}})$ and form
\[
B=I_d+\alpha(\hat B_{\mathrm{all}}-I_d),
\qquad
b=\alpha\hat b_{\mathrm{all}}.
\]
Thus, $\alpha=0$ is the identity map and $\alpha=1$ is the full fitted map.
The coefficient $\alpha$ is validated for the map fitted on $\mathcal F_t$, and the map refit on all pairs reuses it without a second validation.
Applying $\alpha$ to the $\mathcal F_t$ map instead changes the mean Avg accuracy over 24 settings by 0.02 points (at most 0.23 in one setting; Table~\ref{tab:supp-refit}).
The final affine map transports each old mean and the accumulated scatter as $\mu_c\leftarrow\mu_cB+b$ and $G\leftarrow B^\top G B$; reliability mass $M$ is unchanged.
For numerical stability, transport weights are floored at $10^{-6}$.
If all reliability mass assigned to one observed class is below $10^{-8}$, uniform weights are used for that class when estimating its statistics.
These guards affect only degenerate zero-mass cases.

\section{Expanded Experimental Results}

\paragraph{Complete numerical results.}
Table~\ref{tab:supp-full-baselines} expands the main comparison with three-seed Final and Avg Top-1 values for every host and dataset.
Diagnostics and ablations use seed 1993 unless stated otherwise.
The CPrompt +RLT rows at 20\% noise were re-run for this version: the earlier evaluation passed the clean instead of the noisy training labels to the RLT stage of CPrompt (its own training did use the noisy labels). The correction lowers its Cars Final/Avg from 62.20/71.48 to 60.61/69.96 and changes its CIFAR-100, ImageNet-R and CIFAR-100 superclass rows by at most 0.11 points.

\begin{table*}[t]
\centering
\begin{minipage}[t]{\textwidth}
\vspace{0pt}
\centering
\fontsize{7.3}{8.7}\selectfont
\setlength{\tabcolsep}{4pt}
\renewcommand{\arraystretch}{1.04}
\begin{tabular*}{\linewidth}{@{}l@{\extracolsep{\fill}}ll@{}}
\multicolumn{3}{l}{\textbf{(a) CIFAR-100}} \\
\cmidrule(lr){1-3}
Method & Clean & 20\% Noise \\
\midrule
GeNGuide & \finalavg{91.66}{0.10}{94.64}{0.29} & \finalavg{90.92}{0.24}{94.30}{0.21} \\
\midrule
L2P & \finalavg{83.91}{1.26}{88.63}{0.83} & \finalavg{55.53}{2.81}{67.13}{1.89} \\
\quad $+\mathrm{RLT}$ & \rltfinalavgstd{88.26}{0.41}{91.71}{0.15}{\mathord{\uparrow}\mkern-5mu4.35} & \rltfinalavgstd{87.87}{0.24}{91.16}{0.25}{\mathord{\uparrow}\mkern-5mu32.34} \\
\addlinespace[0.8pt]
DualPrompt & \finalavg{84.19}{0.59}{89.05}{0.80} & \finalavg{60.20}{1.50}{72.42}{0.71} \\
\quad $+\mathrm{RLT}$ & \rltfinalavgstd{87.33}{0.03}{91.15}{0.46}{\mathord{\uparrow}\mkern-5mu3.14} & \rltfinalavgstd{87.48}{0.12}{90.98}{0.59}{\mathord{\uparrow}\mkern-5mu27.28} \\
\addlinespace[0.8pt]
CODA-Prompt & \finalavg{87.30}{0.13}{91.64}{0.33} & \finalavg{50.60}{0.74}{67.09}{1.59} \\
\quad $+\mathrm{RLT}$ & \rltfinalavgstd{89.97}{0.13}{93.41}{0.07}{\mathord{\uparrow}\mkern-5mu2.67} & \rltfinalavgstd{89.95}{0.30}{93.32}{0.10}{\mathord{\uparrow}\mkern-5mu39.35} \\
\addlinespace[0.8pt]
InfLoRA & \finalavg{86.44}{0.26}{91.48}{0.15} & \finalavg{58.84}{3.10}{72.72}{1.65} \\
\quad $+\mathrm{RLT}$ & \rltfinalavgstd{89.19}{0.27}{93.39}{0.08}{\mathord{\uparrow}\mkern-5mu2.75} & \rltfinalavgstd{88.55}{0.43}{92.91}{0.22}{\mathord{\uparrow}\mkern-5mu29.71} \\
\addlinespace[0.8pt]
SD-LoRA & \finalavg{88.31}{0.44}{92.78}{0.26} & \finalavg{40.48}{1.13}{60.55}{1.47} \\
\quad $+\mathrm{RLT}$ & \rltfinalavgstd{90.41}{0.16}{93.85}{0.31}{\mathord{\uparrow}\mkern-5mu2.10} & \rltfinalavgstd{90.54}{0.13}{93.79}{0.21}{\mathord{\uparrow}\mkern-5mu50.06} \\
\addlinespace[0.8pt]
RainbowPrompt & \finalavg{89.20}{1.23}{92.85}{1.01} & \finalavg{62.75}{0.87}{73.70}{1.42} \\
\quad $+\mathrm{RLT}$ & \rltfinalavgstd{90.67}{0.36}{94.05}{0.59}{\mathord{\uparrow}\mkern-5mu1.47} & \rltfinalavgstd{89.86}{0.49}{93.55}{0.74}{\mathord{\uparrow}\mkern-5mu27.11} \\
\addlinespace[0.8pt]
CPrompt & \finalavg{87.43}{0.14}{91.98}{0.41} & \finalavg{51.08}{2.18}{66.76}{0.46} \\
\quad $+\mathrm{RLT}$ & \rltfinalavgstd{88.32}{0.31}{92.47}{0.40}{\mathord{\uparrow}\mkern-5mu0.89} & \rltfinalavgstd{87.57}{0.16}{91.91}{0.40}{\mathord{\uparrow}\mkern-5mu36.49} \\
\addlinespace[0.8pt]
LoDA & \finalavg{90.52}{0.19}{94.17}{0.15} & \finalavg{78.51}{0.31}{86.57}{0.73} \\
\quad $+\mathrm{RLT}$ & \rltfinalavgstd{90.91}{0.15}{94.31}{0.16}{\mathord{\uparrow}\mkern-5mu0.39} & \rltfinalavgstd{90.57}{0.22}{93.98}{0.17}{\mathord{\uparrow}\mkern-5mu12.06} \\
\bottomrule
\end{tabular*}
\end{minipage}

\vspace{0.2em}
\begin{minipage}[t]{\textwidth}
\vspace{0pt}
\centering
\fontsize{7.3}{8.7}\selectfont
\setlength{\tabcolsep}{4pt}
\renewcommand{\arraystretch}{1.04}
\begin{tabular*}{\linewidth}{@{}l@{\extracolsep{\fill}}ll@{}}
\multicolumn{3}{l}{\textbf{(b) Stanford Cars}} \\
\cmidrule(lr){1-3}
Method & Clean & 20\% Noise \\
\midrule
GeNGuide & \finalavg{54.91}{0.67}{63.87}{0.92} & \finalavg{47.94}{0.26}{57.33}{0.56} \\
\midrule
L2P & \finalavg{38.05}{2.63}{48.60}{2.57} & \finalavg{29.33}{0.79}{37.72}{0.51} \\
\quad $+\mathrm{RLT}$ & \rltfinalavgstd{55.23}{0.57}{63.13}{1.17}{\mathord{\uparrow}\mkern-5mu17.18} & \rltfinalavgstd{51.38}{0.75}{59.36}{1.81}{\mathord{\uparrow}\mkern-5mu22.05} \\
\addlinespace[0.8pt]
DualPrompt & \finalavg{32.01}{1.63}{46.57}{0.83} & \finalavg{23.33}{0.54}{36.23}{0.67} \\
\quad $+\mathrm{RLT}$ & \rltfinalavgstd{43.92}{2.51}{54.84}{2.00}{\mathord{\uparrow}\mkern-5mu11.91} & \rltfinalavgstd{39.88}{2.34}{51.00}{1.73}{\mathord{\uparrow}\mkern-5mu16.55} \\
\addlinespace[0.8pt]
CODA-Prompt & \finalavg{32.04}{0.64}{41.30}{1.17} & \finalavg{19.57}{0.89}{30.65}{1.31} \\
\quad $+\mathrm{RLT}$ & \rltfinalavgstd{48.79}{0.87}{51.36}{0.67}{\mathord{\uparrow}\mkern-5mu16.75} & \rltfinalavgstd{44.44}{0.56}{47.35}{0.72}{\mathord{\uparrow}\mkern-5mu24.87} \\
\addlinespace[0.8pt]
InfLoRA & \finalavg{39.15}{1.42}{47.73}{0.67} & \finalavg{25.04}{1.36}{34.97}{0.11} \\
\quad $+\mathrm{RLT}$ & \rltfinalavgstd{62.01}{0.51}{64.55}{0.51}{\mathord{\uparrow}\mkern-5mu22.86} & \rltfinalavgstd{57.46}{1.15}{59.84}{0.82}{\mathord{\uparrow}\mkern-5mu32.42} \\
\addlinespace[0.8pt]
SD-LoRA & \finalavg{51.14}{4.52}{65.08}{1.71} & \finalavg{24.89}{1.87}{39.41}{0.67} \\
\quad $+\mathrm{RLT}$ & \rltfinalavgstd{63.36}{0.26}{70.86}{1.10}{\mathord{\uparrow}\mkern-5mu12.22} & \rltfinalavgstd{56.71}{0.38}{64.75}{1.62}{\mathord{\uparrow}\mkern-5mu31.82} \\
\addlinespace[0.8pt]
RainbowPrompt & \finalavg{51.22}{0.44}{61.66}{0.21} & \finalavg{33.37}{0.31}{43.74}{0.54} \\
\quad $+\mathrm{RLT}$ & \rltfinalavgstd{53.44}{0.97}{65.25}{0.87}{\mathord{\uparrow}\mkern-5mu2.22} & \rltfinalavgstd{48.67}{0.73}{60.76}{1.01}{\mathord{\uparrow}\mkern-5mu15.30} \\
\addlinespace[0.8pt]
CPrompt & \finalavg{60.11}{1.01}{71.30}{1.05} & \finalavg{30.62}{5.56}{41.82}{10.73} \\
\quad $+\mathrm{RLT}$ & \rltfinalavgstd{66.73}{0.18}{75.24}{0.85}{\mathord{\uparrow}\mkern-5mu6.62} & \rltfinalavgstd{60.61}{0.23}{69.96}{1.00}{\mathord{\uparrow}\mkern-5mu29.99} \\
\addlinespace[0.8pt]
LoDA & \finalavg{71.44}{0.45}{79.61}{0.94} & \finalavg{57.84}{0.75}{67.90}{1.36} \\
\quad $+\mathrm{RLT}$ & \rltfinalavgstd{72.34}{0.46}{78.65}{1.20}{\mathord{\uparrow}\mkern-5mu0.90} & \rltfinalavgstd{67.52}{0.84}{74.09}{1.53}{\mathord{\uparrow}\mkern-5mu9.68} \\
\bottomrule
\end{tabular*}
\end{minipage}

\vspace{0.2em}
\begin{minipage}[t]{\textwidth}
\vspace{0pt}
\centering
\fontsize{7.3}{8.7}\selectfont
\setlength{\tabcolsep}{4pt}
\renewcommand{\arraystretch}{1.04}
\begin{tabular*}{\linewidth}{@{}l@{\extracolsep{\fill}}ll@{}}
\multicolumn{3}{l}{\textbf{(c) ImageNet-R}} \\
\cmidrule(lr){1-3}
Method & Clean & 20\% Noise \\
\midrule
GeNGuide & \finalavg{77.12}{0.57}{81.03}{0.96} & \finalavg{74.80}{0.65}{78.93}{0.80} \\
\midrule
L2P & \finalavg{71.22}{0.55}{75.71}{0.69} & \finalavg{37.33}{1.21}{49.75}{0.81} \\
\quad $+\mathrm{RLT}$ & \rltfinalavgstd{75.20}{0.33}{79.05}{0.50}{\mathord{\uparrow}\mkern-5mu3.98} & \rltfinalavgstd{73.65}{0.43}{77.40}{0.74}{\mathord{\uparrow}\mkern-5mu36.32} \\
\addlinespace[0.8pt]
DualPrompt & \finalavg{65.21}{0.11}{71.21}{0.41} & \finalavg{35.97}{0.52}{47.28}{0.61} \\
\quad $+\mathrm{RLT}$ & \rltfinalavgstd{71.38}{0.09}{75.07}{0.44}{\mathord{\uparrow}\mkern-5mu6.17} & \rltfinalavgstd{68.66}{0.59}{72.75}{0.53}{\mathord{\uparrow}\mkern-5mu32.69} \\
\addlinespace[0.8pt]
CODA-Prompt & \finalavg{71.53}{0.23}{75.80}{0.16} & \finalavg{34.69}{0.58}{44.47}{0.64} \\
\quad $+\mathrm{RLT}$ & \rltfinalavgstd{77.17}{0.11}{80.31}{0.08}{\mathord{\uparrow}\mkern-5mu5.64} & \rltfinalavgstd{74.09}{0.30}{76.88}{0.33}{\mathord{\uparrow}\mkern-5mu39.40} \\
\addlinespace[0.8pt]
InfLoRA & \finalavg{74.89}{0.12}{80.44}{0.32} & \finalavg{42.32}{1.11}{53.65}{0.48} \\
\quad $+\mathrm{RLT}$ & \rltfinalavgstd{79.34}{0.77}{83.81}{0.41}{\mathord{\uparrow}\mkern-5mu4.45} & \rltfinalavgstd{78.07}{0.31}{82.20}{0.35}{\mathord{\uparrow}\mkern-5mu35.75} \\
\addlinespace[0.8pt]
SD-LoRA & \finalavg{75.45}{0.71}{81.13}{0.90} & \finalavg{32.92}{0.93}{45.63}{0.25} \\
\quad $+\mathrm{RLT}$ & \rltfinalavgstd{79.19}{0.30}{83.93}{0.62}{\mathord{\uparrow}\mkern-5mu3.74} & \rltfinalavgstd{78.13}{0.29}{82.45}{0.77}{\mathord{\uparrow}\mkern-5mu45.21} \\
\addlinespace[0.8pt]
RainbowPrompt & \finalavg{76.12}{0.45}{81.49}{0.94} & \finalavg{66.24}{0.62}{73.68}{0.90} \\
\quad $+\mathrm{RLT}$ & \rltfinalavgstddown{75.78}{0.36}{81.42}{1.17}{0.34} & \rltfinalavgstd{74.76}{0.70}{80.32}{1.31}{\mathord{\uparrow}\mkern-5mu8.52} \\
\addlinespace[0.8pt]
CPrompt & \finalavg{76.66}{0.59}{82.48}{1.28} & \finalavg{49.28}{0.99}{62.11}{1.20} \\
\quad $+\mathrm{RLT}$ & \rltfinalavgstd{77.01}{0.16}{82.44}{1.01}{\mathord{\uparrow}\mkern-5mu0.35} & \rltfinalavgstd{76.41}{0.44}{81.51}{1.03}{\mathord{\uparrow}\mkern-5mu27.13} \\
\addlinespace[0.8pt]
LoDA & \finalavg{82.53}{0.19}{87.66}{0.75} & \finalavg{76.07}{0.69}{82.40}{0.82} \\
\quad $+\mathrm{RLT}$ & \rltfinalavgstddown{81.82}{0.41}{86.49}{0.56}{0.71} & \rltfinalavgstd{80.86}{0.12}{85.72}{0.72}{\mathord{\uparrow}\mkern-5mu4.79} \\
\bottomrule
\end{tabular*}
\end{minipage}
\normalsize
\caption{Complete Final/Avg Top-1 accuracy on three datasets under clean labels and 20\% task-local symmetric label noise.
Results are three-seed mean $\pm$ standard deviation.
Bold upward arrows give the paired Final-accuracy improvement from adding RLT; downward arrows mark decreases and are not bolded.
This is the Final/Avg counterpart of the Avg-only comparison in Table~3 of the main paper.}
\label{tab:supp-full-baselines}
\end{table*}

\begin{figure*}[t]
\centering
\begin{minipage}[t]{0.48\textwidth}
\vspace{0pt}
\centering
\fontsize{8.5}{10.2}\selectfont
\setlength{\tabcolsep}{4.2pt}
\renewcommand{\arraystretch}{1.28}
\begin{tabular}{@{}lcccc@{}}
\toprule
& \multicolumn{2}{c}{CIFAR-100} & \multicolumn{2}{c}{Stanford Cars} \\
\cmidrule(lr){2-3}\cmidrule(lr){4-5}
Method & Clean & 20\% Noise & Clean & 20\% Noise \\
\midrule
L2P & 8.29 & 9.07 & 1.82 & 1.50 \\
\quad $+\mathrm{RLT}$ & \textbf{3.48} & \textbf{2.70} & 16.62 & 16.62 \\
\addlinespace[1pt]
InfLoRA & 6.01 & 7.36 & 16.21 & 15.79 \\
\quad $+\mathrm{RLT}$ & \textbf{5.36} & \textbf{4.72} & \textbf{13.30} & \textbf{13.26} \\
\addlinespace[1pt]
RainbowPrompt & 2.70 & 3.41 & 8.73 & 8.72 \\
\quad $+\mathrm{RLT}$ & \textbf{2.34} & \textbf{3.09} & \textbf{7.93} & \textbf{8.09} \\
\addlinespace[1pt]
LoDA & 3.64 & 3.57 & 9.39 & 10.08 \\
\quad $+\mathrm{RLT}$ & \textbf{3.03} & \textbf{2.94} & \textbf{7.48} & \textbf{6.96} \\
\bottomrule
\end{tabular}
\par\vspace{0.5em}\normalsize
\suppcaptiontable{Average forgetting (\%, lower is better; seed 1993).
For each method, the first row reports the complete unmodified host learner with its original training procedure and native classifier.
The indented $+\mathrm{RLT}$ row attaches the full RLT module to that host, including reliability-guided learning, reliability-weighted class statistics, safe transport, and aligned-classifier fitting at every task endpoint.}{tab:supp-forgetting}
\end{minipage}\hfill
\begin{minipage}[t]{0.48\textwidth}
\vspace{0pt}
\paragraph*{Forgetting.}
For task $j<T$, forgetting is its best accuracy after it is learned minus its accuracy after the final task.
We average this difference over the first $T-1$ tasks; lower is better.
Table~\ref{tab:supp-forgetting} evaluates the native and aligned RLT classifiers at every checkpoint.
RLT lowers forgetting in 14 of 16 matched settings.
Cars with L2P is the exception: RLT substantially raises aggregate accuracy by improving later tasks, but the earliest task loses more accuracy by the end of the stream, which the task-wise forgetting metric exposes.
The native model's small forgetting also partly reflects lower peak accuracy: forgetting measures decline from each method's own best checkpoint, not its absolute accuracy.
This comparison is distinct from Figure~2 in the main paper, which isolates safe transport against stale statistics within RLT.
\end{minipage}
\par\vspace{0.9em}
\includegraphics[width=\textwidth]{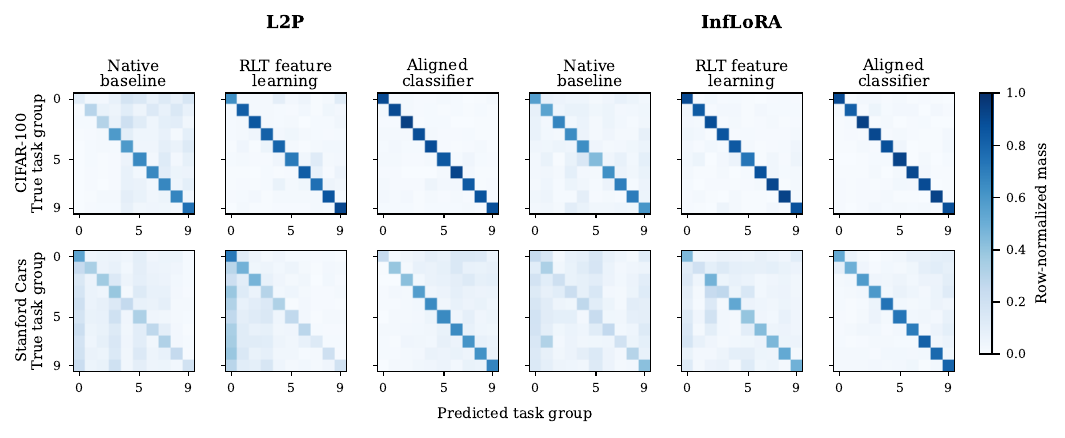}
\suppcaptionfigure{Final row-normalized task-group confusion under 20\% label noise (seed 1993).
Rows are true task groups and columns are predicted task groups for every test image seen after task 9; darker diagonal cells indicate better assignment to the correct task group.
The three columns within each host form a staged comparison.
Native baseline is the ordinary noisy-label learner.
RLT feature learning uses the reliability-routed loss to train the prompt or LoRA parameters while retaining the resulting native classifier for evaluation; aligned classifier then replaces that classifier with one fitted from transported statistics.}{fig:supp-task-confusion}
\par\vspace{0.8em}
\begin{minipage}[t]{0.48\textwidth}
\paragraph*{Task-group classifier confusion.}
Figure~\ref{fig:supp-task-confusion} separates reliability-routed representation learning from classifier alignment.
In the middle column, RLT trains the prompt or LoRA parameters and native classifier with its routed CE/MAE loss, but evaluation still uses that native classifier.
Rows group test images by their true incremental task and columns group the predicted classes by task, so diagonal mass measures assignment to the correct task's class group.
\end{minipage}\hfill
\begin{minipage}[t]{0.48\textwidth}
\vspace{0pt}
On CIFAR-100, mean diagonal mass for L2P progresses from $0.529$ to $0.797$ and $0.885$ across the three stages; InfLoRA progresses from $0.615$ to $0.863$ and $0.895$.
On Cars, the corresponding values are $0.324$, $0.337$, and $0.550$ for L2P, and $0.270$, $0.422$, and $0.676$ for InfLoRA.
Thus, reliability-routed training improves the host representation, while alignment further reduces task-group bias.
\end{minipage}
\end{figure*}

\paragraph{Additional noise conditions.}
Table~\ref{tab:supp-noise-sweeps} reports the complete 0\% (Clean), 20\%, 40\% and 60\% task-local symmetric-noise results and the corresponding CIFAR-100 superclass results.

\begin{table*}[t]
\centering
\fontsize{6.6}{8.0}\selectfont
\setlength{\tabcolsep}{2.8pt}
\renewcommand{\arraystretch}{1.45}
\resizebox{\textwidth}{!}{%
\begin{tabular}{@{}lllll@{}}
\toprule
\multicolumn{5}{l}{\textbf{(a) Stanford Cars: task-local symmetric noise}} \\
\cmidrule(lr){1-5}
Method & 0\% (Clean) & 20\% & 40\% & 60\% \\
\midrule
GeNGuide & \finalavg{54.91}{0.67}{63.87}{0.92}
& \finalavg{47.94}{0.26}{57.33}{0.56}
& \finalavg{40.07}{0.47}{47.72}{0.63}
& \finalavg{26.15}{0.30}{31.15}{1.69} \\
\midrule
L2P & \finalavg{38.05}{2.63}{48.60}{2.57}
& \finalavg{29.33}{0.79}{37.72}{0.51}
& \finalavg{21.80}{0.19}{28.52}{0.30}
& \finalavg{12.04}{0.53}{17.25}{0.38} \\
\quad $+\mathrm{RLT}$ & \rltfinalavgstd{55.23}{0.57}{63.13}{1.17}{\mathord{\uparrow}\mkern-5mu17.18}
& \rltfinalavgstd{51.38}{0.75}{59.36}{1.81}{\mathord{\uparrow}\mkern-5mu22.05}
& \rltfinalavgstd{44.56}{0.57}{52.93}{1.76}{\mathord{\uparrow}\mkern-5mu22.76}
& \rltfinalavgstd{32.21}{1.32}{39.32}{1.54}{\mathord{\uparrow}\mkern-5mu20.17} \\
InfLoRA & \finalavg{39.15}{1.42}{47.73}{0.67}
& \finalavg{25.04}{1.36}{34.97}{0.11}
& \finalavg{15.43}{1.06}{23.37}{1.14}
& \finalavg{7.50}{0.89}{13.73}{0.95} \\
\quad $+\mathrm{RLT}$ & \rltfinalavgstd{62.01}{0.51}{64.55}{0.51}{\mathord{\uparrow}\mkern-5mu22.86}
& \rltfinalavgstd{57.46}{1.15}{59.84}{0.82}{\mathord{\uparrow}\mkern-5mu32.42}
& \rltfinalavgstd{50.61}{0.68}{52.40}{0.52}{\mathord{\uparrow}\mkern-5mu35.18}
& \rltfinalavgstd{32.11}{1.80}{35.60}{1.92}{\mathord{\uparrow}\mkern-5mu24.61} \\
RainbowPrompt & \finalavg{51.22}{0.44}{61.66}{0.21}
& \finalavg{33.37}{0.31}{43.74}{0.54}
& \finalavg{21.29}{0.26}{33.79}{0.47}
& \finalavg{12.50}{0.58}{21.99}{1.46} \\
\quad $+\mathrm{RLT}$ & \rltfinalavgstd{53.44}{0.97}{65.25}{0.87}{\mathord{\uparrow}\mkern-5mu2.22}
& \rltfinalavgstd{48.67}{0.73}{60.76}{1.01}{\mathord{\uparrow}\mkern-5mu15.30}
& \rltfinalavgstd{40.33}{0.28}{53.03}{0.87}{\mathord{\uparrow}\mkern-5mu19.04}
& \rltfinalavgstd{26.99}{0.35}{38.77}{1.83}{\mathord{\uparrow}\mkern-5mu14.49} \\
\addlinespace[4pt]
\multicolumn{5}{l}{\textbf{(b) CIFAR-100 Superclass: superclass-symmetric noise}} \\
\cmidrule(lr){1-5}
Method & 0\% (Clean) & 20\% & 40\% & 60\% \\
\midrule
GeNGuide & \finalavg{92.01}{0.12}{93.54}{0.05}
& \finalavg{91.39}{0.57}{93.10}{0.08}
& \finalavg{90.32}{0.11}{91.79}{0.11}
& \finalavg{79.04}{0.20}{80.10}{1.07} \\
\midrule
L2P & \finalavg{79.98}{0.72}{83.87}{0.49}
& \finalavg{52.42}{3.01}{57.11}{1.09}
& \finalavg{36.35}{2.23}{41.49}{0.67}
& \finalavg{17.55}{2.90}{20.72}{3.86} \\
\quad $+\mathrm{RLT}$ & \rltfinalavgstd{88.63}{0.11}{89.88}{0.19}{\mathord{\uparrow}\mkern-5mu8.65}
& \rltfinalavgstd{88.51}{0.27}{89.81}{0.13}{\mathord{\uparrow}\mkern-5mu36.09}
& \rltfinalavgstd{87.00}{0.59}{87.79}{0.59}{\mathord{\uparrow}\mkern-5mu50.65}
& \rltfinalavgstd{78.75}{1.22}{78.98}{1.31}{\mathord{\uparrow}\mkern-5mu61.20} \\
InfLoRA & \finalavg{82.72}{0.64}{87.93}{0.48}
& \finalavg{45.50}{1.84}{58.83}{0.50}
& \finalavg{19.57}{0.62}{31.94}{1.30}
& \finalavg{2.49}{0.63}{12.11}{0.78} \\
\quad $+\mathrm{RLT}$ & \rltfinalavgstd{89.02}{0.22}{92.04}{0.20}{\mathord{\uparrow}\mkern-5mu6.30}
& \rltfinalavgstd{82.90}{0.95}{90.46}{0.44}{\mathord{\uparrow}\mkern-5mu37.40}
& \rltfinalavgstd{77.42}{1.57}{87.73}{0.54}{\mathord{\uparrow}\mkern-5mu57.85}
& \rltfinalavgstd{63.93}{1.70}{73.99}{0.38}{\mathord{\uparrow}\mkern-5mu61.44} \\
RainbowPrompt & \finalavg{88.35}{0.44}{90.92}{0.52}
& \finalavg{58.58}{0.90}{67.99}{1.12}
& \finalavg{24.29}{1.17}{38.09}{1.20}
& \finalavg{5.45}{0.45}{14.18}{0.66} \\
\quad $+\mathrm{RLT}$ & \rltfinalavgstd{90.56}{0.06}{92.22}{0.10}{\mathord{\uparrow}\mkern-5mu2.21}
& \rltfinalavgstd{88.08}{0.53}{90.53}{0.59}{\mathord{\uparrow}\mkern-5mu29.50}
& \rltfinalavgstd{77.09}{1.02}{82.75}{1.15}{\mathord{\uparrow}\mkern-5mu52.80}
& \rltfinalavgstd{29.51}{0.72}{46.89}{1.24}{\mathord{\uparrow}\mkern-5mu24.06} \\
\bottomrule
\end{tabular}
}
\normalsize
\caption{Complete Final/Avg Top-1 values for the noise-severity visualization in Figure~4 of the main paper.
Results are three-seed mean $\pm$ standard deviation.}
\label{tab:supp-noise-sweeps}
\end{table*}

\paragraph{Structured noise.}\label{sec:supp-structured}
Table~\ref{tab:supp-structured} adds two kinds of structured noise to the symmetric noise of the main paper.
Under pair-flip noise, all wrong labels of a class go to the next class of its task.
Under instance-dependent noise, each wrong label goes to the task class that the image resembles most, so mislabeled images form clusters.
RLT raises Final accuracy in all 16 settings, by 12.8 to 36.1 points.
Clustered errors fool the reliability score more often (Section~\ref{sec:supp-reliability}), but they do not remove the gains.

\begin{table}[t]
\centering
\scriptsize
\setlength{\tabcolsep}{2.0pt}
\resizebox{\linewidth}{!}{%
\begin{tabular}{@{}llllccc@{}}
\toprule
Host & Data & Noise & Rate & Native & +RLT & $\Delta$Final \\
\midrule
L2P & CIFAR-100 & pair-flip & 20\% & $71.07/76.22$ & $87.70/90.99$ & $\mathbf{+16.63}$ \\
L2P & CIFAR-100 & pair-flip & 40\% & $48.62/51.05$ & $84.70/88.08$ & $\mathbf{+36.08}$ \\
L2P & CIFAR-100 & instance & 20\% & $57.19/68.79$ & $80.87/86.32$ & $\mathbf{+23.68}$ \\
L2P & CIFAR-100 & instance & 40\% & $40.08/51.83$ & $74.80/81.30$ & $\mathbf{+34.72}$ \\
L2P & Cars & pair-flip & 20\% & $29.49/38.80$ & $49.09/58.50$ & $\mathbf{+19.60}$ \\
L2P & Cars & pair-flip & 40\% & $18.65/26.30$ & $32.72/41.35$ & $\mathbf{+14.07}$ \\
L2P & Cars & instance & 20\% & $28.75/37.35$ & $48.18/57.70$ & $\mathbf{+19.43}$ \\
L2P & Cars & instance & 40\% & $19.50/28.62$ & $39.30/49.27$ & $\mathbf{+19.80}$ \\
InfLoRA & CIFAR-100 & pair-flip & 20\% & $75.95/81.14$ & $88.72/93.18$ & $\mathbf{+12.77}$ \\
InfLoRA & CIFAR-100 & pair-flip & 40\% & $55.20/58.18$ & $85.82/90.74$ & $\mathbf{+30.62}$ \\
InfLoRA & CIFAR-100 & instance & 20\% & $55.93/67.09$ & $78.72/84.46$ & $\mathbf{+22.79}$ \\
InfLoRA & CIFAR-100 & instance & 40\% & $38.59/50.17$ & $68.89/75.79$ & $\mathbf{+30.30}$ \\
InfLoRA & Cars & pair-flip & 20\% & $25.26/36.19$ & $54.94/55.94$ & $\mathbf{+29.68}$ \\
InfLoRA & Cars & pair-flip & 40\% & $15.94/24.82$ & $39.62/41.95$ & $\mathbf{+23.68}$ \\
InfLoRA & Cars & instance & 20\% & $25.83/36.62$ & $54.01/56.83$ & $\mathbf{+28.18}$ \\
InfLoRA & Cars & instance & 40\% & $17.41/27.14$ & $43.09/47.47$ & $\mathbf{+25.68}$ \\
\bottomrule
\end{tabular}}
\normalsize
\caption{Structured label noise (seed 1993).
Pair-flip noise sends all wrong labels of a class to the next class of its task; instance-dependent noise sends each wrong label to the task class that the image resembles most under frozen ViT-B/16 features.
Native is the CE-trained host with its own classifier, and +RLT the routed host with the aligned classifier after safe transport.
Cells give Final/Avg Top-1; the last column is the gain in Final accuracy.}
\label{tab:supp-structured}
\end{table}

\paragraph{Task-dependent noise rates.}
In practice, some tasks have cleaner labels than others.
Table~\ref{tab:supp-uneven} gives the ten CIFAR-100 tasks rates from 0\% to 40\% (mean 20\%), either with higher rates on harder tasks or in a random order.
The Final accuracy of RLT stays within 0.8 points of its accuracy under uniform 20\% noise, while native InfLoRA falls from 62.30 to 49.96.

\begin{table}[t]
\centering
\small
\setlength{\tabcolsep}{4pt}
\begin{tabular*}{\columnwidth}{@{}ll@{\extracolsep{\fill}}cc@{}}
\toprule
Host & Order & Native & +RLT \\
\midrule
L2P & difficulty & $48.72/61.85$ & $87.54/91.14$ \\
L2P & random & $46.81/58.31$ & $87.11/91.13$ \\
InfLoRA & difficulty & $49.96/68.04$ & $88.20/92.99$ \\
InfLoRA & random & $48.94/67.92$ & $88.68/93.05$ \\
\bottomrule
\end{tabular*}
\normalsize
\caption{Task-dependent noise rates on CIFAR-100 (seed 1993, Final/Avg).
The ten tasks receive the rates $0,0.044,\ldots,0.4$ (mean 20\%) with flips kept inside each task.
\emph{difficulty}: harder tasks (lower leave-one-out 3-NN accuracy of frozen ViT-B/16 features) get higher rates; \emph{random}: a fixed random order.
Under uniform 20\% noise, +RLT reaches 87.90 Final for L2P and 88.39 for InfLoRA.}
\label{tab:supp-uneven}
\end{table}

\paragraph{Noise drawn over the whole dataset.}
\label{par:supp-whole-dataset}
Here 20\% of all training labels are corrupted before the task split, each to any other class, and every image joins the task of its observed label.
About 91\% of the wrong labels then belong to images whose true class is in another task, so from the view of a task most corrupted images come from outside its label set.
Table~\ref{tab:supp-whole-dataset} shows that this noise harms the native hosts much less than task-local noise: L2P keeps its clean Final accuracy, and InfLoRA loses 2.8 points.
RLT still raises Final accuracy by 4.0 points for L2P and 6.1 points for InfLoRA, and it reaches its accuracy with clean labels.

\begin{table}[t]
\centering
\small
\setlength{\tabcolsep}{3pt}
\begin{tabular*}{\columnwidth}{@{}ll@{\extracolsep{\fill}}cc@{}}
\toprule
Host & Labels & Native & +RLT \\
\midrule
L2P & clean & $83.91/88.63$ & $88.26/91.71$ \\
 & 20\% per task & $55.53/67.13$ & $87.87/91.16$ \\
 & 20\% whole dataset & $84.16/87.79$ & $88.18/91.56$ \\
\addlinespace[2pt]
InfLoRA & clean & $86.44/91.48$ & $89.19/93.39$ \\
 & 20\% per task & $58.84/72.72$ & $88.55/92.91$ \\
 & 20\% whole dataset & $83.62/88.78$ & $89.75/93.57$ \\
\bottomrule
\end{tabular*}
\normalsize
\caption{Noise drawn over the whole dataset on CIFAR-100 (Final/Avg, 3 seeds).
20\% of all training labels are corrupted before the task split, and each image joins the task of its observed label; about 91\% of the wrong labels then belong to images of another task.
The clean and per-task rows repeat Table~\ref{tab:supp-full-baselines}; the standard deviations of the whole-dataset rows are at most 0.63.}
\label{tab:supp-whole-dataset}
\end{table}

\paragraph{ImageNet-A and longer task sequences.}\label{sec:supp-imagenet-a}
Table~\ref{tab:supp-r3} adds ImageNet-A with LoDA and CPrompt, the two strongest hosts, and splits ImageNet-R into 20 and 50 tasks with LoDA.
RLT improves every setting.
With 50 tasks, each task has few transport pairs, and full transport loses 10.2 Final points against RLT; safe transport shrinks the map there (mean $\alpha=0.06$).

\begin{table}[t]
\centering
\scriptsize
\setlength{\tabcolsep}{2.0pt}
\resizebox{\linewidth}{!}{%
\begin{tabular}{@{}llccc@{}}
\toprule
Setting & Host & Native & Full transport & +RLT \\
\midrule
ImageNet-A, 10 tasks & LoDA & $55.43/66.30$ & $59.71/69.77$ & $60.04/69.74$ \\
ImageNet-A, 10 tasks & CPrompt & $37.13/48.85$ & $52.86/64.82$ & $55.76/65.58$ \\
ImageNet-R, 20 tasks & LoDA & $68.73/78.22$ & $78.87/85.06$ & $79.04/84.98$ \\
ImageNet-R, 50 tasks & LoDA & $46.22/60.46$ & $61.36/74.49$ & $71.60/79.43$ \\
\bottomrule
\end{tabular}}
\normalsize
\caption{ImageNet-A and longer ImageNet-R sequences at 20\% noise (seed 1993, Final/Avg).
+RLT uses the full method; the middle column replaces safe transport with full unweighted orthogonal transport.
With 50 tasks each task has few pairs (median 463), and full transport overfits them.}
\label{tab:supp-r3}
\end{table}

\paragraph{Comparison with drift correction.}\label{sec:supp-drift}
Table~\ref{tab:supp-matched} compares RLT with SLDC-style transport and SLCA-style classifier alignment under one shared protocol.
LDC~\cite{gomezvillaExemplarFreeContinualRepresentation2024} learns a projector from the same before-and-after pairs; we use the closed-form ridge map with the shrinkage of SLDC~\cite{raoCompensatingDistributionDrifts2026}, and transport the means and the scatter.
On the CE-trained hosts at 20\% noise, RLT's post-task stage has the best mean Final accuracy (67.8 against 63.1 and 57.6) and beats SLDC-style transport in three of four settings.
On the routed checkpoints, RLT has the best mean (72.8 against 67.9 and 67.3); SLDC-style transport is better on L2P, by up to 4.7 points, but it fails on InfLoRA with Cars, where its unshrunk map moves the statistics too far.
Table~\ref{tab:supp-bank} separates the two uses of $r$ in the bank: without transport, reliability-weighted statistics beat uniform statistics in all four noisy settings (by up to 3.5 Final points), while reliability-weighted pairs change little.
It also compares RLT's pooled covariance with one covariance per class: per-class covariances raise the mean Final accuracy at 20\% noise from 71.7 to 73.5, mostly on Cars, at the cost of one $768{\times}768$ matrix per class.

\begin{table*}[t]
\centering
\scriptsize
\setlength{\tabcolsep}{3pt}
\begin{tabular*}{\textwidth}{@{}ll@{\extracolsep{\fill}}cccc@{}}
\toprule
Host & Method & CIFAR-100 clean & CIFAR-100 20\% & Cars clean & Cars 20\% \\
\midrule
\multicolumn{6}{@{}l}{\emph{Routed (RLT-trained) checkpoints}} \\
L2P & SLDC-style & $88.26/91.94$ & $88.22/91.75$ & $60.37/68.45$ & $54.86/63.60$ \\
L2P & SLCA-style & $86.72/90.83$ & $81.91/86.50$ & $51.56/59.78$ & $45.06/53.55$ \\
L2P & RLT & $87.82/91.53$ & $87.90/91.25$ & $55.71/64.10$ & $51.96/60.89$ \\
InfLoRA & SLDC-style & $87.28/92.51$ & $87.14/92.39$ & $39.73/55.59$ & $37.40/51.05$ \\
InfLoRA & SLCA-style & $88.82/92.84$ & $89.17/92.60$ & $50.54/56.72$ & $44.82/52.13$ \\
InfLoRA & RLT & $89.07/93.38$ & $88.95/93.10$ & $62.33/65.13$ & $58.69/60.78$ \\
\midrule
\multicolumn{6}{@{}l}{\emph{CE-trained checkpoints (no routing)}} \\
L2P & Native FC & -- & $52.29/65.38$ & $41.05/51.50$ & $30.17/37.97$ \\
L2P & SLDC-style & -- & $85.81/89.89$ & $61.19/69.12$ & $48.04/58.52$ \\
L2P & SLCA-style & -- & $67.71/73.19$ & $51.36/60.15$ & $39.77/48.65$ \\
L2P & RLT stage & -- & $85.89/89.53$ & $55.45/64.69$ & $45.78/56.58$ \\
InfLoRA & Native FC & $86.74/91.46$ & $61.01/70.99$ & $40.22/48.66$ & $22.93/33.88$ \\
InfLoRA & SLDC-style & $87.94/92.65$ & $83.82/90.63$ & $40.14/55.20$ & $34.54/49.20$ \\
InfLoRA & SLCA-style & $89.26/93.04$ & $82.99/89.03$ & $51.59/58.15$ & $39.80/51.01$ \\
InfLoRA & RLT stage & $89.38/93.57$ & $86.55/91.53$ & $63.85/66.39$ & $52.90/57.09$ \\
\bottomrule
\end{tabular*}
\normalsize
\caption{Matched comparison with drift correction (seed 1993, Final/Avg).
All rows share the statistics bank, the noisy labels, the feature pairs and the aligned-classifier refit, and differ only in the named component; the routed InfLoRA RLT cells at 20\% noise are the one exception (see below).
SLDC-style fits a ridge map on normalized pairs and shrinks it toward identity by $\omega=\exp(-N_t/d)$ (Rao et al.~2026); SLCA-style refits the classifier from the stored Gaussians without transport; neither uses reliability.
RLT stage is RLT's statistics, safe transport and aligned classifier on a CE-trained host.
The routed RLT rows repeat the seed-1993 results of the main paper.
The evaluation of InfLoRA draws its noisy labels again, and in the pass that produced the other rows, routed InfLoRA RLT reaches 88.78/93.09 on CIFAR-100 and 58.33/60.02 on Cars at 20\% noise; no ranking in the table changes.
The clean L2P CE-trained run on CIFAR-100 was not part of this comparison.}
\label{tab:supp-matched}
\end{table*}

\begin{table*}[t]
\centering
\scriptsize
\setlength{\tabcolsep}{3pt}
\begin{tabular*}{\textwidth}{@{}ll@{\extracolsep{\fill}}cccc@{}}
\toprule
Host & Bank & CIFAR-100 clean & CIFAR-100 20\% & Cars clean & Cars 20\% \\
\midrule
\multicolumn{6}{@{}l}{\emph{Reliability weights}} \\
L2P & uniform stats, no transport & $86.72/90.83$ & $81.91/86.50$ & $51.56/59.78$ & $45.06/53.55$ \\
L2P & $r$ stats, no transport & $86.66/90.84$ & $83.12/87.93$ & $51.20/58.96$ & $47.93/55.71$ \\
L2P & uniform stats and pairs, SafeFit & $87.91/91.58$ & $88.50/91.70$ & $56.72/66.48$ & $50.27/61.30$ \\
L2P & $r$ stats and pairs, SafeFit (RLT) & $87.82/91.53$ & $87.90/91.25$ & $55.71/64.10$ & $51.96/60.89$ \\
InfLoRA & uniform stats, no transport & $88.82/92.84$ & $89.17/92.60$ & $50.54/56.72$ & $44.82/52.13$ \\
InfLoRA & $r$ stats, no transport & $88.78/92.84$ & $89.33/92.87$ & $50.49/55.93$ & $48.35/52.80$ \\
InfLoRA & uniform stats and pairs, SafeFit & $89.06/93.41$ & $88.66/92.94$ & $64.52/67.40$ & $60.03/63.44$ \\
InfLoRA & $r$ stats and pairs, SafeFit (RLT) & $89.07/93.38$ & $88.78/93.09$ & $62.33/65.13$ & $58.33/60.02$ \\
\midrule
\multicolumn{6}{@{}l}{\emph{Covariance of the bank}} \\
L2P & per-class $\Sigma_c$ & $88.31/91.83$ & $88.26/91.62$ & $57.80/67.03$ & $54.53/63.85$ \\
L2P & pooled $\Sigma$ (RLT) & $87.82/91.53$ & $87.90/91.25$ & $55.71/64.10$ & $51.96/60.89$ \\
InfLoRA & per-class $\Sigma_c$ & $87.61/93.03$ & $88.20/92.88$ & $64.90/67.18$ & $63.06/63.72$ \\
InfLoRA & pooled $\Sigma$ (RLT) & $89.07/93.38$ & $88.78/93.09$ & $62.33/65.13$ & $58.33/60.02$ \\
\bottomrule
\end{tabular*}
\normalsize
\caption{Variants of the statistics bank on the routed checkpoints (seed 1993, Final/Avg).
All rows come from the evaluation pass of the SLDC-style and SLCA-style rows of Table~\ref{tab:supp-matched}, so the InfLoRA RLT cells at 20\% noise are those of this pass (88.78 and 58.33 Final) and not those of the main paper (88.95 and 58.69).
Top: reliability weights for the class statistics and for the transport pairs.
Bottom: one covariance per class, weighted by $r$, against RLT's single pooled covariance; per-class covariances need one $768{\times}768$ matrix (2.4\,MB in single precision) for every class instead of one in total.}
\label{tab:supp-bank}
\end{table*}

\paragraph{Task granularity.}
Table~\ref{tab:supp-task-splits} evaluates CIFAR-100 with 5, 10, or 20 classes per task under 20\% noise.
RLT remains effective across the resulting 20-, 10-, and 5-task streams.

\paragraph{Backbone initialization.}
Table~\ref{tab:supp-backbone} evaluates L2P and InfLoRA with ImageNet-1K-supervised ViT-B/16~\cite{dosovitskiyImageWorth16x162021,dengImageNetLargeScale2009} and DINO self-supervised ViT-B/16~\cite{caronEmergingPropertiesSelfSupervised2021} initializations while holding the task order, training protocol, and seed fixed.
RLT improves both hosts with either initialization under clean and noisy labels, although their absolute performance remains below the ImageNet-21K initialization used in the main experiments.

\paragraph{Scope of RLT.}\label{sec:supp-scope}
Following the survey taxonomy of prompt-based, representation-based, and model-mixture-based PTM-CIL from \citet{zhou2024continual}, Figure~\ref{fig:supp-scope} identifies the narrower operational setting for RLT.
RLT applies when prompts or LoRA adapters repeatedly update one shared, fixed-dimensional classifier feature space.
The named prompt examples are L2P, DualPrompt, CODA-Prompt, RainbowPrompt, and CPrompt~\cite{wangLearningPromptContinual2022a,wangDualPromptComplementaryPrompting2022a,smithCODAPromptCOntinualDecomposed2023a,hongRainbowPromptDiversityEnhanced2025,gaoConsistentPromptingRehearsalFree2024}; the named low-rank hosts are InfLoRA, SD-LoRA, and LoDA~\cite{liangInfLoRAInterferenceFreeLowRank2024,wuSDLoRAScalableDecoupled2025,heTaskDrivenSubspaceDecomposition2026}.
RanPAC~\cite{mcdonnellRanPACRandomProjections2023} instead keeps its classifier feature space frozen, while EASE~\cite{zhouExpandableSubspaceEnsemble2024} concatenates task-specific subspaces and expands the representation.
Model-mixture methods such as ESN, LAE, and HiDe-Prompt retain, ensemble, or merge multiple task models rather than transporting statistics through one evolving feature space~\cite{wangIsolationImpartialAggregation2023,gaoUnifiedContinualLearning2023,wangHierarchicalDecompositionPromptBased2023}.

\begin{table*}[t]
\centering
\includegraphics[width=\textwidth,trim=0 34 0 0,clip]{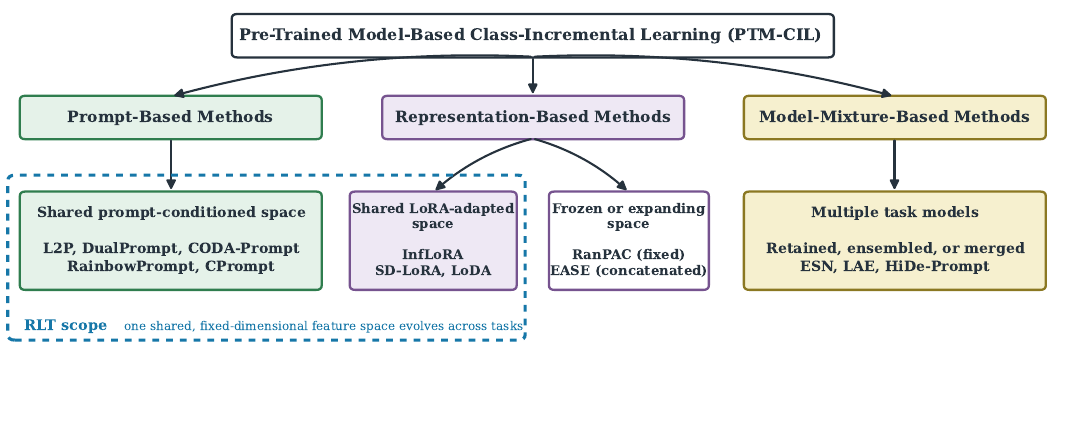}
\par\vspace{-0.35em}
\suppcaptionfigure{Scope of RLT within the three PTM-CIL families summarized by \citet{zhou2024continual}.
Prompt-based methods and the LoRA hosts considered here update one shared, fixed-dimensional feature space, so old class statistics can become stale and can be transported by RLT.
Representation-based methods such as RanPAC keep the relevant feature space fixed, while EASE expands it by concatenating task-specific subspaces.
Model-mixture methods retain, ensemble, or merge multiple task models.
The dotted region marks the method family to which RLT is directly applicable.}{fig:supp-scope}
\end{table*}

\newpage
\paragraph{Contextual comparison with replay-based noisy-CIL methods.}
Table~\ref{tab:supp-replay-context} contextualizes RLT against EARL~\cite{millunziEARLEmbracingAmnesic2026} and ESMER~\cite{sarfrazErrorSensitivityModulation2023}.
Both use a ResNet-18 backbone; EARL retains 500 training images and ESMER retains 200.
Because their backbone and memory constraints differ from ours, these are not directly matched comparisons; GeNGuide remains the matched exemplar-free noisy-CIL baseline in Tables~\ref{tab:supp-superclass} and \ref{tab:supp-full-baselines}.

\clearpage
\twocolumn[{%
\begin{minipage}[t]{0.48\textwidth}
\centering
\fontsize{8.0}{9.6}\selectfont
\setlength{\tabcolsep}{1.8pt}
\renewcommand{\arraystretch}{1.42}
\resizebox{\linewidth}{!}{%
\begin{tabular}{@{}lccc@{}}
\toprule
Method & 5 classes/task & 10 classes/task & 20 classes/task \\
\midrule
L2P & \finalavg{39.17}{1.83}{50.91}{4.38}
& \finalavg{55.53}{2.81}{67.13}{1.89}
& \finalavg{68.34}{0.46}{78.13}{1.06} \\
\quad $+\mathrm{RLT}$ & \finalavg{86.21}{0.55}{90.01}{0.35}
& \finalavg{87.87}{0.24}{91.16}{0.25}
& \finalavg{88.61}{0.05}{91.70}{0.10} \\
\addlinespace[1pt]
InfLoRA & \finalavg{41.86}{2.11}{55.63}{3.03}
& \finalavg{58.84}{3.10}{72.72}{1.65}
& \finalavg{62.49}{0.12}{74.74}{0.35} \\
\quad $+\mathrm{RLT}$ & \finalavg{74.46}{0.97}{88.00}{0.36}
& \finalavg{88.55}{0.43}{92.91}{0.22}
& \finalavg{90.89}{0.26}{93.89}{0.10} \\
\bottomrule
\end{tabular}}
\par\vspace{0.5em}\normalsize
\suppcaptiontable{CIFAR-100 task granularity at 20\% noise.
Cells report three-seed Final/Avg Top-1 as mean $\pm$ standard deviation.}
{tab:supp-task-splits}
\end{minipage}\hfill
\begin{minipage}[t]{0.50\textwidth}
\centering
\fontsize{8.0}{9.6}\selectfont
\setlength{\tabcolsep}{2.4pt}
\renewcommand{\arraystretch}{1.34}
\begin{tabular*}{\linewidth}{@{}l@{\hspace{1.0em}}l@{\extracolsep{\fill}}ll@{}}
\toprule
Method & Initialization & Clean & 20\% Noise \\
\midrule
L2P & ImageNet-1K & 40.37/50.83 & 29.60/38.34 \\
\quad $+\mathrm{RLT}$ & & \rltfinalavg{54.25}{63.57}{\mathord{\uparrow}\mkern-5mu13.88} & \rltfinalavg{50.30}{60.10}{\mathord{\uparrow}\mkern-5mu20.70} \\
\addlinespace[1pt]
L2P & DINO & 24.84/30.53 & 20.18/21.25 \\
\quad $+\mathrm{RLT}$ & & \rltfinalavg{37.47}{40.22}{\mathord{\uparrow}\mkern-5mu12.63} & \rltfinalavg{32.99}{35.91}{\mathord{\uparrow}\mkern-5mu12.81} \\
\addlinespace[1pt]
InfLoRA & ImageNet-1K & 40.07/48.26 & 24.61/35.37 \\
\quad $+\mathrm{RLT}$ & & \rltfinalavg{60.04}{63.19}{\mathord{\uparrow}\mkern-5mu19.97} & \rltfinalavg{55.23}{57.99}{\mathord{\uparrow}\mkern-5mu30.62} \\
\addlinespace[1pt]
InfLoRA & DINO & 43.56/51.94 & 32.06/39.92 \\
\quad $+\mathrm{RLT}$ & & \rltfinalavg{61.17}{61.80}{\mathord{\uparrow}\mkern-5mu17.61} & \rltfinalavg{58.14}{57.98}{\mathord{\uparrow}\mkern-5mu26.08} \\
\bottomrule
\end{tabular*}
\par\vspace{0.5em}\normalsize
\suppcaptiontable{Alternative ViT-B/16 initializations on Stanford Cars (seed 1993).
Cells report Final/Avg Top-1; bold arrows show paired Final gains from RLT.}{tab:supp-backbone}
\end{minipage}
\par\vspace{2.0em}
\begin{minipage}[t]{\textwidth}
\centering
\fontsize{9.0}{10.8}\selectfont
\setlength{\tabcolsep}{15pt}
\renewcommand{\arraystretch}{1.35}
\begin{tabular}{@{}lcl@{}}
\toprule
Method & Replay images & Final/Avg \\
\midrule
L2P $+\mathrm{RLT}$ & N/A & \finalavg{87.87}{0.24}{91.16}{0.25} \\
InfLoRA $+\mathrm{RLT}$ & N/A & \finalavg{88.55}{0.43}{92.91}{0.22} \\
\midrule
GeNGuide & N/A & \finalavg{90.92}{0.24}{94.30}{0.21} \\
EARL & 500 & \finalavg{29.26}{0.33}{46.78}{0.16} \\
ESMER & 200 & \finalavg{19.26}{0.73}{34.96}{0.36} \\
\bottomrule
\end{tabular}
\par\vspace{0.5em}\normalsize
\suppcaptiontable{Contextual CIFAR-100 comparison at 20\% label noise.
Cells report three-seed Final/Avg Top-1 accuracy as mean $\pm$ standard deviation.
RLT and GeNGuide are exemplar-free, whereas EARL and ESMER use replay buffers with the stated numbers of retained training images.
Because EARL and ESMER use ResNet-18 rather than the ViT-B/16 backbone used by RLT and GeNGuide, their rows show performance under the same dataset and noise rate but do not constitute a controlled backbone-matched comparison; N/A denotes methods that do not use replay.}
{tab:supp-replay-context}
\end{minipage}
\vspace{1.2em}
}]

\paragraph{Runtime and memory.}\label{sec:supp-runtime}
Table~\ref{tab:supp-efficiency} compares the matched end-to-end runtime and the retained classifier state; it was moved here from the main paper.
Native is the unmodified host, and +RLT includes reliability-routed training, safe transport and the aligned classifier.
For L2P on CIFAR-100, 10.3 of the 24.1 added minutes are spent on the class statistics, transport, classifier refit and evaluation after each task; the rest is spent during training, where $r$ is recomputed with an extra feature pass in each epoch.
Every run used one NVIDIA L40S GPU.

\begin{table}[t]
\centering
\fontsize{6.6}{7.8}\selectfont
\setlength{\tabcolsep}{0.7pt}
\renewcommand{\arraystretch}{1.08}
\begin{tabular*}{\columnwidth}{@{}ll@{\extracolsep{\fill}}cccc@{}}
\toprule
Dataset & Method & Native & +RLT & Added & State (MiB) \\
\midrule
CIFAR-100 \qquad
  & L2P & 32.1 & 56.2 & 24.1 & 2.84 \\
  & InfLoRA & 85.9 & 137.1 & 51.2 & 2.84 \\
  & GeNGuide & 92.5 & N/A & N/A & 225.59 \\
\midrule
Cars
  & L2P & 10.9 & 15.0 & 4.1 & 3.40 \\
  & InfLoRA & 19.0 & 30.3 & 11.3 & 3.40 \\
  & GeNGuide & 31.5 & N/A & N/A & 442.15 \\
\bottomrule
\end{tabular*}
\normalsize
\caption{End-to-end runtime and retained classifier state at 20\% label noise (seed 1993).
Runtime values are minutes; Added is the difference between +RLT and Native. GeNGuide cannot be combined with RLT.}
\label{tab:supp-efficiency}
\end{table}

\section{Extra Ablation Study}

\begin{figure*}[t]
\centering
\includegraphics[width=0.74\textwidth]{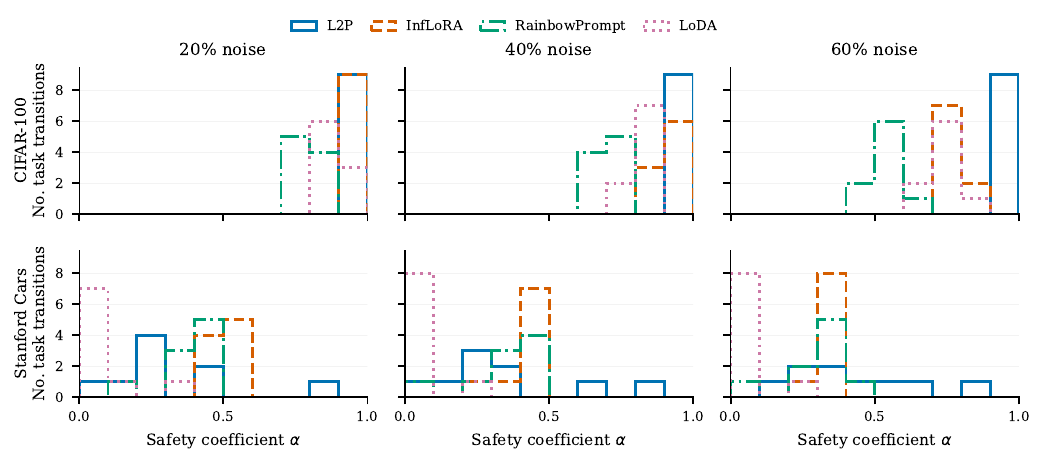}
\caption{Distribution of the safe-transport coefficient $\alpha$ across the nine task transitions for four hosts at 20\%, 40\%, and 60\% noise (seed 1993).
The horizontal axis is the accepted map strength, and the vertical axis counts how many of the nine transitions fall in each $\alpha$ bin.
Here, $\alpha=0$ is identity and $\alpha=1$ applies the complete reliability-weighted map.
The distributions show how held-out validation adapts transport strength across task transitions.}
\label{fig:supp-alpha}
\end{figure*}

\paragraph{Accepted transport strength.}
Figure~\ref{fig:supp-alpha} shows the task-transition safety coefficients used by safe transport.
Values near one retain the fitted reliability-weighted map, whereas values near zero shrink it toward identity.
The distributions show that the fixed held-out rule produces transition-dependent decisions instead of always accepting or always rejecting the fitted map.

\begin{table}[t]
\centering
\fontsize{7.0}{8.3}\selectfont
\setlength{\tabcolsep}{3.5pt}
\renewcommand{\arraystretch}{1.08}
\begin{tabular}{@{}llccc@{}}
\toprule
Noise ratio & Host & KNN & Centroid & HMW \\
\midrule
20\% & L2P & 51.96/60.89 & 54.35/64.40 & 51.35/62.23 \\
& InfLoRA & 58.69/60.78 & 59.91/63.13 & 56.51/62.25 \\
\addlinespace[1pt]
40\% & L2P & 45.21/54.83 & 47.10/57.72 & 42.02/54.00 \\
& InfLoRA & 49.12/52.29 & 52.33/55.68 & 47.41/52.56 \\
\addlinespace[1pt]
60\% & L2P & 32.60/39.75 & 30.68/40.45 & 26.81/36.92 \\
& InfLoRA & 33.09/37.16 & 32.67/37.90 & 30.17/36.09 \\
\bottomrule
\end{tabular}
\normalsize
\caption{Reliability-score comparison within the complete RLT pipeline on Stanford Cars (seed 1993).
Cells report Final/Avg Top-1 accuracy at 20\%, 40\%, and 60\% label noise.}
\label{tab:supp-score-comparison}
\end{table}

\paragraph{Reliability-score comparison.}
Table~\ref{tab:supp-score-comparison} compares three reliability scores when each is used throughout the full RLT pipeline.
KNN agreement is the distance-weighted fraction of a sample's nearest neighbors that share its observed label, following GeNGuide~\cite{kumarGeNGuideGeneralizedNeighbour2025}.
Centroid compatibility is the cosine-softmax probability assigned to the sample's observed-class centroid, adapted from self-reweighting from class centroids (SRCC)~\cite{maLearningNoisyLabels2022}.
Hyperspherical Margin Weighting (HMW) fits a provisional linear classifier and aggregates angular margins between the observed class and competing classes across training epochs~\cite{zhangLearningNoisyLabels2024}.
Our centroid and HMW variants apply these scoring ideas to frozen host features and are not full reproductions of SRCC or HMW.
The comparison covers Stanford Cars at 20\%, 40\%, and 60\% noise.
Centroid compatibility gives the strongest Avg accuracy in every Cars condition, while KNN gives the strongest Final accuracy at 60\% noise.
Thus, the reliability interface is not tied to KNN; the main experiments fix the simple threshold-free KNN score adopted from GeNGuide rather than selecting the best score separately for each condition.

\paragraph{Sample-level reliability.}
Figure~\ref{fig:supp-reliability} directly checks whether the KNN score used by RLT separates correct from corrupted observed labels.
On the final CIFAR-100 task, correctly labeled samples have mean reliability $0.773$, compared with $0.030$ for corrupted samples; using $-r_i$ to detect corruption gives an AUROC of $0.979$.
The examples show that high scores correspond to locally consistent labels, while low scores expose disagreements between an image and its observed class.

\paragraph{Hyperparameter sensitivity.}\label{sec:supp-sensitivity}
We select one shared RLT configuration on CIFAR-100 using seed 1993 and the validation performance of L2P and InfLoRA under clean and 20\% noisy labels.
Table~\ref{tab:hyperparameters} varies one parameter at a time while holding the others at their defaults.
Varying $K$ requires full host retraining because it changes loss routing, whereas the other sweeps reuse trained checkpoints.
We then freeze one shared configuration for all hosts, datasets, noise levels, and final runs without using test data for selection.
The final two blocks vary $S$, the number of generated features per class, and $\beta$, the floor on class-age mean scaling used when fitting the aligned classifier.
Results remain stable around the default $(S,\beta)=(64,0.9)$.

\FloatBarrier
\noindent\begin{minipage}{\columnwidth}

{%
\centering
\fontsize{7.7}{9.1}\selectfont
\setlength{\tabcolsep}{2.1pt}
\renewcommand{\arraystretch}{1.08}
\begin{tabular*}{\linewidth}{@{}l@{\extracolsep{\fill}}ccc@{}}
\toprule
Setting & L2P & InfLoRA & RainbowPrompt \\
\midrule
$K=1$ & 87.70 / 87.38 & 89.00 / 88.51 & 90.72 / 88.95 \\
$\boldsymbol{K=3}$ & \textbf{87.82 / 87.90} & \textbf{89.07 / 88.95} & \textbf{90.95 / 89.89} \\
$K=5$ & 87.74 / 87.82 & 89.31 / 88.20 & 91.37 / 89.12 \\
\addlinespace[1.5pt]
$\lambda=10^{-5}$ & 87.82 / 87.90 & 89.07 / 88.83 & 90.95 / 89.89 \\
$\boldsymbol{\lambda=10^{-4}}$ & \textbf{87.82 / 87.90} & \textbf{89.07 / 88.95} & \textbf{90.95 / 89.89} \\
$\lambda=10^{-3}$ & 87.82 / 87.88 & 89.06 / 88.85 & 90.97 / 89.89 \\
\addlinespace[1.5pt]
Holdout $=0.1$ & 87.82 / 87.91 & 89.05 / 88.70 & 90.96 / 89.88 \\
\textbf{Holdout $=0.2$} & \textbf{87.82 / 87.90} & \textbf{89.07 / 88.95} & \textbf{90.95 / 89.89} \\
Holdout $=0.3$ & 87.82 / 87.90 & 89.06 / 88.87 & 90.97 / 89.94 \\
\addlinespace[1.5pt]
Epochs $=1$ & 87.25 / 86.87 & 88.71 / 88.45 & 90.95 / 89.31 \\
\textbf{Epochs $=5$} & \textbf{87.82 / 87.90} & \textbf{89.07 / 88.95} & \textbf{90.95 / 89.89} \\
Epochs $=10$ & 87.89 / 88.05 & 89.13 / 88.75 & 91.05 / 90.12 \\
\addlinespace[1.5pt]
$S=32$ & 87.83 / 88.00 & 88.96 / 88.78 & 90.93 / 89.92 \\
$\boldsymbol{S=64}$ & \textbf{87.82 / 87.90} & \textbf{89.07 / 88.95} & \textbf{90.95 / 89.89} \\
$S=128$ & 87.91 / 87.86 & 89.16 / 88.99 & 90.99 / 89.93 \\
\addlinespace[1.5pt]
$\beta=0.8$ & 87.83 / 87.91 & 89.05 / 88.64 & 91.02 / 89.89 \\
$\boldsymbol{\beta=0.9}$ & \textbf{87.82 / 87.90} & \textbf{89.07 / 88.95} & \textbf{90.95 / 89.89} \\
$\beta=1.0$ & 87.83 / 87.92 & 89.11 / 88.79 & 90.94 / 89.93 \\
\bottomrule
\end{tabular*}
\par}
\par\vspace{0.5em}\normalsize
\suppcaptiontable{RLT sensitivity on CIFAR-100 (seed 1993).
Cells report clean/20\%-noise final-task Top-1; one parameter varies at a time, and the default shared configuration is bold.}{tab:hyperparameters}
\end{minipage}

\paragraph{Ablation over three seeds and more hosts.}\label{sec:supp-ablation3}
Table~\ref{tab:supp-ablation3} repeats the cumulative ablation of the main paper over three seeds and adds ImageNet-R and RainbowPrompt.
The standard deviation of the RLT columns stays at or below 1.3 Final points.
Averaged over the eight settings, each step raises the Avg accuracy (54.0, 70.6, 75.4 and 77.2).
Transport lowers Final accuracy only on RainbowPrompt, whose features drift little (Table~\ref{tab:supp-means}).

\begin{table*}[t]
\centering
\scriptsize
\setlength{\tabcolsep}{2.5pt}
\begin{tabular*}{\textwidth}{@{}ll@{\extracolsep{\fill}}cccc@{}}
\toprule
Host & Data & CE + native FC & + Loss routing & + Aligned FC & + Safe transport (RLT) \\
\midrule
L2P & CIFAR-100 & $55.53{\pm}2.81/67.13{\pm}1.89$ & $78.95{\pm}0.84/85.32{\pm}0.66$ & $83.26{\pm}0.91/88.09{\pm}0.87$ & $87.87{\pm}0.24/91.16{\pm}0.25$ \\
L2P & Cars & $29.33{\pm}0.79/37.72{\pm}0.51$ & $31.25{\pm}1.22/39.83{\pm}0.92$ & $47.35{\pm}0.62/54.40{\pm}1.68$ & $51.38{\pm}0.75/59.36{\pm}1.81$ \\
L2P & ImageNet-R & $37.33{\pm}1.21/49.75{\pm}0.81$ & $68.11{\pm}0.55/73.55{\pm}0.76$ & $72.92{\pm}0.09/76.94{\pm}0.92$ & $73.65{\pm}0.43/77.40{\pm}0.74$ \\
InfLoRA & CIFAR-100 & $58.84{\pm}3.10/72.72{\pm}1.65$ & $85.37{\pm}0.57/90.81{\pm}0.73$ & $88.67{\pm}0.67/92.63{\pm}0.16$ & $88.60{\pm}0.40/92.96{\pm}0.21$ \\
InfLoRA & Cars & $25.04{\pm}1.36/34.97{\pm}0.11$ & $37.62{\pm}0.74/44.97{\pm}0.73$ & $47.32{\pm}1.25/53.12{\pm}0.79$ & $57.96{\pm}0.71/59.76{\pm}0.92$ \\
InfLoRA & ImageNet-R & $42.32{\pm}1.11/53.65{\pm}0.48$ & $72.60{\pm}0.21/78.31{\pm}0.28$ & $77.33{\pm}0.16/81.75{\pm}0.07$ & $77.73{\pm}0.17/82.07{\pm}0.33$ \\
RainbowPrompt$^\dagger$ & CIFAR-100 & $62.16/72.27$ & $88.82/92.17$ & $91.24/93.81$ & $89.89/92.92$ \\
RainbowPrompt$^\dagger$ & Cars & $33.44/44.02$ & $46.13/59.55$ & $49.87/62.49$ & $49.20/61.68$ \\
\bottomrule
\end{tabular*}
\normalsize
\caption{Cumulative ablation at 20\% noise over three seeds (mean $\pm$ standard deviation, Final/Avg).
The CE column repeats the native rows of Table~\ref{tab:supp-full-baselines}; the other seed-1993 cells of L2P and InfLoRA on CIFAR-100 and Cars are those of the main paper; $^\dagger$RainbowPrompt uses seed 1993 only.
Routing helps most where noise damages the classifier (CIFAR-100, ImageNet-R), the aligned classifier helps most where the native head is weak (Cars), and transport helps where the statistics drift (L2P, InfLoRA on Cars).}
\label{tab:supp-ablation3}
\end{table*}

\paragraph{Routing against fixed robust losses.}
Table~\ref{tab:supp-robust} replaces reliability routing by fixed robust losses on the same hosts.
CE/MAE 0.5 uses the same two losses as routing with a fixed weight, so the gap to routing is the effect of $r$: 12.9 mean Final points with the native classifier and 3.5 with full RLT.
GCE is stronger than routing on three of the four native classifiers, but it collapses on L2P with Cars (17.80); routing has the best mean in both columns.

\begin{table*}[t]
\centering
\scriptsize
\setlength{\tabcolsep}{2.5pt}
\begin{tabular*}{\textwidth}{@{}ll@{\extracolsep{\fill}}cccccc@{}}
\toprule
& & \multicolumn{3}{c}{Native FC} & \multicolumn{3}{c}{Full RLT} \\
\cmidrule(lr){3-5}\cmidrule(lr){6-8}
Host & Data & CE/MAE 0.5 & GCE & Routing & CE/MAE 0.5 & GCE & Routing \\
\midrule
L2P & CIFAR-100 & $56.36/68.72$ & $81.09/83.56$ & $79.24/85.25$ & $87.15/90.32$ & $86.52/90.51$ & $87.90/91.25$ \\
L2P & Cars & $32.32/39.68$ & $17.80/21.52$ & $30.80/39.93$ & $47.83/58.03$ & $46.00/53.03$ & $51.96/60.89$ \\
InfLoRA & CIFAR-100 & $67.68/77.96$ & $86.45/90.90$ & $85.87/91.07$ & $86.12/91.39$ & $88.40/92.63$ & $88.95/93.10$ \\
InfLoRA & Cars & $26.50/37.60$ & $39.76/46.82$ & $38.42/45.76$ & $52.33/55.94$ & $59.40/61.18$ & $58.69/60.78$ \\
\bottomrule
\end{tabular*}
\normalsize
\caption{Reliability routing against fixed robust losses at 20\% noise (seed 1993, Final/Avg).
CE/MAE 0.5 uses the same two losses as routing with a fixed equal weight, so it is routing without $r$; GCE uses $q=0.7$.
Native FC evaluates the trained host's own classifier, and Full RLT adds the statistics, safe transport and aligned classifier on the same checkpoint.}
\label{tab:supp-robust}
\end{table*}

\paragraph{Transport rules.}
Table~\ref{tab:supp-transport-rules} compares four transport rules on 24 settings.
Full orthogonal transport has the highest mean Avg accuracy (72.89 against 72.71 for SafeFit), almost all of it on Cars, but in its worst setting it loses 4.11 Avg points against the best rule; SafeFit loses at most 2.49.
The reliability-weighted full map is no safer (4.51), so the safety comes from the held-out shrinkage and not from weighting the pairs.
On CIFAR-100, the scaled-orthogonal map lowers the held-out error against no transport in 106 of 108 task transitions across the four hosts and three noise rates.

\begin{table*}[t]
\centering
\scriptsize
\setlength{\tabcolsep}{2.5pt}
\begin{tabular*}{\textwidth}{@{}lll@{\extracolsep{\fill}}cccc@{}}
\toprule
Data & Noise & Host & Identity & Orthogonal & $r$-weighted & SafeFit (RLT) \\
\midrule
CIFAR-100 & 20\% & L2P & $83.12/87.93$ & $87.86/91.24$ & $87.89/91.25$ & $87.90/91.25$ \\
 &  & InfLoRA & $89.23/92.81$ & $88.67/92.99$ & $88.82/93.09$ & $88.76/93.06$ \\
 &  & RainbowPrompt & $91.24/93.81$ & $89.63/92.80$ & $89.64/92.80$ & $89.89/92.92$ \\
 &  & LoDA & $90.41/93.98$ & $90.38/93.97$ & $90.39/93.98$ & $90.38/93.98$ \\
\addlinespace[1pt]
CIFAR-100 & 40\% & L2P & $76.65/81.79$ & $87.17/90.47$ & $87.24/90.47$ & $87.24/90.50$ \\
 &  & InfLoRA & $87.63/91.63$ & $86.95/92.00$ & $86.84/91.93$ & $86.95/92.10$ \\
 &  & RainbowPrompt & $88.78/92.61$ & $85.29/90.87$ & $85.15/90.85$ & $86.19/91.29$ \\
 &  & LoDA & $89.78/93.35$ & $89.82/93.37$ & $89.82/93.37$ & $89.87/93.37$ \\
\addlinespace[1pt]
CIFAR-100 & 60\% & L2P & $69.22/74.64$ & $83.99/88.17$ & $83.83/88.11$ & $83.85/88.13$ \\
 &  & InfLoRA & $83.95/89.71$ & $85.17/90.74$ & $83.85/90.41$ & $85.18/90.97$ \\
 &  & RainbowPrompt & $75.66/83.51$ & $67.25/79.40$ & $66.49/79.00$ & $70.43/81.02$ \\
 &  & LoDA & $87.89/92.05$ & $88.11/92.24$ & $88.10/92.24$ & $88.17/92.24$ \\
\addlinespace[1pt]
Stanford Cars & 20\% & L2P & $47.93/55.71$ & $56.29/62.99$ & $56.37/62.96$ & $51.96/60.89$ \\
 &  & InfLoRA & $49.32/53.02$ & $58.71/61.84$ & $55.90/60.69$ & $58.06/60.08$ \\
 &  & RainbowPrompt & $49.87/62.49$ & $48.71/61.13$ & $48.44/61.03$ & $49.20/61.68$ \\
 &  & LoDA & $67.60/74.67$ & $68.44/75.29$ & $68.42/75.26$ & $67.83/74.86$ \\
\addlinespace[1pt]
Stanford Cars & 40\% & L2P & $41.76/50.06$ & $49.26/56.61$ & $49.14/56.66$ & $45.21/54.83$ \\
 &  & InfLoRA & $40.33/47.50$ & $51.77/54.20$ & $48.97/53.04$ & $49.96/53.35$ \\
 &  & RainbowPrompt & $40.84/54.01$ & $37.66/52.22$ & $37.67/52.36$ & $40.24/53.46$ \\
 &  & LoDA & $57.79/66.50$ & $58.40/67.12$ & $58.53/67.16$ & $57.94/66.63$ \\
\addlinespace[1pt]
Stanford Cars & 60\% & L2P & $29.04/35.51$ & $34.31/40.72$ & $34.31/40.75$ & $32.60/39.75$ \\
 &  & InfLoRA & $27.41/33.31$ & $35.61/39.04$ & $31.65/36.15$ & $33.73/37.53$ \\
 &  & RainbowPrompt & $27.42/41.32$ & $25.22/39.66$ & $25.21/39.47$ & $27.05/40.84$ \\
 &  & LoDA & $41.28/50.29$ & $41.41/50.39$ & $41.50/50.41$ & $41.41/50.35$ \\
\bottomrule
\end{tabular*}
\normalsize
\caption{Transport rules on the same routed checkpoints and statistics bank (seed 1993, Final/Avg).
Identity keeps the old statistics fixed; Orthogonal applies the full unweighted scaled-orthogonal map; $r$-weighted applies the full map fitted with reliability-weighted pairs; SafeFit is RLT.
Over the 24 settings, mean Avg is 70.51, 72.89, 72.64 and 72.71, and the largest loss against the best rule in a setting is 13.54, 4.11, 4.51 and 2.49 Avg points.
InfLoRA cells come from a re-evaluation that draws its noisy labels again, so they can differ slightly from the main paper; within a row, all four rules use the same draw.}
\label{tab:supp-transport-rules}
\end{table*}

\paragraph{Refitting the map, and few pairs.}\label{sec:supp-refit}
SafeFit selects $\alpha$ for the map fitted on 80\% of the pairs and then applies it to the map refit on all pairs.
Table~\ref{tab:supp-refit} (left) shows that applying $\alpha$ to the validated 80\% map instead changes the results by at most 0.23 Avg points.
Table~\ref{tab:supp-refit} (right) caps the pairs per task: as the pairs become fewer, $\alpha$ falls, and with 400 pairs SafeFit keeps InfLoRA at 88.81 Final while full orthogonal transport falls to 78.89.

\begin{table*}[t]
\centering
\scriptsize
\setlength{\tabcolsep}{2.0pt}
\begin{minipage}[t]{0.54\textwidth}\centering
\begin{tabular}{@{}lllccc@{}}
\toprule
Data & Host & Noise & Refit (RLT) & 80\% map & $\bar\alpha$ \\
\midrule
CIFAR-100 & L2P & 20\% & $87.90/91.25$ & $87.91/91.24$ & 0.97 \\
CIFAR-100 & L2P & 40\% & $87.24/90.50$ & $87.16/90.49$ & 0.96 \\
CIFAR-100 & L2P & 60\% & $83.85/88.13$ & $83.90/88.12$ & 0.97 \\
CIFAR-100 & InfLoRA & 20\% & $88.78/93.09$ & $88.62/93.05$ & 0.95 \\
CIFAR-100 & InfLoRA & 40\% & $87.17/92.14$ & $86.99/92.06$ & 0.91 \\
CIFAR-100 & InfLoRA & 60\% & $85.24/91.00$ & $85.09/90.92$ & 0.78 \\
CIFAR-100 & RainbowPrompt & 20\% & $89.89/92.92$ & $89.86/92.91$ & 0.80 \\
CIFAR-100 & RainbowPrompt & 40\% & $86.19/91.29$ & $86.18/91.27$ & 0.71 \\
CIFAR-100 & RainbowPrompt & 60\% & $70.43/81.02$ & $69.98/80.79$ & 0.54 \\
CIFAR-100 & LoDA & 20\% & $90.37/94.02$ & $90.36/94.02$ & 0.88 \\
CIFAR-100 & LoDA & 40\% & $89.98/93.55$ & $89.97/93.53$ & 0.84 \\
CIFAR-100 & LoDA & 60\% & $88.75/92.81$ & $88.73/92.80$ & 0.75 \\
Cars & L2P & 20\% & $51.96/60.89$ & $52.12/60.94$ & 0.33 \\
Cars & L2P & 40\% & $45.21/54.83$ & $45.70/54.82$ & 0.35 \\
Cars & L2P & 60\% & $32.60/39.75$ & $32.81/39.61$ & 0.43 \\
Cars & InfLoRA & 20\% & $58.33/60.02$ & $58.40/60.16$ & 0.49 \\
Cars & InfLoRA & 40\% & $50.03/52.34$ & $50.52/52.45$ & 0.41 \\
Cars & InfLoRA & 60\% & $33.39/36.30$ & $33.12/36.24$ & 0.35 \\
Cars & RainbowPrompt & 20\% & $49.20/61.68$ & $49.27/61.72$ & 0.38 \\
Cars & RainbowPrompt & 40\% & $40.24/53.46$ & $40.28/53.51$ & 0.33 \\
Cars & RainbowPrompt & 60\% & $27.05/40.84$ & $27.11/40.85$ & 0.32 \\
Cars & LoDA & 20\% & $68.55/75.53$ & $68.46/75.49$ & 0.08 \\
Cars & LoDA & 40\% & $60.88/68.95$ & $60.80/68.96$ & 0.06 \\
Cars & LoDA & 60\% & $45.11/54.46$ & $45.12/54.42$ & 0.04 \\
\bottomrule
\end{tabular}
\end{minipage}\hfill
\begin{minipage}[t]{0.43\textwidth}\centering
\begin{tabular}{@{}llccc@{}}
\toprule
Host & $N$ & $\bar\alpha$ & SafeFit & Orthogonal \\
\midrule
L2P & 5000 & 0.97 & $87.90/91.25$ & $87.86/91.24$ \\
L2P & 2400 & 0.92 & $87.83/91.26$ & $87.82/91.23$ \\
L2P & 1200 & 0.72 & $87.52/91.13$ & $87.69/91.15$ \\
L2P & 800 & 0.52 & $87.15/90.98$ & $87.60/91.18$ \\
L2P & 400 & 0.29 & $86.47/90.59$ & $83.27/89.73$ \\
InfLoRA & 5000 & 0.95 & $88.78/93.09$ & $88.73/93.06$ \\
InfLoRA & 2400 & 0.87 & $89.02/93.14$ & $88.77/92.99$ \\
InfLoRA & 1200 & 0.65 & $88.95/93.18$ & $88.07/92.75$ \\
InfLoRA & 800 & 0.53 & $88.91/93.03$ & $85.86/91.85$ \\
InfLoRA & 400 & 0.37 & $88.81/92.93$ & $78.89/89.02$ \\
RainbowPrompt & 5000 & 0.80 & $89.89/92.92$ & $89.63/92.80$ \\
RainbowPrompt & 2400 & 0.64 & $89.98/93.02$ & $89.64/92.77$ \\
RainbowPrompt & 1200 & 0.47 & $89.99/93.11$ & $89.39/92.70$ \\
RainbowPrompt & 800 & 0.42 & $90.13/93.06$ & $89.39/92.58$ \\
RainbowPrompt & 400 & 0.34 & $90.02/93.14$ & $89.13/92.43$ \\
\bottomrule
\end{tabular}
\end{minipage}
\normalsize
\caption{Left: the map refit on all pairs (RLT) against the map fitted on the 80\% split for which $\alpha$ was validated (seed 1993, Final/Avg; $\bar\alpha$ is the mean over transitions).
Over the 24 settings, mean Avg is 72.95 and 72.93, and no setting moves by more than 0.23 Avg or 0.49 Final.
InfLoRA and LoDA cells here use a re-evaluation with a different label draw, so their absolute values can differ from the main tables; the paired differences are valid.
Right: CIFAR-100 at 20\% noise with the transport pairs of each task capped at $N$; SafeFit shrinks the map as $N$ falls, while full orthogonal transport overfits.}
\label{tab:supp-refit}
\end{table*}

\paragraph{Do the transported means move toward their true position?}
Table~\ref{tab:supp-means} re-encodes the old training images with the current host, which RLT never does, and measures how far the stored means are from these true means.
The result is mixed.
Transport moves the means toward their true position for L2P on both datasets and for InfLoRA on Cars, where it also raises accuracy.
For InfLoRA on CIFAR-100 and for RainbowPrompt, the true means barely move, and transport moves the stored means away from them; SafeFit moves them less than the full map there.
For L2P on Cars, SafeFit corrects less of the drift than the full map (distance 9.29 against 3.94 at 20\% noise), which matches its lower accuracy.

\begin{table}[t]
\centering
\scriptsize
\setlength{\tabcolsep}{1.6pt}
\resizebox{\linewidth}{!}{%
\begin{tabular}{@{}lllcccccc@{}}
\toprule
& & & \multicolumn{3}{c}{Distance to true mean} & \multicolumn{3}{c}{Final accuracy} \\
\cmidrule(lr){4-6}\cmidrule(lr){7-9}
Data & Host & Noise & Stale & Orth. & Safe & Stale & Orth. & Safe \\
\midrule
CIFAR-100 & L2P & clean & 13.413 & 4.003 & 4.005 & 86.66 & 87.80 & 87.82 \\
CIFAR-100 & L2P & 20\% & 14.341 & 3.451 & 3.554 & 83.12 & 87.86 & 87.90 \\
CIFAR-100 & InfLoRA & clean & 20.140 & 22.920 & 22.666 & 88.78 & 89.05 & 89.07 \\
CIFAR-100 & InfLoRA & 20\% & 13.161 & 18.927 & 18.683 & 89.33 & 88.73 & 88.78 \\
CIFAR-100 & RainbowPrompt & clean & 0.262 & 2.262 & 1.972 & 91.64 & 90.96 & 90.95 \\
CIFAR-100 & RainbowPrompt & 20\% & 0.238 & 2.326 & 2.056 & 91.24 & 89.63 & 89.89 \\
Cars & L2P & clean & 15.108 & 3.956 & 9.426 & 51.20 & 60.50 & 55.71 \\
Cars & L2P & 20\% & 15.231 & 3.937 & 9.292 & 47.93 & 56.29 & 51.96 \\
Cars & InfLoRA & clean & 30.448 & 17.274 & 17.740 & 50.49 & 61.70 & 62.33 \\
Cars & InfLoRA & 20\% & 28.742 & 17.260 & 18.305 & 48.35 & 58.48 & 58.33 \\
Cars & RainbowPrompt & clean & 0.875 & 2.825 & 1.583 & 55.22 & 53.60 & 54.55 \\
Cars & RainbowPrompt & 20\% & 1.012 & 2.940 & 1.655 & 49.87 & 48.71 & 49.20 \\
\bottomrule
\end{tabular}}
\normalsize
\caption{Distance of the stored old-class means to their true position under the current host (mean over old classes and transitions, seed 1993) and the resulting Final accuracy.
The true position re-encodes the old training images with the current host; RLT never sees them.
Stale never moves the means, Orth.\ applies the full unweighted orthogonal map, and Safe is RLT.}
\label{tab:supp-means}
\end{table}

\paragraph{Do corrupted labels make worse transport pairs?}
A pair is one image before and after a task, so a wrong label does not enter its displacement.
Table~\ref{tab:supp-pairs} confirms this on CE-trained hosts with structured noise: before any map, corrupted and correct pairs fit equally well (ratio 0.98 to 1.01).
Under the fitted map, corrupted pairs fit up to 7\% worse with instance-dependent noise on CIFAR-100, and about as well with pair-flip noise.
Weighting the pairs by $r$ never changes Final accuracy by more than 0.45 points, and uniform weights match or slightly beat it in every cell; RLT keeps $r$ in the transport fit because it is already computed and changes the results little.

\begin{table*}[t]
\centering
\scriptsize
\setlength{\tabcolsep}{3pt}
\begin{tabular*}{\textwidth}{@{}lll@{\extracolsep{\fill}}cccccc@{}}
\toprule
Host & Data & Noise & AUROC of $r$ & Ratio, no map & Ratio, map & $r$ pairs & Uniform pairs \\
\midrule
L2P & CIFAR-100 & instance 40\% & 0.878 & 0.995 & 1.064 & 73.74 & 73.88 \\
L2P & CIFAR-100 & pair-flip 40\% & 0.671 & 1.001 & 0.998 & 85.54 & 85.54 \\
L2P & CIFAR-100 & instance 20\% & 0.935 & 0.996 & 1.066 & 79.35 & 79.4 \\
L2P & Cars & instance 40\% & 0.809 & 1.006 & 1.014 & 32.74 & 32.83 \\
L2P & Cars & pair-flip 40\% & 0.624 & 0.993 & 1.021 & 34.21 & 34.31 \\
L2P & Cars & instance 20\% & 0.857 & 1.001 & 1.025 & 43.94 & 44.12 \\
InfLoRA & CIFAR-100 & instance 40\% & 0.874 & 0.987 & 1.042 & 69.68 & 69.92 \\
InfLoRA & CIFAR-100 & pair-flip 40\% & 0.668 & 1.005 & 1.009 & 86.76 & 86.83 \\
InfLoRA & CIFAR-100 & instance 20\% & 0.927 & 0.983 & 1.064 & 77.01 & 77.3 \\
InfLoRA & Cars & instance 40\% & 0.804 & 0.986 & 1.015 & 38.52 & 38.96 \\
InfLoRA & Cars & pair-flip 40\% & 0.616 & 1.001 & 0.999 & 41.23 & 41.6 \\
InfLoRA & Cars & instance 20\% & 0.871 & 0.996 & 1.017 & 49.62 & 50.07 \\
\bottomrule
\end{tabular*}
\normalsize
\caption{Do corrupted labels make worse transport pairs? CE-trained hosts with structured noise (seed 1993).
Each pair is the same image before and after a task, so its label does not enter the displacement.
Ratio: held-out RMSE of corrupted pairs divided by that of correct pairs, without a map and under the full orthogonal map (values above 1 mean that corrupted pairs fit worse).
The last two columns give the Final accuracy of SafeFit with $r$-weighted and with uniform pair weights.}
\label{tab:supp-pairs}
\end{table*}

\section{Reliability of the Score}
\label{sec:supp-reliability}
\paragraph{Detection.}
Table~\ref{tab:supp-detection} measures how well $r$ separates correct from corrupted labels.
Under symmetric noise, $r$ rarely misses a corrupted label (under 1\% receive $r\geq0.5$), but it raises many false alarms on Cars: 45.9\% of the correctly labeled samples receive $r<0.5$, against 13.2\% on CIFAR-100.
Clustered errors are missed more often: under 20\% instance-dependent noise on CIFAR-100, 16.2\% of the corrupted samples receive $r\geq0.5$, and under 40\% pair-flip noise the AUROC falls to 0.68.

\begin{table}[t]
\centering
\small
\setlength{\tabcolsep}{3pt}
\begin{tabular*}{\columnwidth}{@{}lll@{\extracolsep{\fill}}ccc@{}}
\toprule
Data & Noise & Rate & AUROC & False alarm & Miss \\
\midrule
CIFAR-100 & symmetric & 20\% & 0.984 & 13.2 & 0.3 \\
CIFAR-100 & pair-flip & 20\% & 0.930 & 13.4 & 10.0 \\
CIFAR-100 & pair-flip & 40\% & 0.679 & 37.5 & 33.8 \\
CIFAR-100 & instance & 20\% & 0.941 & 5.7 & 16.2 \\
CIFAR-100 & instance & 40\% & 0.883 & 14.6 & 19.7 \\
\addlinespace[2pt]
Cars & symmetric & 20\% & 0.906 & 45.9 & 0.8 \\
Cars & pair-flip & 20\% & 0.840 & 42.9 & 5.7 \\
Cars & pair-flip & 40\% & 0.623 & 63.0 & 18.3 \\
Cars & instance & 20\% & 0.893 & 37.5 & 3.9 \\
Cars & instance & 40\% & 0.832 & 52.7 & 4.0 \\
\bottomrule
\end{tabular*}
\normalsize
\caption{How well $r$ ($K=3$) finds corrupted labels on the final-task L2P features of RLT runs (seed 1993).
AUROC ranks correct labels above corrupted ones; False alarm is the percentage of correctly labeled samples with $r<0.5$, and Miss the percentage of corrupted samples with $r\geq0.5$.
Mean cosine distance within a class against the nearest other class of the same task: CIFAR-100 0.321 against 0.496, Cars 0.379 against 0.417.}
\label{tab:supp-detection}
\end{table}

\begin{figure}[t]
\noindent\begin{minipage}{\columnwidth}
\centering
\includegraphics[width=0.82\linewidth]{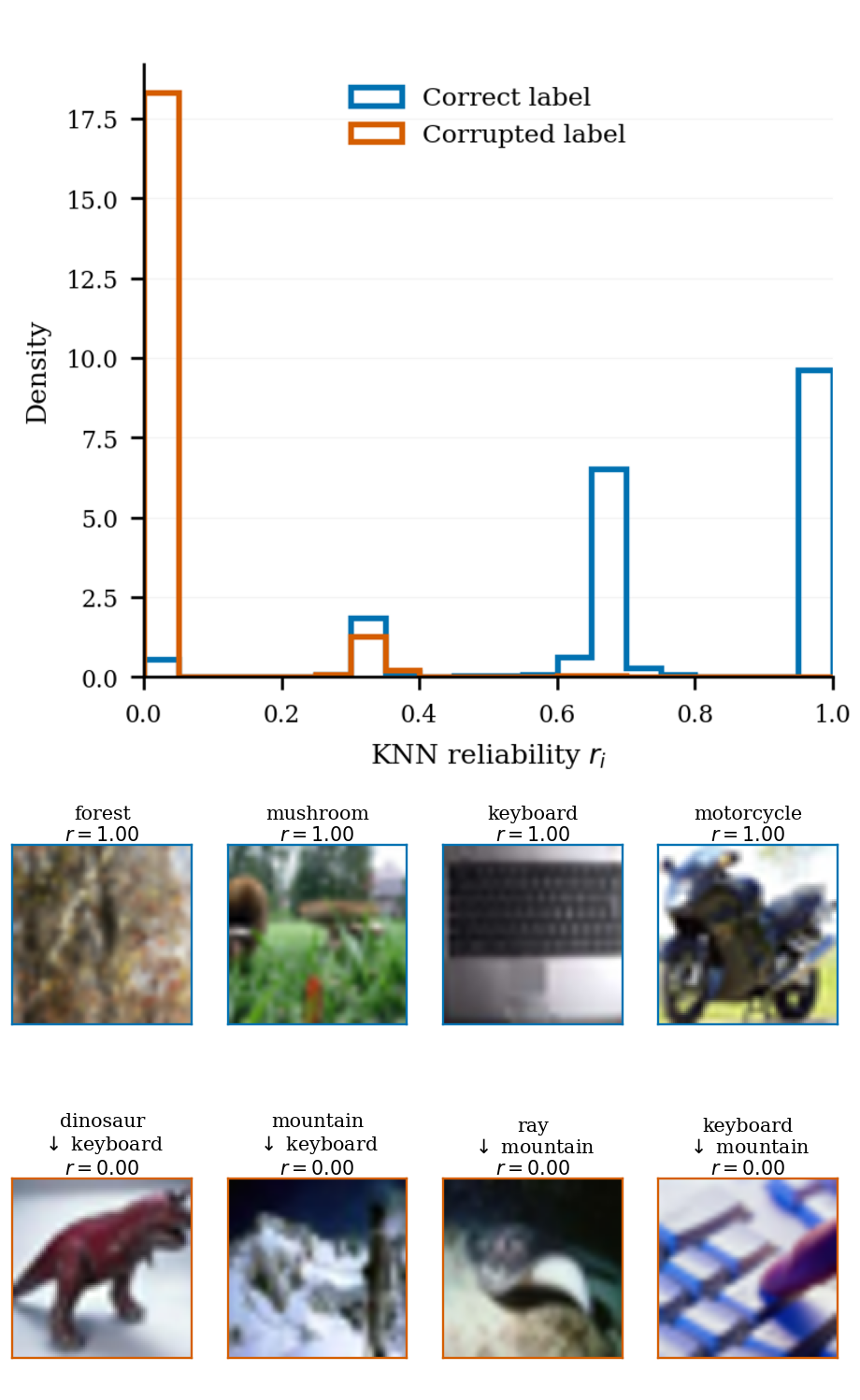}
\par
\suppcaptionfigure{KNN reliability on the 5,000 training images from task 9 of CIFAR-100 with L2P and 20\% label noise (seed 1993).
The histogram separates correctly labeled and corrupted samples.
The top row shows class-diverse correct examples with the highest scores; the bottom row shows corrupted examples with the lowest scores, written as true class $\downarrow$ observed class.
The corruption detector based on $-r_i$ attains $0.979$ AUROC.}{fig:supp-reliability}
\end{minipage}
\end{figure}

\paragraph{Where the false alarms come from.}\label{sec:supp-false-alarms}
Table~\ref{tab:supp-false-alarm-k} recomputes $r$ for every task from the features that RLT uses for the statistics of that task.
Its numbers therefore differ slightly from Table~\ref{tab:supp-detection}, which uses the features after the final task.
The two datasets behave in opposite ways as $K$ grows.
On CIFAR-100, more neighbors remove most false alarms (for L2P, 13.7\% at $K=3$ and 4.8\% at $K=20$).
On Cars, more neighbors add false alarms (46.2\% and 72.8\%), although the AUROC still rises: a larger $K$ ranks the samples better, but it gives the correct labels on Cars a lower score.

Table~\ref{tab:supp-false-alarm-sources} explains the difference.
On Cars, a class has more false alarms when another class lies close to it (Spearman $\rho=-0.64$ for both hosts).
For L2P, 61.2\% of the correct labels in the closest quarter of classes are false alarms, against 28.1\% in the farthest quarter.
About half of the neighbors of a false alarm on Cars are correctly labeled images of another class.
On CIFAR-100, the link to the nearest class is weaker ($\rho=-0.42$ and $-0.25$), and most neighbors of a false alarm are corrupted samples; 92\% and 98\% of these show the same class as the false alarm.
So on CIFAR-100, a false alarm usually sits among images of its own class whose labels were changed, and more neighbors outvote them.
On Cars, a false alarm usually sits among images of a look-alike class, and more neighbors bring in more of them.

\begin{table}[t]
\centering
\small
\setlength{\tabcolsep}{2pt}
\begin{tabular*}{\columnwidth}{@{}l@{\extracolsep{\fill}}cccc@{}}
\toprule
$K$ & C L2P & C InfLoRA & Cars L2P & Cars InfLoRA \\
\midrule
\multicolumn{5}{@{}l}{\emph{False alarm (\%)}} \\
1 & 22.3 & 20.2 & 41.0 & 38.2 \\
3 (RLT) & 13.7 & 11.0 & 46.2 & 39.5 \\
5 & 9.5 & 6.6 & 50.6 & 41.7 \\
10 & 6.0 & 2.8 & 57.2 & 47.1 \\
20 & 4.8 & 1.3 & 72.8 & 61.5 \\
\addlinespace[2pt]
\multicolumn{5}{@{}l}{\emph{Miss (\%)}} \\
1 & 2.2 & 2.6 & 1.6 & 2.3 \\
3 (RLT) & 0.3 & 0.6 & 0.7 & 0.7 \\
5 & 0.1 & 0.4 & 0.3 & 0.9 \\
10 & 0.1 & 0.4 & 0.2 & 0.4 \\
20 & 0.1 & 0.4 & 0.1 & 0.4 \\
\addlinespace[2pt]
\multicolumn{5}{@{}l}{\emph{AUROC}} \\
1 & 0.877 & 0.886 & 0.787 & 0.797 \\
3 (RLT) & 0.983 & 0.988 & 0.905 & 0.920 \\
5 & 0.992 & 0.995 & 0.936 & 0.946 \\
10 & 0.996 & 0.997 & 0.963 & 0.966 \\
20 & 0.997 & 0.997 & 0.973 & 0.974 \\
\bottomrule
\end{tabular*}
\normalsize
\caption{Detection by $r$ as the number of neighbors $K$ varies, pooled over the ten tasks (20\% symmetric noise, seed 1993).
For task $t$, $r$ is computed on the features of the task's training images under the checkpoint after task $t$, which are the features from which RLT builds the statistics of task $t$.
C: CIFAR-100.}
\label{tab:supp-false-alarm-k}
\end{table}

\begin{table}[t]
\centering
\small
\setlength{\tabcolsep}{2pt}
\begin{tabular*}{\columnwidth}{@{}l@{\extracolsep{\fill}}cccc@{}}
\toprule
 & C L2P & C InfLoRA & Cars L2P & Cars InfLoRA \\
\midrule
\multicolumn{5}{@{}l}{\emph{Classes}} \\
Spearman $\rho$ & $-0.42$ & $-0.25$ & $-0.64$ & $-0.64$ \\
Closest quarter & 17.1 & 11.8 & 61.2 & 50.8 \\
Farthest quarter & 12.3 & 10.5 & 28.1 & 21.2 \\
\addlinespace[2pt]
\multicolumn{5}{@{}l}{\emph{Neighbors of a false alarm (\%)}} \\
False alarms & 5{,}487 & 4{,}402 & 3{,}007 & 2{,}570 \\
Same class, correct & 27.7 & 29.9 & 21.3 & 22.0 \\
Other class, correct & 16.4 & 6.0 & 49.4 & 46.5 \\
Corrupted & 55.8 & 64.1 & 29.3 & 31.6 \\
\quad of the same class & 91.9 & 97.6 & 58.9 & 63.2 \\
\bottomrule
\end{tabular*}
\normalsize
\caption{Where the false alarms of $r$ ($K=3$) come from (20\% symmetric noise, seed 1993, same features as Table~\ref{tab:supp-false-alarm-k}).
\emph{Classes}: Spearman correlation, over all classes, between the false-alarm rate of a class and the cosine distance from its mean to the nearest other class mean of the same task (both over correctly labeled samples), and the false-alarm rate (\%) in the quarter of classes closest to and farthest from another class.
\emph{Neighbors}: the share of the $K=3$ neighbors of all false alarms that are correctly labeled samples of the same class, correctly labeled samples of another class, or corrupted samples; the last row gives the share of corrupted neighbors whose true class is that of the false alarm.
C: CIFAR-100.}
\label{tab:supp-false-alarm-sources}
\end{table}

\paragraph{What the false alarms cost.}
Table~\ref{tab:supp-reliability-cost} replaces $r$ in routing, statistics and transport.
On Cars, the true corruption mask raises the Final accuracy of RLT by 3.0 points for L2P and 3.9 points for InfLoRA.
Removing only the false alarms recovers 2.7 and 3.7 of these points, so the false alarms, and not the misses, account for almost all of the gap.
A false alarm lowers the influence of a sample but does not discard it: the sample still trains with MAE and still enters the statistics with weight $r$.
The gap is small next to the gain of RLT over the native hosts on Cars (22.1 and 32.4 Final points, Table~\ref{tab:supp-full-baselines}), but it is the main room left for a better score.
On CIFAR-100, the true mask changes Final accuracy by at most 0.5 points.
The centroid score in Table~\ref{tab:supp-score-comparison} compares a sample with class means instead of single neighbors, and it already gives the best Avg accuracy in every Cars condition; a score designed for look-alike classes is a direction for future work.

\begin{table}[t]
\centering
\small
\setlength{\tabcolsep}{2pt}
\begin{tabular*}{\columnwidth}{@{}lll@{\extracolsep{\fill}}c@{}}
\toprule
Data & Host & Reliability & Final/Avg \\
\midrule
Cars & L2P & kNN $r$ (RLT) & $51.38{\pm}0.75/59.36{\pm}1.81$ \\
Cars & L2P & true mask & $54.40{\pm}0.91/63.86{\pm}1.66$ \\
Cars & L2P & no false alarms & $54.07{\pm}1.00/63.53{\pm}1.69$ \\
\addlinespace[2pt]
Cars & InfLoRA & kNN $r$ (RLT) & $57.25{\pm}0.69/59.29{\pm}0.25$ \\
Cars & InfLoRA & true mask & $61.18{\pm}0.38/65.00{\pm}0.14$ \\
Cars & InfLoRA & no false alarms & $60.90{\pm}0.56/64.89{\pm}0.13$ \\
\addlinespace[2pt]
CIFAR & L2P & kNN $r$ (RLT) & $87.90/91.25$ \\
CIFAR & L2P & true mask & $88.04/91.57$ \\
CIFAR & L2P & no false alarms & $88.11/91.55$ \\
\addlinespace[2pt]
CIFAR & InfLoRA & kNN $r$ (RLT) & $89.12/93.31$ \\
CIFAR & InfLoRA & true mask & $89.60/93.52$ \\
CIFAR & InfLoRA & no false alarms & -- \\
\bottomrule
\end{tabular*}
\normalsize
\caption{What the false alarms cost: RLT with 20\% symmetric noise when $r$ is replaced in routing, statistics and transport (Final/Avg).
\emph{True mask}: $r=1$ for correct and $r=0$ for corrupted labels. \emph{No false alarms}: kNN $r$, with $r=1$ for every correct label, so only the false alarms are removed.
Both variants read the known corruption mask and serve only as diagnostics.
Cars: three seeds; CIFAR-100: seed 1993.
All rows share one noise draw per seed; for InfLoRA this draw differs from the one behind Table~\ref{tab:supp-full-baselines}.
--: InfLoRA's SVD did not converge at task 5 in this run, so no result is available.}
\label{tab:supp-reliability-cost}
\end{table}

\end{document}